\documentclass{article}

\usepackage{arxiv}

\usepackage[utf8]{inputenc}
\usepackage[T1]{fontenc}
\usepackage{hyperref}
\hypersetup{pdftitle={Juno: a Volumetric Foundation Model for Breast MRI},pdfauthor={Vivien van Veldhuizen, Tim Veenboer, Eric Marcus, George Yiasemis, Luuk Balkenende, Ritse M. Mann, Jonas Teuwen, Kevin B.W. Groot Lipman}}
\usepackage{refcount}
\usepackage{url}
\usepackage{booktabs}
\usepackage{multirow}
\usepackage{array}
\usepackage{pdflscape}
\usepackage{longtable}
\usepackage{amsfonts}
\usepackage{nicefrac}
\usepackage{microtype}
\usepackage{graphicx}
\usepackage{amsmath}
\usepackage[table]{xcolor}
\usepackage{makecell}
\usepackage{subcaption}
\usepackage{placeins}
\usepackage{tikz}
\usetikzlibrary{arrows.meta,positioning,fit,backgrounds,calc}

\graphicspath{ {./figures/output/} }

\definecolor{segGT}{HTML}{D84E9A}
\definecolor{segViT}{HTML}{2F9FCE}
\definecolor{segDINO}{HTML}{E0562F}
\definecolor{segCuria}{HTML}{46AC5A}
\definecolor{segCore}{HTML}{D59A34}

\newcommand{\segkey}[2]{%
  \tikz[baseline=-0.55ex]{\fill[#1] (0,-0.9ex) rectangle (1.5ex,0.9ex);}\,\,#2%
}
\newcommand{\seglegend}{%
  \segkey{segGT}{Ground truth}\quad
  \segkey{segViT}{Juno-3D-B (ours)}\quad
  \segkey{segDINO}{DINOv2-B}\quad
  \segkey{segCuria}{Curia}\quad
  \segkey{segCore}{MRI-CORE}%
}

\makeatletter
\newcommand\junoforcedplacement{}
\let\juno@origtable\table
\renewcommand\table{\@ifnextchar[\juno@tableopt{\juno@tableopt[\fps@table]}}
\def\juno@tableopt[#1]{%
  \ifx\junoforcedplacement\@empty\def\juno@tmp{#1}\else\let\juno@tmp\junoforcedplacement\fi
  \expandafter\juno@origtable\expandafter[\juno@tmp]}
\makeatother

\colorlet{pmgapgrey}{black!55}

\title{Juno: a Volumetric Foundation Model for Breast MRI}

\author{
\textbf{Vivien van Veldhuizen}\textsuperscript{1,2} \quad
\textbf{Tim Veenboer}\textsuperscript{1,3} \quad
\textbf{Eric Marcus}\textsuperscript{3,$\ddagger$} \quad
\textbf{George Yiasemis}\textsuperscript{1} \\
\textbf{Luuk Balkenende}\textsuperscript{1,2} \quad
\textbf{Ritse M. Mann}\textsuperscript{1,2,$\dagger$} \quad
\textbf{Jonas Teuwen}\textsuperscript{1,2,$\dagger$} \quad
\textbf{Kevin B.W. Groot Lipman}\textsuperscript{1,3,$\dagger$}
\vspace{0.1cm}\\
\textsuperscript{1}Netherlands Cancer Institute \quad
\textsuperscript{2}Radboud University Medical Center \\
\textsuperscript{3}Kaiko.ai \\
\vspace{0.1cm}\\
{\small \textsuperscript{$\dagger$}These authors share last authorship. \quad \textsuperscript{$\ddagger$}Work done while at the Netherlands Cancer Institute.}
}

\begin{document}
\maketitle

\begin{abstract}
Breast MRI is a multi-sequence, volumetric modality for breast cancer screening, diagnosis and treatment monitoring, yet deep learning models in this domain remain limited by scarce expert annotations and single-task specialization. Existing medical imaging foundation models are trained on radiology broadly and include little or no breast MRI. No benchmark exists for evaluating such models on breast MRI tasks. We introduce Juno, a volumetric vision transformer pretrained with DINOv2-style self-supervision on 27,732 unlabeled breast MRI examinations from 11,260 patients. We evaluate the frozen representations in a unified benchmark of five datasets covering tumor, breast and fibroglandular tissue segmentation, global image attributes, lesion classification and molecular subtype prediction, and compare Juno with released general radiology and breast MRI encoders.
Juno-3D-B achieves the highest mean Dice across the three primary frozen-feature segmentation tasks. Its 3D configuration exceeds its 2D counterpart on all three tasks. Whole-volume fine-tuning with increased input depth achieves mean tumor Dice similar to nnU-Net.
Breast density, BMI, and implant status are accessible across several frozen encoders, while lesion detection and characterization are weakly captured, and molecular targets remain challenging under the primary protocol for all evaluated encoders. Classification shows no consistent advantage from 3D processing.
Juno provides a reusable backbone for breast MRI segmentation, while the benchmark identifies tasks supported by current frozen representations and those that remain challenging. Model weights are available at \url{https://huggingface.co/collections/NKI-AI/juno}.

\end{abstract}
\suppressfloats[t]

\section{Introduction}

Breast MRI is the most sensitive imaging modality for breast cancer detection and is used for high-risk screening, preoperative staging, and monitoring response to neoadjuvant treatment~\cite{sardanelli2010magnetic,mann2020breast}. Unlike mammography, it depicts the breast as a three-dimensional volume and is routinely acquired across multiple contrast phases and sequences, including dynamic contrast-enhanced (DCE) T1-weighted imaging, diffusion-weighted imaging (DWI), and T2-weighted imaging. These acquisitions reveal complementary aspects of anatomy, tissue composition, vascularity, and tumor biology, and for many tasks radiologists interpret them in combination. Automated analysis should therefore be able to capture three-dimensional structure and accommodate the different tissue contrasts provided by these acquisitions.

\begin{figure}[t]
    \centering
    \includegraphics[width=0.9\textwidth]{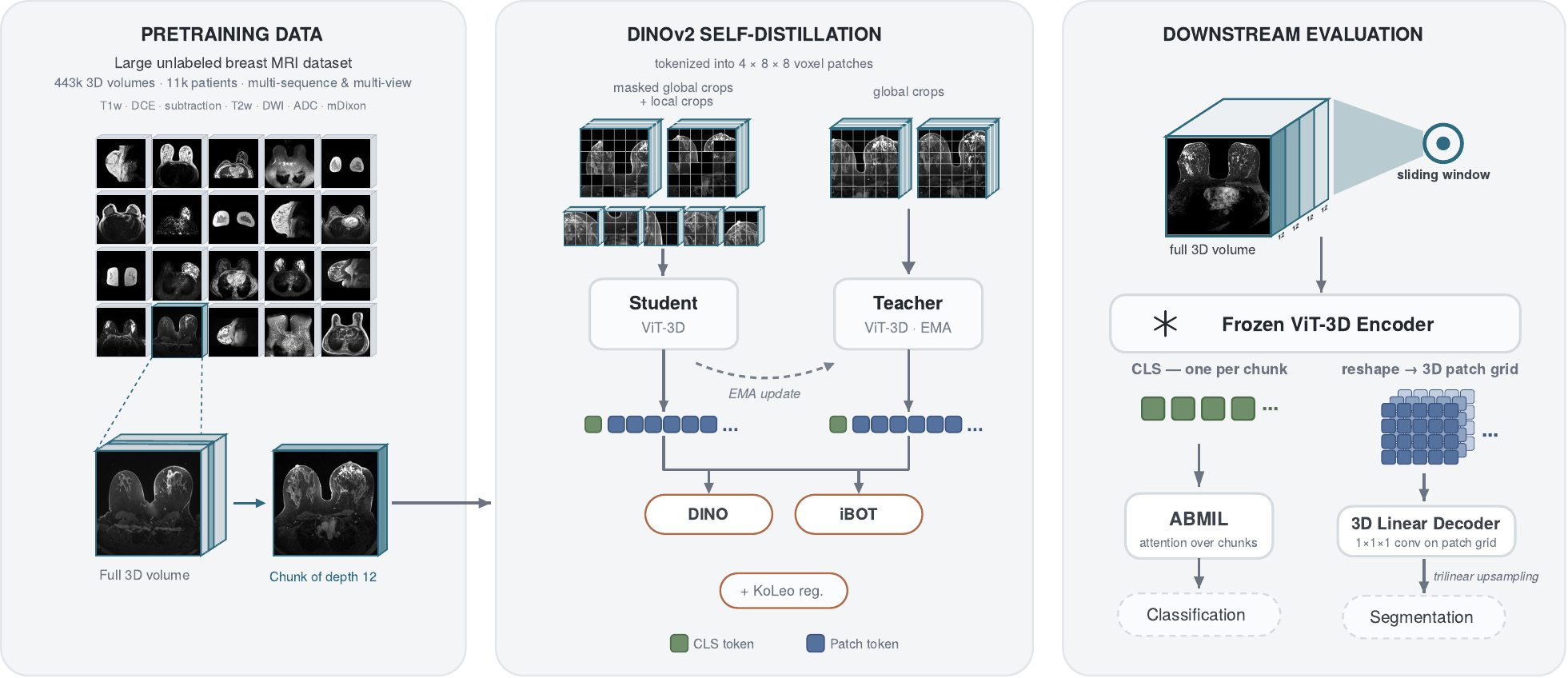}
    \caption{\textbf{Study overview.} Juno is pretrained with self-supervision on breast MRI volumes and evaluated frozen: patch tokens for segmentation, the CLS token for classification.}
    \label{fig:overview}
\end{figure}

Deep learning methods have been developed for a broad range of breast MRI tasks~\cite{gullo2025application}, including tumor segmentation~\cite{samala2018breast,garrucho2025mamam}, fibroglandular-tissue (FGT) quantification~\cite{dalmics2017using,lew2024publicly}, lesion classification~\cite{witowski2022improving}, treatment-response prediction~\cite{braman2020deep}, and cancer-risk assessment. Most are trained for one task on one labeled cohort. Each new application can therefore require another model and another set of expert annotations, while differences in scanner, field strength, and acquisition protocol can limit transfer beyond the development cohort. This reliance on task-specific labels is particularly restrictive in breast MRI, where volumetric annotation is time-consuming and requires clinical expertise.

Foundation models offer a way to reduce this repeated effort~\cite{bommasani2021opportunities}. By learning from large datasets without task-specific annotations, a single encoder can provide general representations that are reused across tasks with comparatively small task-specific heads. 
In computer vision, self-supervised methods such as iBOT and DINOv2 learn transferable representations from unlabeled images~\cite{zhou2022ibot,oquab2023dinov2}, while vision--language models such as CLIP learn from image--text pairs~\cite{radford2021learning}. Foundation models are also increasingly studied in pathology and radiology~\cite{vanveldhuizen2025review}. Early radiology foundation models largely used two-dimensional image--report pairs, treating CT and MRI examinations as collections of independent slices~\cite{vanveldhuizen2025review}. More recent CT models extend pretraining to three-dimensional inputs to represent volumetric context~\cite{blankemeier2026merlin,veenboer2025tapct,spectre2025}. For MRI, such representations must also accommodate variation in tissue contrast across sequences and acquisition protocols.

Curia extends CT pretraining with MRI data~\cite{dancette2025curia}, while MRI-CORE is pretrained specifically on MRI acquired across 18 body locations~\cite{dong2025mri}. Both process images slice-wise and therefore do not directly represent continuity between slices. Volumetric MRI foundation models have also emerged: MARS learns multi-sequence representations from 336,476 scans across ten anatomical regions~\cite{qiu2026large}, Triad pretrains a 3D encoder on 131,170 MRI volumes~\cite{wang2025triad}, and Decipher-MR combines DINOv2-style self-supervision with report supervision~\cite{yang2025deciphermr}. These models span many anatomical regions and are not tailored to breast MRI. Pillar-0-BreastMRI~\cite{agrawal2025pillar0} (hereafter Pillar-0) is pretrained specifically on breast MRI and processes complete volumes, but it is designed for examination-level classification and does not expose dense spatial features for segmentation. Existing models therefore do not jointly provide breast MRI-specific pretraining and volumetric spatial representations suitable for segmentation.

We develop Juno to learn reusable volumetric representations from breast MRI and investigate their utility for both segmentation and examination-level prediction. Through comparisons of 2D, 2.5D, and 3D configurations and a unified evaluation alongside released foundation models, we assess where volumetric processing improves performance and which tasks current frozen representations support.

\paragraph{Contributions.}  We make the following contributions:
\begin{enumerate}
    \item \textbf{Breast MRI-specific volumetric foundation model.} We introduce Juno, a self-supervised 3D ViT-Base encoder pretrained on 442{,}900 breast MRI volumes from 27{,}732 examinations and 11{,}260 patients. It provides local patch representations for voxel-level prediction and global representations for examination-level prediction. Model weights are available at \url{https://huggingface.co/collections/NKI-AI/juno}.
    \item \textbf{Volumetric context for segmentation.} Within one pretraining and evaluation framework, controlled 2D and 2.5D Juno variants show that the 3D configuration matters most for segmentation: the 3D encoder exceeds its 2D counterpart on every segmentation task, but offers no consistent advantage for classification.
    \item \textbf{Unified frozen-feature evaluation.} We assess the Juno family alongside released natural-image, radiology, and breast MRI models across five datasets and complementary segmentation and classification tasks under one frozen-feature protocol, identifying tasks for which frozen representations are already useful and those that remain challenging. We find that frozen spatial features already support strong segmentation, with Juno-3D-B achieving the highest Dice on all three targets. Global image attributes are decodable by most encoders, and Juno is among the strongest on tissue-composition targets such as breast density and background parenchymal enhancement, whereas focal lesion targets remain challenging for frozen image-only models.

\end{enumerate}

\FloatBarrier
\section{Methods}

\subsection{Model architecture}

The Juno model family builds on the DINOv2 self-supervised pretraining framework~\cite{oquab2023dinov2}. DINOv2 uses a Vision Transformer (ViT)~\cite{dosovitskiy2021image}, which divides an image into non-overlapping patches, maps each patch to an embedding, and uses positional embeddings and self-attention to exchange information across the image. A learned CLS token provides a global representation of the input. 
During pretraining, a student network learns to match the representations produced by a teacher network from differently augmented crops of the same image. The global DINO objective aligns the CLS representations across crops, while the iBOT objective~\cite{zhou2022ibot} masks input patches and trains the student to predict the corresponding teacher representations. The teacher is updated as an exponential moving average of the student, and KoLeo regularization \cite{sablayrolles2019spreading} encourages the global embeddings to remain distributed in feature space. Together, these objectives produce global CLS embeddings and local patch embeddings without requiring manual labels.

Originally, DINOv2 is formulated for two-dimensional images. To represent the volumetric nature of MRI, we extend the patch embedding, positional encoding, and augmentation pipeline to three spatial dimensions while retaining the DINOv2 learning objective~\cite{veenboer2025tapct}. Because the memory required by self-attention grows quadratically with the number of tokens, pretraining on complete breast MRI volumes is computationally infeasible. We therefore train on a fixed-depth "chunk" of slices sampled from volumes (Figure~\ref{fig:overview}).

\begin{figure}[htbp]
    \centering
    \includegraphics[width=0.5
    \linewidth]{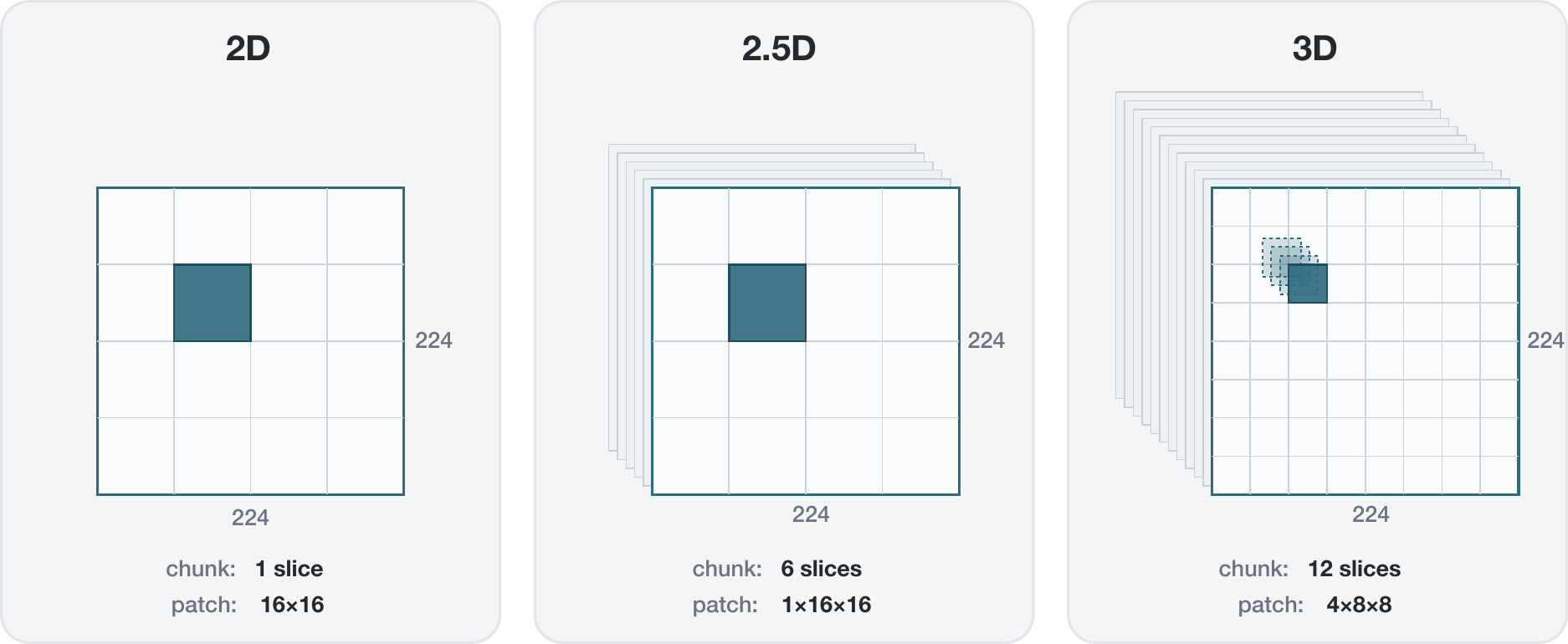}
    \caption{\textbf{Spatial configurations of the Juno models.} 2D: one slice per input. 2.5D: six slices, each patch embedding within one slice. 3D: 12 slices, each patch embedding spanning four slices.}
    \label{fig:architectures}
\end{figure}

\paragraph{Spatial configurations.} We implement three spatial configurations, as shown in Figure~\ref{fig:architectures}. Breast MRI sequences differ in voxel spacing, and slice thickness often exceeds in-plane resolution. We therefore resample all volumes to $1.5$\,mm isotropic spacing (Section~\ref{sec:pretraining_corpus}), so that a patch or chunk covers the same physical extent regardless of sequence: a 6-slice chunk spans 9\,mm and a 12-slice chunk 18\,mm. Processing a complete volume at once is computationally prohibitive, so the 2.5D and 3D configurations operate on chunks of consecutive slices, which together cover the full volume at evaluation (Section~\ref{sec:embedding_extraction}). The 2D configuration processes one slice at a time and forms patch embeddings from $16{\times}16$-voxel regions; it has no direct access to neighboring slices. The 2.5D configuration processes a chunk of six consecutive slices and uses $1{\times}16{\times}16$-voxel patches. Each patch embedding thus represents one slice, but self-attention operates jointly over the patch embeddings from all six slices and can model through-plane relationships. The 3D configuration processes a chunk of 12 consecutive slices using $4{\times}8{\times}8$-voxel patches, so each patch embedding represents four slices, with self-attention spanning the full 12-slice range. Chunk depths follow TAP-CT~\cite{veenboer2025tapct}: twelve slices is the smallest 3D chunk with more than two patches along the slice direction. In all configurations, each patch embedding covers the same amount of tissue. The 2.5D and 3D configurations use three-dimensional positional embeddings to encode both in-plane location and depth.

Each spatial configuration is trained at two model sizes: ViT-Base (B, 86M parameters) and the smaller ViT-Small (S, 22M parameters). Model names combine the configuration and size, e.g. Juno-3D-B. The main text reports the Base models: the flagship Juno-3D-B and the ablations Juno-2D-B and Juno-2.5D-B. Results for the Small models are reported in Supplementary Sections~\ref{sec:appendix_small} and~\ref{sec:appendix_small_cls}.
Exact architecture dimensions, parameter counts, and computational requirements are reported in Supplementary Section~\ref{sec:supp_checkpoint_selection}.

\subsection{Pretraining corpus and preprocessing}\label{sec:pretraining_corpus}

We pretrained the Juno family on 442{,}900 unlabeled breast MRI volumes from 11{,}260 patients and 27{,}732 examinations acquired at the Netherlands Cancer Institute (NKI) between 2004 and 2025. The corpus includes T1-weighted pre- and post-contrast DCE imaging, T2-weighted imaging, diffusion-weighted imaging and apparent diffusion coefficient (ADC) maps, subtraction series, and Dixon fat--water separated series. Because pretraining is self-supervised, it does not depend on labels: different sequences and enhancement phases of one examination depict the same anatomy under different contrasts, broadening the range of inputs the encoder can represent. Volumes were sampled in proportion to their slice count, and Supplementary Table~\ref{tab:pretraining_sequences} reports the resulting corpus composition. It also consists of multiple acquisition planes, with axial being the most common, followed by coronal and sagittal. The corpus composition and preprocessing are detailed in Supplementary Section~\ref{sec:supp_pretraining_corpus}.

For corpus selection, we included three-dimensional acquisitions that passed institutional quality screening: we excluded localizers, unreadable volumes, volumes missing the required spatial metadata, volumes with only constant pixel values, and acquisitions that could not be reduced to a usable three-dimensional volume, such as 4D MIPs. Each volume was reoriented to a common (LPS) axis convention, which standardises how anatomical directions map onto the image array without changing the acquisition plane, then resampled to $1.5$\,mm isotropic spacing, and intensity normalized. This spacing approximates the mean through-plane spacing of the T1-weighted volumes and is coarser than the in-plane spacing of nearly all volumes (median $0.90$\,mm), balancing spatial detail against storage and compute.

\subsection{Pretraining implementation}

All Juno models were pretrained from random weight initialization on the same corpus and with the same DINOv2 objective. Slices (2D) or chunks of six (2.5D) or twelve slices (3D) were sampled independently and uniformly along the volume's acquisition plane from the resampled volumes, which keep their individual matrix sizes rather than being resized to a common shape (as shown for the 3D case in Figure~\ref{fig:overview}).
Each sampled input then produces two global ($224\times224$) and eight local  ($96\times96$) random-resized crops, with depth dimension either $1$, $6$ or $12$ depending on 2D, 2.5D or 3D configuration. For crop augmentations, we replaced the original DINOv2 transformations designed for natural RGB images with MRI-specific transformations that model acquisition-related intensity variation and common artifacts: smooth multiplicative fields, additive and multiplicative intensity changes, gamma transformations, smoothing or sharpening, Gaussian or Rician noise, and Gibbs ringing. These were chosen to encourage invariance to appearance changes while preserving the underlying anatomy that the student and teacher are trained to represent consistently.

We trained all models using AdamW and a global batch size of 1,024. Juno-3D-B additionally uses query--key normalization and AdamW $\beta_2{=}0.95$, which were required for stable training at this scale. Supplementary Section~\ref{sec:supp_pretraining} reports the model-specific training schedules and implementation details, including crop geometry, objective weights, augmentations, and computational requirements.

\subsection{Evaluation design}
\label{sec:evaluation}

Following the standard evaluation protocol used for DINOv2~\cite{oquab2023dinov2}, we use linear probing as our primary downstream evaluation. The encoder remains frozen while a deliberately simple, task-specific decoder head is trained on its embeddings; thus, the resulting score asks how readily the information needed for a task can be accessed from the representation without adapting the encoder. This provides a measure of embedding quality under fixed evaluation setup, rather than the best performance attainable after end-to-end task-specific optimization.

\subsubsection{Evaluation datasets and tasks}
\label{sec:datasets}

We conduct our evaluation on five breast MRI datasets: MAMA-MIA, Duke, BreastDivider, NKI-Screening, and ACRIN-6698 (Table~\ref{tab:datasets}). MAMA-MIA and BreastDivider are each assembled from several public cohorts; MAMA-MIA combines Duke, ISPY1, ISPY2 and NACT. The 291 MAMA-MIA patients from Duke are also part of the Duke dataset, which we use for FGT segmentation and classification. HR, HER2 and triple-negative status are evaluated on both datasets, so the results for these targets share these patients and are not independent. BreastDivider segmentation retains all contributing centers, so $627$ of its $1{,}509$ patients also appear in Duke and $362$ in MAMA-MIA, where they are evaluated on tumor or fibroglandular tissue rather than breast segmentation. All datasets contain a different combination of sequence types, as shown in Table~\ref{tab:datasets}. MAMA-MIA, Duke and ACRIN-6698 include only patients with breast cancer, whereas NKI-Screening and BreastDivider also include examinations without lesions (Supplementary Table~\ref{tab:task_suite}). 
Because NKI also provides the pretraining corpus, every NKI-Screening patient was excluded from pretraining; the pretraining and downstream cohorts are therefore disjoint at the patient level. 

The segmentation tasks delineate tumors, fibroglandular tissue, or the left and right breasts. The primary classification benchmark comprises 11 task--dataset combinations covering a) global anatomical or image properties, i.e. breast density (mammographic density for Duke, amount of fibroglandular tissue on MRI for NKI-Screening), background parenchymal enhancement, body-mass-index group, and breast implants, and b) visible-pathology targets, i.e. lesion laterality, lesion presence, cancer detection, lesion malignancy, and clinical T stage. 
We additionally examined HER2 and hormone-receptor status, triple-negative breast cancer, and Nottingham grade as secondary molecular and histopathological targets. 

Primary analyses are conducted on the first post-contrast T1 volume from each examination. For datasets with additional sequences, we also compare performance across the available sequence types. Across the task suite, we retained targets that are technically decodable from imaging alone, allowing them to probe the information accessible from frozen representations; the molecular and histopathological targets are particularly challenging secondary tests. Supplementary Sections~\ref{sec:task_suite}--\ref{sec:appendix_task_splits} detail task selection, cohort derivation, and exact split sizes. 

\begin{table}[htbp]
\centering
\caption{\textbf{Downstream evaluation datasets.} Patients, examinations and volumes used for evaluation, counting one volume per available sequence type per examination; not every NKI-Screening examination contains all five. Dots mark the available sequence types; views give the share of volumes per acquisition plane.}
\label{tab:datasets}
\footnotesize
\setlength{\tabcolsep}{4pt}
\newcommand{\yes}{$\bullet$}
\newcommand{\no}{\textcolor{black!30}{$\times$}}
\begin{tabular}{@{}l rrr cccccc rrr@{}}
\toprule
 & & & & \multicolumn{6}{c}{\textbf{Sequence types}} & \multicolumn{3}{c@{}}{\textbf{Views (\%)}} \\
\cmidrule(lr){5-10} \cmidrule(l){11-13}
\textbf{Dataset} & \textbf{Patients} & \textbf{Examinations} & \textbf{Volumes}
  & \textbf{Pre} & \textbf{Post} & \textbf{Sub.} & \textbf{T2w} & \textbf{DWI} & \textbf{ADC}
  & \textbf{Ax.} & \textbf{Sag.} & \textbf{Cor.} \\
\midrule
MAMA-MIA~\cite{garrucho2025mamam} & 1,506 & 1,506 & 3,012 &      & \yes & \yes &      &      &      &  84.4 & 15.6 & \no \\
Duke~\cite{saha2021duke}       &   922 &   922 &   922 &      & \yes &      &      &      &      & 100.0 & \no  & \no \\
BreastDivider~\cite{rokuss2025breastdivider} & 1,509 & 1,509 & 6,036 & \yes & \yes & \yes & \yes &      &      & 100.0 & \no  & \no \\
NKI-Screening                     &   601 & 1,277 & 4,905 & \yes & \yes & \yes &      & \yes & \yes &  89.1 & \no  & 10.9 \\
ACRIN-6698~\cite{newitt2021acrin} &   218 &   218 &   435 &      &      &      &      & \yes & \yes & 100.0 & \no  & \no \\
\bottomrule
\end{tabular}
\end{table}

\FloatBarrier

\subsubsection{Baseline Encoder Models}

To isolate the contribution of the Juno-style pretraining, we compare it to models pretrained on natural images, broad radiology data, MRI, and breast MRI. DINOv2-B~\cite{oquab2023dinov2} is Juno's direct natural-image reference; comparing it with Juno-2D-B asks whether breast MRI pretraining adds information beyond the DINOv2 formulation. Curia~\cite{dancette2025curia}, its successor Curia-2~\cite{saporta2026curia}, and MRI-CORE~\cite{dong2025mri} provide broader medical-imaging references, pretrained on CT and MRI (Curia and Curia-2) or on MRI across multiple anatomies (MRI-CORE). Their comparison with Juno tests whether focusing pretraining on breast MRI adds value beyond this broader exposure. Pillar-0~\cite{agrawal2025pillar0} is pretrained specifically on breast MRI, but with vision--language supervision and for examination-level prediction. It is therefore included for classification but not segmentation, because its released features are not spatially dense. Accordingly, the segmentation comparison includes the three Juno models alongside DINOv2-B, MRI-CORE, Curia, and Curia-2, whereas the classification comparison replaces MRI-CORE, which provides no CLS token, with Pillar-0-BreastMRI.

\begin{table}[t]
\centering
\footnotesize
\setlength{\tabcolsep}{3.5pt}
\newcommand{\sub}[1]{{\color{black!55}(#1)}}
\newcommand{\yes}{$\bullet$}
\caption{\textbf{Evaluated encoders.} Window: pretraining input depth $D$ (slices) and in-plane size $H{\times}W$. Feature use: patch tokens for segmentation, CLS token for classification.}
\label{tab:baselines}
\begin{tabular}{@{}l l l l r l c c@{}}
\toprule
 & & & & \multicolumn{2}{c}{\textbf{Window}} & \multicolumn{2}{c@{}}{\textbf{Feature use}} \\
\cmidrule(lr){5-6} \cmidrule(l){7-8}
\textbf{Model} & \textbf{Pretraining data} & \textbf{Backbone} & \textbf{Objective} & \textbf{$D$} & \textbf{$H{\times}W$} & \textbf{Patch} & \textbf{CLS} \\
\midrule
DINOv2-B~\cite{oquab2023dinov2}   & 142M natural images                 & ViT-B (86M)         & DINOv2                   &   1 & $224^2$  & \yes & \yes \\
MRI-CORE~\cite{dong2025mri}       & 6.9M MRI slices \sub{110K vol.}     & ViT-B (SAM init.)   & DINOv2                   &   1 & $1024^2$ & \yes &      \\
Curia~\cite{dancette2025curia}    & 200M CT/MRI images \sub{150K examinations} & ViT-B (86M) & DINOv2                   &   1 & $512^2$  & \yes & \yes \\
Curia-2~\cite{saporta2026curia}   & 228M CT/MRI slices                   & ViT-B (86M)         & DINOv2                   &   1 & $512^2$  & \yes & \yes \\
Pillar-0~\cite{agrawal2025pillar0} & 218K CT/MRI examinations             & Atlas               & \makecell[l]{Image--report\\contrastive} & 192 & $384^2$  &      & \yes \\
\midrule
\textbf{Juno-3D-B} (ours)         & 443K breast MRI vol.\ \sub{27.7K examinations} & ViT-B (86M) & DINOv2                   &  12 & $224^2$  & \yes & \yes \\
\bottomrule
\end{tabular}
\end{table}

\FloatBarrier

\paragraph{Checkpoint Selection} For each Juno model, we evaluated linear-probe tumor-segmentation Dice on the MAMA-MIA validation split for every 25k-step checkpoint and selected the checkpoint with the highest Dice (Supplementary Section~\ref{sec:supp_checkpoint_selection}).

\paragraph{Data Preprocessing}
\label{sec:embedding_extraction}

Following the preprocessing method of pretraining, all volumes were reoriented to LPS and resampled to $1.5$\,mm isotropic spacing. We then resized each volume in plane to $448{\times}448$ pixels before feature extraction to standardize the in-plane input size across encoders; at $1.5$\,mm spacing this already exceeds the native matrix of every volume, so larger encoder input sizes would add interpolated pixels rather than image information. Pillar-0 is the exception because its released implementation accepts only a fixed $192{\times}384{\times}384$ input. Its volumes were therefore resized in plane to $384{\times}384$ and, unlike those of any other encoder, also interpolated along the slice axis to $192$ slices. The released Pillar-0 pipeline instead pads or crops the slice axis at its native spacing, so the Pillar-0 results reported here may underestimate its performance under its intended preprocessing. Each public model retained its released intensity normalization; Juno used the normalization applied during pretraining. Pillar-0 expects three sequence channels, so the input sequence was repeated across them.

\subsubsection{Downstream implementation}

For all frozen-feature segmentation experiments, we restrict each training, validation, and test volume only along its slice (through-plane) axis, from the first to the last slice containing the target reference mask. We retain all intervening slices and the full in-plane field of view. This focuses the probe on how readily the embeddings support delineation within the known target extent, reducing the burden of rejecting background-only slices. The protocol therefore evaluates segmentation conditional on this reference-defined extent (Supplementary Section~\ref{sec:supp_evaluation_design}).

To keep the evaluation focused on information accessible from frozen features rather than extensive task-specific optimization, all primary downstream heads were trained for a fixed 25-epoch budget (Supplementary Section~\ref{sec:appendix_downstream_optim}). The 2D encoders process each cropped volume slice-wise, without overlap. The 2.5D and 3D encoders cover it with six- or 12-slice windows that span the full $448{\times}448$ in-plane field of view and overlap by 50\% along the slice axis (strides of three and six slices, respectively). Crops shorter than twelve slices are extended to twelve with neighboring slices from the full volume, so that no encoder window requires padding; all encoders are trained and scored on this extended range. Patch-token embeddings from overlapping windows are recombined on a common volume-level token grid by Gaussian-weighted averaging, which in practice blends tokens only along the slice axis. The primary decoder is a linear $1{\times}1{\times}1$ convolution that maps this grid to class logits, followed by trilinear upsampling to the mask grid. We train the decoder with a combination of Dice and cross-entropy losses~\cite{isensee2021nnunet}. The Dice term emphasizes overlap with the target mask, which is particularly useful for small structures such as tumors, while cross-entropy provides voxel-wise supervision. We weight the Dice and cross-entropy terms by 0.7 and 0.3, respectively, and retain the checkpoint with the highest validation Dice for testing.
As a secondary analysis, we train a higher-capacity convolutional decoder for 50 epochs on the same frozen features (Supplementary Section~\ref{sec:decoder_capacity}).

For classification, complete volumes are encoded as bags containing one CLS token per slice for 2D models or per depth chunk for 2.5D and 3D models. The primary classifier uses gated attention-based multiple-instance learning~\cite{ilse2018attention} followed by a linear head. We train it with class-weighted binary cross-entropy, or class-weighted cross-entropy with label smoothing for multiclass targets, and select the checkpoint with the highest validation balanced accuracy for testing. Supplementary Section~\ref{sec:appendix_decoder_group} also includes alternative decoder configurations, specifically mean pooling with a linear head and attention pooling with a multilayer-perceptron head. Patch-token classification with whole-volume and lesion-restricted aggregation is reported in Supplementary Section~\ref{sec:appendix_patch_cls}.

\subsection{Statistical analysis}

Splits were label-stratified at the patient level and fixed across three independently trained decoder seeds: 42, 123 and 456. For NKI-Screening, all examinations of a patient were assigned to the same split. Reported performance is the mean over seeds. Furthermore, we estimate 95\% percentile intervals from 2{,}000 patient-level bootstrap resamples, retaining all examinations of a sampled patient and applying each resample to all three seeds before averaging. Additionally, classification resamples were stratified by class. Model comparisons within a task use paired intervals that apply the same resampled patients to both models (Supplementary Sections~\ref{sec:appendix_seg_paired} and~\ref{sec:appendix_cls_paired}). 

For segmentation, the primary outcome is per-case Dice over the reference-defined slice range: foreground Dice for binary tasks and the mean over the two breast classes for left/right breast segmentation. We summarize it by the arithmetic mean, so that each case counts equally and poor segmentations and complete failures, including empty predictions with a Dice of zero, retain their weight~\cite{maier2024metrics}. For the nnU-Net comparison, we additionally report IoU, 95th-percentile Hausdorff distance (HD95), and mean surface distance, following MAMA-MIA~\cite{garrucho2025mamam}, computed with seg-metrics v1.2.7~\cite{jia2024segmetrics}. Empty predictions are excluded from the two distance metrics, which are undefined without a predicted foreground.

Classification performance is reported as AUROC, macro-averaged over one-versus-rest AUROCs for multiclass targets. An interval excluding 0.50 is taken as evidence of above-chance discrimination.
Lesion prevalence differs substantially between the source cohorts of BreastDivider. Its lesion-presence, cancer-detection and lesion-malignancy tasks are therefore evaluated separately against a baseline using contributing center and study information, together with a within-source sensitivity analysis (Supplementary Section~\ref{sec:appendix_cls_bd_source}). Laterality remains in the primary comparison and is reported against the same baseline. 

\section{Results}

\subsection{Segmentation}
\label{sec:seg_results}

\subsubsection{Frozen-feature segmentation on first post-contrast T1}

Juno-3D-B achieves the highest mean Dice on all three segmentation targets with the primary linear probe (Table~\ref{tab:segmentation}). Because all models are evaluated on the same patients, we compare them with paired patient-level bootstrap intervals; these exclude zero for every released baseline on each target (Supplementary Table~\ref{tab:seg_paired_differences}). On tumor segmentation, Juno-3D-B reaches $0.6838$, compared with $0.6562$ for Curia, the strongest released baseline. Curia and Curia-2 perform similarly across the three tasks; DINOv2-B is competitive for tumor segmentation but lower on breast and FGT.

Within the Base-scale ablations, Juno-3D-B exceeds Juno-2D-B on tumor ($0.6838$ versus $0.6362$), breast ($0.9385$ versus $0.9279$), and FGT segmentation ($0.5696$ versus $0.5483$). Juno-2.5D-B is lower than Juno-2D-B on breast and FGT segmentation and slightly higher on tumor ($0.6398$ versus $0.6362$). The Small-scale ablations show the same ordering (Supplementary Section~\ref{sec:appendix_small}). Representative predictions are shown in Figure~\ref{fig:seg_qualitative}. With a higher-capacity convolutional decoder, Juno-3D-B retains the highest tumor and breast Dice, while FGT Dice converges across the Juno variants and Curia to within $0.010$ (Supplementary Section~\ref{sec:decoder_capacity}). Acquisition-property and lesion-size subgroup analyses are reported in Supplementary Section~\ref{sec:seg_data_axis}; patch-grid resolution is examined in Supplementary Section~\ref{sec:appendix_patch_grid}.

{\def\junoforcedplacement{!htb}\begin{table}[t]
\centering
\caption{\textbf{Frozen-feature segmentation with a linear decoder.} Dice on tumor (MAMA-MIA), left/right breast (BreastDivider) and FGT (Duke), mean over three seeds with the 95\% patient-level bootstrap interval in brackets (2{,}000 resamples of test patients, per-patient Dice averaged over seeds). Best per column in bold.}
\label{tab:segmentation}
\setlength{\tabcolsep}{6pt}
\begin{tabular}{lccc}
\toprule
\textbf{Model} & \textbf{Tumor} & \textbf{Breast (L/R)} & \textbf{FGT} \\
\midrule
Juno-2D-B   & $0.6362$\,{\tiny\textcolor{black!42}{[.609, .664]}} & $0.9279$\,{\tiny\textcolor{black!42}{[.921, .933]}} & $0.5483$\,{\tiny\textcolor{black!42}{[.429, .655]}} \\
Juno-2.5D-B   & $0.6398$\,{\tiny\textcolor{black!42}{[.614, .665]}} & $0.9238$\,{\tiny\textcolor{black!42}{[.917, .929]}} & $0.5417$\,{\tiny\textcolor{black!42}{[.422, .648]}} \\
Juno-3D-B   & $\mathbf{0.6838}$\,{\tiny\textcolor{black!42}{[.659, .708]}} & $\mathbf{0.9385}$\,{\tiny\textcolor{black!42}{[.933, .943]}} & $\mathbf{0.5696}$\,{\tiny\textcolor{black!42}{[.446, .680]}} \\
\midrule
DINOv2-B   & $0.6377$\,{\tiny\textcolor{black!42}{[.614, .661]}} & $0.8752$\,{\tiny\textcolor{black!42}{[.868, .882]}} & $0.5341$\,{\tiny\textcolor{black!42}{[.415, .640]}} \\
MRI-CORE   & $0.5487$\,{\tiny\textcolor{black!42}{[.519, .579]}} & $0.8782$\,{\tiny\textcolor{black!42}{[.870, .885]}} & $0.4059$\,{\tiny\textcolor{black!42}{[.278, .527]}} \\
Curia-B   & $0.6562$\,{\tiny\textcolor{black!42}{[.630, .681]}} & $0.9282$\,{\tiny\textcolor{black!42}{[.922, .933]}} & $0.5474$\,{\tiny\textcolor{black!42}{[.428, .652]}} \\
Curia-2-B   & $0.6557$\,{\tiny\textcolor{black!42}{[.630, .681]}} & $0.9289$\,{\tiny\textcolor{black!42}{[.923, .933]}} & $0.5446$\,{\tiny\textcolor{black!42}{[.422, .654]}} \\
\bottomrule
\end{tabular}
\end{table}
}

\subsubsection{Segmentation across sequence types}
\label{sec:seg_sequencetype}

Breast MRI protocols differ in which sequences they acquire, so we test whether the comparison between encoders holds when the input sequence changes. We evaluate the sequences available in each dataset and train a separate decoder for each sequence using the same architecture and optimization protocol. For NKI-Screening, all sequences are tested on the same examinations, so that differences between sequences are not caused by different test cases. For BreastDivider, each patient has a single left/right mask, annotated on one T1-weighted volume (the first post-contrast phase for 658 of the 1,509 patients, otherwise the pre-contrast or a later post-contrast phase); this mask is used as the target for all of that patient's sequences. Each decoder is trained on the remaining examinations that contain its sequence, so training-set size differs between sequences. Paired differences between each sequence and a reference sequence are given in Supplementary Table~\ref{tab:seg_seq_paired_differences}.

Juno-3D-B has the highest mean Dice on every sequence evaluated, so its segmentation advantage is not specific to first post-contrast T1.

\paragraph{Breast segmentation.}
Juno-3D-B has the highest mean BreastDivider Dice for all four sequence types, from $0.9212$ on subtraction images to $0.9407$ on T2w images (Table~\ref{tab:seg_breastdivider_sequencetype}). T2w yields the highest Dice for every model, although the gain over post-contrast T1 is small for the Juno models. Subtraction yields the lowest, which is to be expected since subtraction suppresses non-enhancing tissue.

{\def\junoforcedplacement{!htb}\begin{table}[t]
\centering
\caption{\textbf{BreastDivider left/right breast segmentation across sequence types.} Dice with one linear decoder per input sequence, mean over three seeds with the 95\% patient-level bootstrap interval in brackets. Best per column in bold.}
\label{tab:seg_breastdivider_sequencetype}
\setlength{\tabcolsep}{3pt}
\begin{tabular}{lcccc}
\toprule
\textbf{Model} & \textbf{Pre} & \textbf{Post1} & \textbf{Sub} & \textbf{T2w} \\
\midrule
Juno-2D-B   & $0.9241$\,{\tiny\textcolor{black!42}{[.918, .929]}} & $0.9279$\,{\tiny\textcolor{black!42}{[.921, .933]}} & $0.8982$\,{\tiny\textcolor{black!42}{[.890, .905]}} & $0.9294$\,{\tiny\textcolor{black!42}{[.922, .935]}} \\
Juno-2.5D-B   & $0.9215$\,{\tiny\textcolor{black!42}{[.915, .927]}} & $0.9238$\,{\tiny\textcolor{black!42}{[.917, .929]}} & $0.8928$\,{\tiny\textcolor{black!42}{[.884, .900]}} & $0.9288$\,{\tiny\textcolor{black!42}{[.922, .934]}} \\
Juno-3D-B   & $\mathbf{0.9370}$\,{\tiny\textcolor{black!42}{[.931, .941]}} & $\mathbf{0.9385}$\,{\tiny\textcolor{black!42}{[.933, .943]}} & $\mathbf{0.9212}$\,{\tiny\textcolor{black!42}{[.913, .927]}} & $\mathbf{0.9407}$\,{\tiny\textcolor{black!42}{[.934, .945]}} \\
\midrule
DINOv2-B   & $0.8760$\,{\tiny\textcolor{black!42}{[.869, .882]}} & $0.8752$\,{\tiny\textcolor{black!42}{[.868, .882]}} & $0.8603$\,{\tiny\textcolor{black!42}{[.852, .867]}} & $0.8883$\,{\tiny\textcolor{black!42}{[.881, .895]}} \\
MRI-CORE   & $0.8755$\,{\tiny\textcolor{black!42}{[.867, .883]}} & $0.8782$\,{\tiny\textcolor{black!42}{[.870, .885]}} & $0.8203$\,{\tiny\textcolor{black!42}{[.808, .831]}} & $0.8923$\,{\tiny\textcolor{black!42}{[.883, .899]}} \\
Curia-B   & $0.9254$\,{\tiny\textcolor{black!42}{[.920, .930]}} & $0.9282$\,{\tiny\textcolor{black!42}{[.922, .933]}} & $0.8915$\,{\tiny\textcolor{black!42}{[.884, .898]}} & $0.9320$\,{\tiny\textcolor{black!42}{[.926, .937]}} \\
Curia-2-B   & $0.9259$\,{\tiny\textcolor{black!42}{[.919, .931]}} & $0.9289$\,{\tiny\textcolor{black!42}{[.923, .933]}} & $0.8960$\,{\tiny\textcolor{black!42}{[.888, .902]}} & $0.9337$\,{\tiny\textcolor{black!42}{[.928, .938]}} \\
\bottomrule
\end{tabular}
\end{table}
}

\paragraph{Tumor segmentation.}
On NKI-Screening, Juno-3D-B has the highest mean Dice on pre-contrast, post-contrast and subtraction inputs (Table~\ref{tab:nki_seg_heap_per_seq}). As expected for enhancing lesions, Dice is highest on post-contrast and subtraction images and lowest on pre-contrast images. MRI-CORE's linear decoder predicts no lesion voxels on pre- and post-contrast inputs. We attribute this to the linear probe failing to train on this small cohort rather than to missing lesion information: MSConv-50 on the same embeddings reaches a Dice of $0.37$ on post-contrast inputs (Supplementary Section~\ref{sec:appendix_nki_seg_msconv}).

On ACRIN-6698, Juno-3D-B has the highest mean Dice on both diffusion inputs, and every model performs better on DWI than ADC. Additional comparisons of subtraction inputs and Small-scale encoders are reported in Supplementary Section~\ref{sec:appendix_seg_sequencetype}.

{\def\junoforcedplacement{!htb}\begin{table}[t]
\centering
\caption{\textbf{Tumor segmentation across sequence types on NKI-Screening and ACRIN-6698.} Dice with one linear decoder per input sequence, mean over three seeds with the 95\% patient-level bootstrap interval in brackets; NKI-Screening sequences share one paired test cohort. Numbers under each NKI-Screening sequence: training/validation/test patients. Best per column in bold.}
\label{tab:nki_seg_heap_per_seq}
\label{tab:acrin_tumor_segmentation}
\footnotesize
\setlength{\tabcolsep}{2.5pt}
\begin{tabular}{lccc@{\hspace{12pt}}cc}
\toprule
 & \multicolumn{3}{c}{\textbf{NKI-Screening}} & \multicolumn{2}{c}{\textbf{ACRIN-6698}} \\
\cmidrule(lr){2-4} \cmidrule(lr){5-6}
\textbf{Model} & \textbf{Pre} & \textbf{Post1} & \textbf{Sub} & \textbf{ADC} & \textbf{DWI-b800} \\
& {\scriptsize 84/18/18} & {\scriptsize 86/18/18} & {\scriptsize 86/18/18} &  &  \\
\midrule
Juno-2D-B & $0.074$\,{\tiny\textcolor{black!42}{[.025, .134]}} & $0.313$\,{\tiny\textcolor{black!42}{[.216, .410]}} & $0.306$\,{\tiny\textcolor{black!42}{[.206, .411]}} & $0.324$\,{\tiny\textcolor{black!42}{[.255, .390]}} & $0.366$\,{\tiny\textcolor{black!42}{[.299, .433]}} \\
Juno-2.5D-B & $0.115$\,{\tiny\textcolor{black!42}{[.049, .188]}} & $0.359$\,{\tiny\textcolor{black!42}{[.262, .456]}} & $0.334$\,{\tiny\textcolor{black!42}{[.234, .428]}} & $0.349$\,{\tiny\textcolor{black!42}{[.275, .420]}} & $0.363$\,{\tiny\textcolor{black!42}{[.296, .430]}} \\
Juno-3D-B & $\mathbf{0.163}$\,{\tiny\textcolor{black!42}{[.091, .241]}} & $\mathbf{0.466}$\,{\tiny\textcolor{black!42}{[.358, .563]}} & $\mathbf{0.462}$\,{\tiny\textcolor{black!42}{[.353, .566]}} & $\mathbf{0.414}$\,{\tiny\textcolor{black!42}{[.339, .487]}} & $\mathbf{0.468}$\,{\tiny\textcolor{black!42}{[.403, .528]}} \\
\midrule
DINOv2-B & $0.074$\,{\tiny\textcolor{black!42}{[.028, .131]}} & $0.290$\,{\tiny\textcolor{black!42}{[.204, .381]}} & $0.294$\,{\tiny\textcolor{black!42}{[.203, .390]}} & $0.302$\,{\tiny\textcolor{black!42}{[.237, .365]}} & $0.400$\,{\tiny\textcolor{black!42}{[.334, .462]}} \\
MRI-CORE & $0.000$\,{\tiny\textcolor{black!42}{[.000, .000]}} & $0.000$\,{\tiny\textcolor{black!42}{[.000, .000]}} & $0.002$\,{\tiny\textcolor{black!42}{[.000, .006]}} & $0.097$\,{\tiny\textcolor{black!42}{[.052, .148]}} & $0.318$\,{\tiny\textcolor{black!42}{[.245, .390]}} \\
Curia-B & $0.067$\,{\tiny\textcolor{black!42}{[.025, .121]}} & $0.313$\,{\tiny\textcolor{black!42}{[.223, .409]}} & $0.317$\,{\tiny\textcolor{black!42}{[.212, .427]}} & $0.325$\,{\tiny\textcolor{black!42}{[.255, .389]}} & $0.403$\,{\tiny\textcolor{black!42}{[.334, .469]}} \\
Curia-2-B & $0.086$\,{\tiny\textcolor{black!42}{[.034, .147]}} & $0.357$\,{\tiny\textcolor{black!42}{[.258, .463]}} & $0.292$\,{\tiny\textcolor{black!42}{[.195, .394]}} & $0.302$\,{\tiny\textcolor{black!42}{[.227, .377]}} & $0.383$\,{\tiny\textcolor{black!42}{[.317, .448]}} \\
\bottomrule
\end{tabular}
\end{table}
}

\subsubsection{Segmentation with limited labeled data}
\label{sec:fewshot}

\begin{figure}[!htb]
    \centering
    \includegraphics[width=0.8\linewidth]{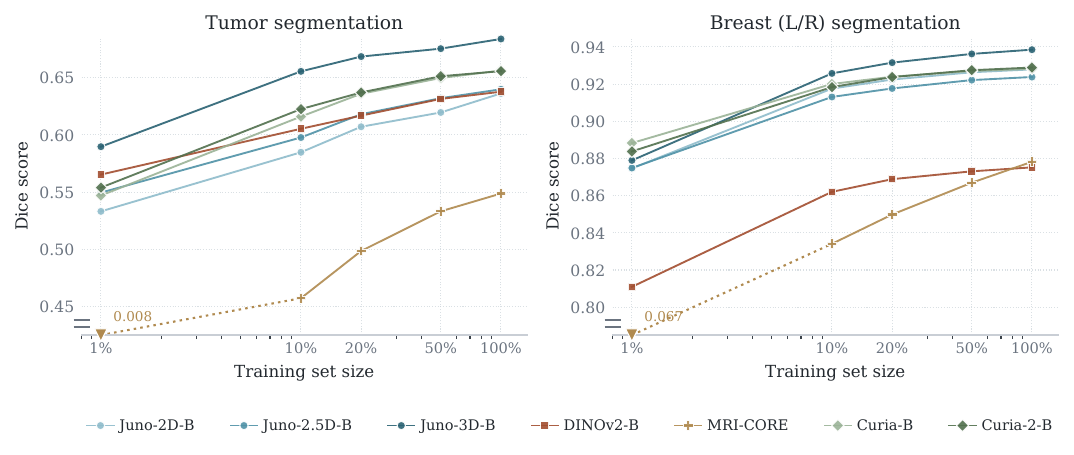}
    \caption{\textbf{Segmentation with limited labeled data.} Linear-decoder Dice for tumor (MAMA-MIA, left) and left/right breast (BreastDivider, right) against the fraction of training labels, mean over three seeds. The y-axes are truncated; a downward triangle marks a value below the range, with its Dice printed beside it.}
    \label{fig:dataset_size}
\end{figure}

Most encoders retain much of their full-data segmentation performance when trained with fewer labels (Figure~\ref{fig:dataset_size}). We reduced the labeled training data to $50\%$, $20\%$, $10\%$, and $1\%$, keeping the test set fixed. At $1\%$, approximately eleven annotated tumor volumes, the Base-scale Juno variants retain $84$--$86\%$ of their full-data tumor Dice; at $10\%$, they retain $92$--$96\%$. Curia and DINOv2 show a similar pattern, with comparatively little improvement between $50\%$ and $100\%$. Juno-3D-B has the highest mean tumor Dice at every training-set size, including $1\%$ ($0.590$ versus $0.565$ for DINOv2-B), and the highest breast Dice from $10\%$ onward; at $1\%$, Curia and Curia-2 are marginally ahead on breast segmentation ($0.888$ and $0.884$ versus $0.879$). MRI-CORE reaches Dice of $0.008$ for tumor and $0.067$ for breast segmentation at $1\%$, but $0.457$ and $0.834$ at $10\%$. On NKI-Screening, its linear decoder shows the same failure to train on small training sets (Supplementary Section~\ref{sec:appendix_nki_seg_msconv}).

\subsubsection{End-to-end tumor segmentation compared with nnU-Net}
\label{sec:nnunet_comparison}

We compare fine-tuned Juno-3D-B with nnU-Net~\cite{isensee2021nnunet}, trained from random initialization. Both use the same five MAMA-MIA folds and $1.5$\,mm isotropic whole-volume evaluation without reference-defined slice cropping. The pretrained Juno encoder is fine-tuned jointly with a randomly initialized Primus decoder~\cite{wald2025primus}, a lightweight transposed-convolution head on the final token grid, for $150$ epochs, while nnU-Net is trained for $1000$ epochs. Training geometry is reported in Supplementary Section~\ref{sec:supp_end_to_end}.

{\def\junoforcedplacement{!htb}\begin{table}[htbp]
\centering
\caption{\textbf{End-to-end MAMA-MIA tumor segmentation: fine-tuned Juno-3D-B versus nnU-Net.} Five-fold cross-validation over $1{,}506$ volumes. Window: training crop and sliding-window inference size in voxels (slices\,$\times$\,height\,$\times$\,width); nnU-Net is trained from scratch; Juno-3D-B is fine-tuned jointly with a Primus decoder. GPU-h: GPU-hours to train one fold's model on a single NVIDIA RTX A6000 (mean over folds); Juno-3D-B pretraining ($855$ H100 GPU-hours, incurred once) is not included. Overall Dice and IoU as mean$_{\pm\,\text{std}}$ over folds; HD95 and MSD in mm (lower is better). Dice by cohort: mean per-case Dice over the out-of-fold predictions of each contributing cohort; the number of volumes is given below each cohort name. Best per metric column in bold.}
\label{tab:nnunet_comparison}
\setlength{\tabcolsep}{2.5pt}
\footnotesize
\begin{tabular}{llc@{\hspace{8pt}}cccc@{\hspace{8pt}}cccc}
\toprule
 & & & \multicolumn{4}{c}{\textbf{All cohorts}} & \multicolumn{4}{c}{\textbf{Dice by cohort}} \\
\cmidrule(lr){4-7} \cmidrule(lr){8-11}
\textbf{Model} & \textbf{Window} & \textbf{GPU-h} & \textbf{Dice} & \textbf{IoU} & \textbf{HD95} & \textbf{MSD} & \textbf{Duke} & \textbf{ISPY1} & \textbf{ISPY2} & \textbf{NACT} \\
 & & &  & & & & {\scriptsize $n{=}291$} & {\scriptsize $n{=}171$} & {\scriptsize $n{=}980$} & {\scriptsize $n{=}64$} \\
\midrule
nnU-Net & $112{\times}128{\times}128$ & $15.0$ & $\mathbf{0.7637}_{\textcolor{black!55}{\pm\,0.0082}}$ & $0.6579_{\textcolor{black!55}{\pm\,0.0093}}$ & $35.23$ & $10.62$ & $0.650$ & $\mathbf{0.758}$ & $\mathbf{0.798}$ & $\mathbf{0.768}$ \\
\midrule
Juno-3D-B & $12{\times}224{\times}224$ & $2.8$ & $0.7456_{\textcolor{black!55}{\pm\,0.0153}}$ & $0.6369_{\textcolor{black!55}{\pm\,0.0168}}$ & $12.67$ & $3.65$ & $0.694$ & $0.719$ & $0.767$ & $0.729$ \\
\phantom{Juno-3D-B} & $24{\times}224{\times}224$ & $6.4$ & $0.7535_{\textcolor{black!55}{\pm\,0.0135}}$ & $0.6477_{\textcolor{black!55}{\pm\,0.0155}}$ & $11.08$ & $3.44$ & $0.701$ & $0.730$ & $0.774$ & $0.738$ \\
\phantom{Juno-3D-B} & $48{\times}224{\times}224$ & $17.0$ & $0.7635_{\textcolor{black!55}{\pm\,0.0128}}$ & $\mathbf{0.6594}_{\textcolor{black!55}{\pm\,0.0156}}$ & $\mathbf{10.02}$ & $\mathbf{3.21}$ & $\mathbf{0.714}$ & $0.738$ & $0.783$ & $0.756$ \\
\bottomrule
\end{tabular}
\end{table}
}

At Juno's $12$-slice pretraining input depth, mean Dice is $0.746$, compared with $0.764$ for nnU-Net (Table~\ref{tab:nnunet_comparison}). Increasing the fine-tuning input depth to $24$ and $48$ slices raises Dice to $0.754$ and $0.764$, respectively. At $48$ slices, the two methods have nearly identical mean Dice ($0.7635$ versus $0.7637$). Among nonempty predictions, Juno has lower HD95 and mean surface distance at every depth, reaching $10.02$ and $3.21$\,mm at $48$ slices, compared with $35.23$ and $10.62$\,mm for nnU-Net. These distances are dominated by distant false-positive regions: nnU-Net predicts a region at least $10$\,cm from the reference lesion in $354$ of $1{,}506$ cases (Supplementary Section~\ref{sec:appendix_whole_volume_errors}).

Each method uses its own training recipe: nnU-Net its self-configured defaults (batch size $3$, $1000$ epochs, $112{\times}128{\times}128$-voxel window), and Juno a batch size of $8$ for $150$ epochs, keeping the $224{\times}224$ in-plane size of its pretraining and varying only the input depth. Training one nnU-Net fold took $15.0$ GPU-hours on an RTX A6000. Fine-tuning Juno-3D-B took $2.8$, $6.4$, and $17.0$ GPU-hours at $12$, $24$, and $48$ slices (Table~\ref{tab:nnunet_comparison}). Juno-3D-B pretraining to the checkpoint used here took $855$ H100 GPU-hours, a one-time cost shared across all downstream tasks. Excluding pretraining, fine-tuning used about one-fifth of nnU-Net's compute at $12$ slices and somewhat more at $48$ slices, where the Dice scores match.

The two methods also show different error profiles. At the $12$-slice input depth, nnU-Net has higher tumor recall and fewer entirely missed lesions, while Juno has higher precision and fewer cases with distant false-positive regions. The cohort comparison also changes direction: Juno has higher Dice on Duke, which has a wide bilateral field of view, while nnU-Net leads on the other cohorts. A similar difference occurs between bilateral and single-breast subsets within ISPY2 (Supplementary Section~\ref{sec:appendix_whole_volume_errors}). These error and field-of-view analyses concern the $12$-slice model; Table~\ref{tab:nnunet_comparison} reports cohort Dice at all evaluated depths.

\newlength{\segqualgap}\setlength{\segqualgap}{10pt}
\newlength{\segqualw}
\newcommand{\segqualscale}{0.82}
\newcommand{\setsegqualw}{%
  \setlength{\segqualw}{\segqualscale\linewidth}%
  \addtolength{\segqualw}{-\segqualgap}%
  \setlength{\segqualw}{0.5\segqualw}%
}

\makeatletter
\newif\ifsegqual@captioned
\newcommand{\segqual@pg}[1]{\getpagerefnumber{segqual:row#1}}
\newcommand{\segqual@ifbreak}[4]{%
  \ifnum\segqual@pg{#1}=\segqual@pg{#2}\relax #4\else #3\fi}
\newcommand{\segqual@fullcaption}{%
  \caption{\textbf{Qualitative linear-decoder segmentation on test cases.} Five equally spaced slices per case; rows show the reference mask and the predictions of Juno-3D-B, DINOv2-B, Curia and MRI-CORE, colored as in the legend. ACRIN-6698 reference masks are the trial's manual tumor outlines on the diffusion images~\cite{newitt2021acrin}.}%
  \label{fig:seg_qualitative}%
  \global\segqual@captionedtrue}
\newcommand{\segqual@caption}{%
  \ifsegqual@captioned
    \caption*{\textbf{Figure~\ref{fig:seg_qualitative} (continued).}}%
  \else
    \segqual@fullcaption
  \fi}
\newcommand{\segqual@legend}{{\small\seglegend}\par\vspace{4pt}}
\newcommand{\segqualrowstartI}{%
  \global\segqual@captionedfalse
  \centering\setsegqualw\label{segqual:row1}%
  \segqual@legend}
\newcommand{\segqualrowstart}[2]{%
  \ContinuedFloat
  \centering\setsegqualw\label{segqual:row#1}%
  \segqual@ifbreak{#2}{#1}{\segqual@legend}{}}
\newcommand{\segqualrowend}[2]{%
  \if\relax\detokenize{#2}\relax
    \segqual@caption
  \else
    \segqual@ifbreak{#1}{#2}{\segqual@caption}{}%
  \fi}
\makeatother

\begin{figure}[!htbp]
    \segqualrowstartI

    \begin{subfigure}[t]{\segqualw}
        \centering
        \includegraphics[width=\linewidth]{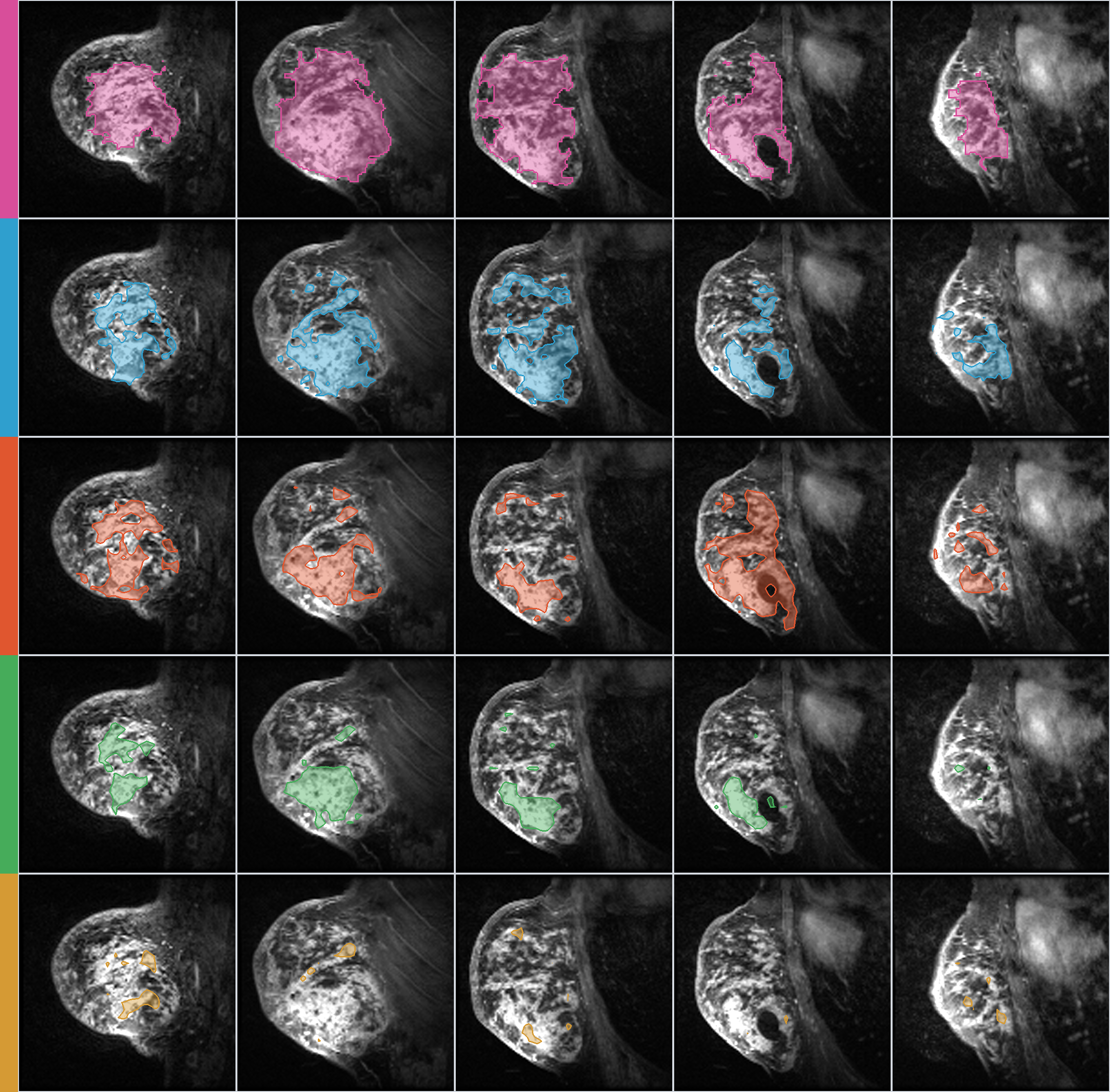}
        \caption{MAMA-MIA tumor, ISPY1 sagittal.}
        \label{fig:seg_qual_mama_ispy1}
    \end{subfigure}\hspace{\segqualgap}%
    \begin{subfigure}[t]{\segqualw}
        \centering
        \includegraphics[width=\linewidth]{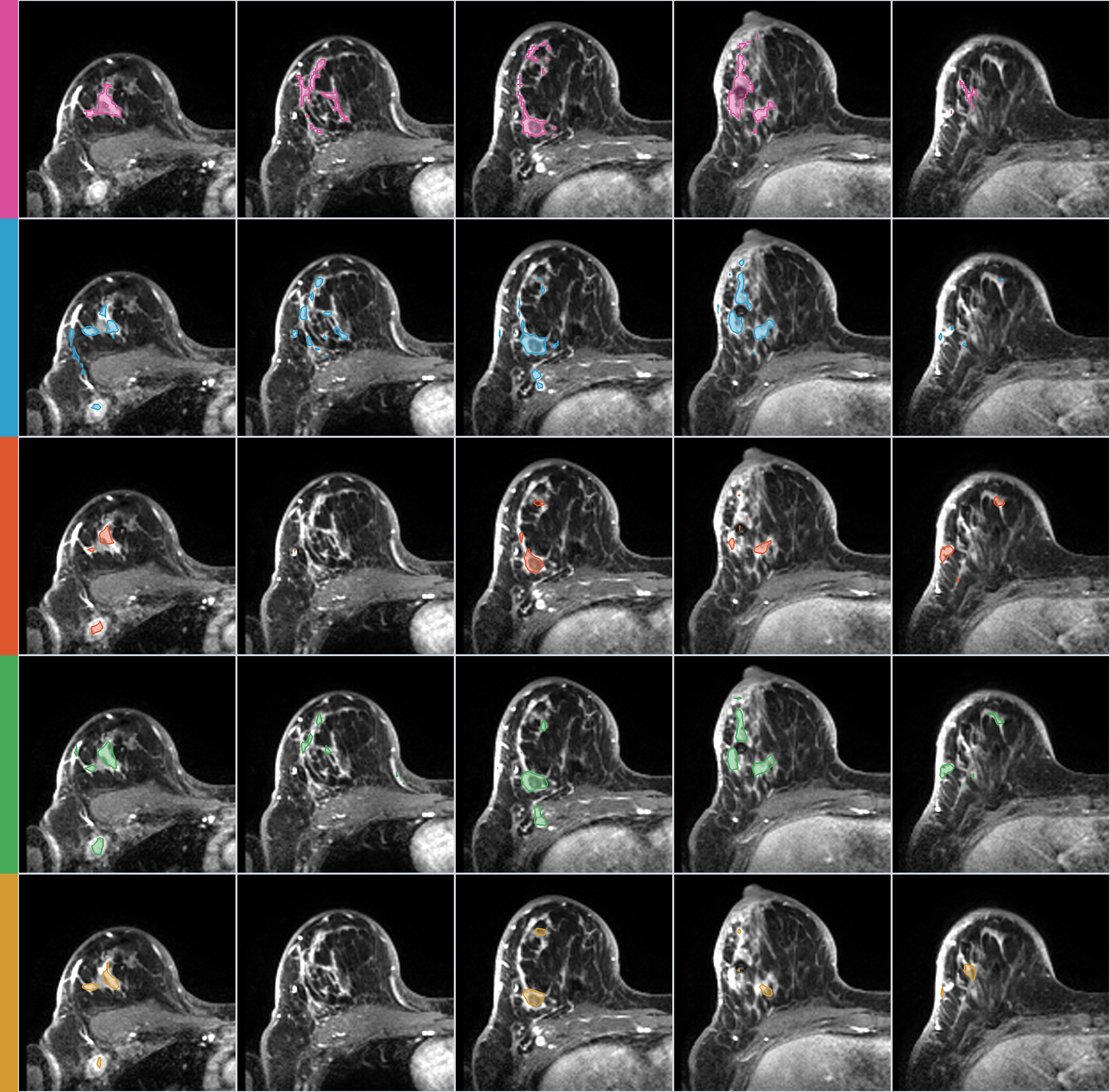}
        \caption{MAMA-MIA tumor, ISPY2 axial.}
        \label{fig:seg_qual_mama_ispy2}
    \end{subfigure}

    \segqualrowend{1}{2}
\end{figure}

\begin{figure}[!htbp]
    \segqualrowstart{2}{1}

    \begin{subfigure}[t]{\segqualw}
        \centering
        \includegraphics[width=\linewidth]{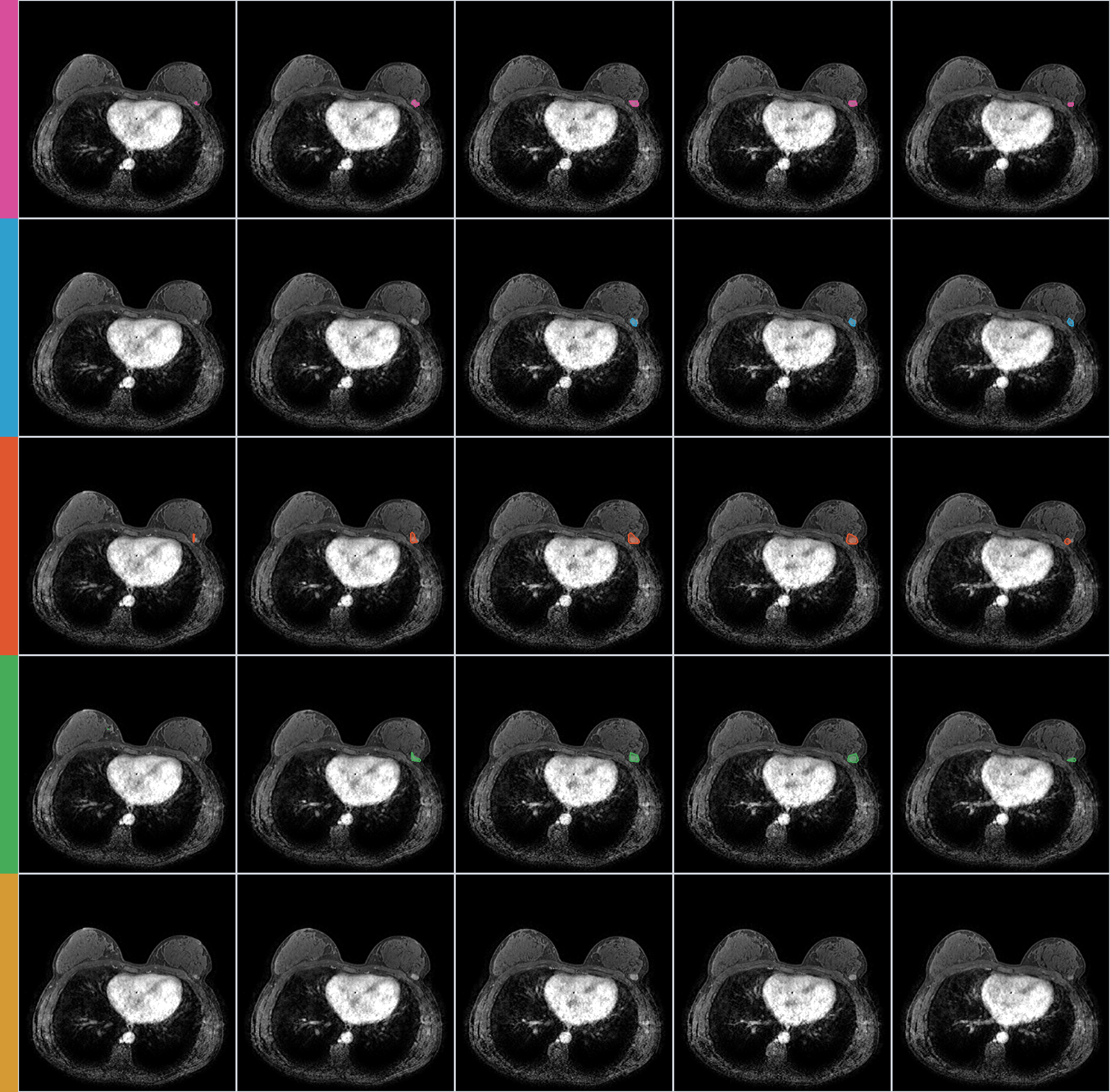}
        \caption{NKI-Screening tumor, T1 post-1.}
        \label{fig:seg_qual_nki_tumor}
    \end{subfigure}\hspace{\segqualgap}%
    \begin{subfigure}[t]{\segqualw}
        \centering
        \includegraphics[width=\linewidth]{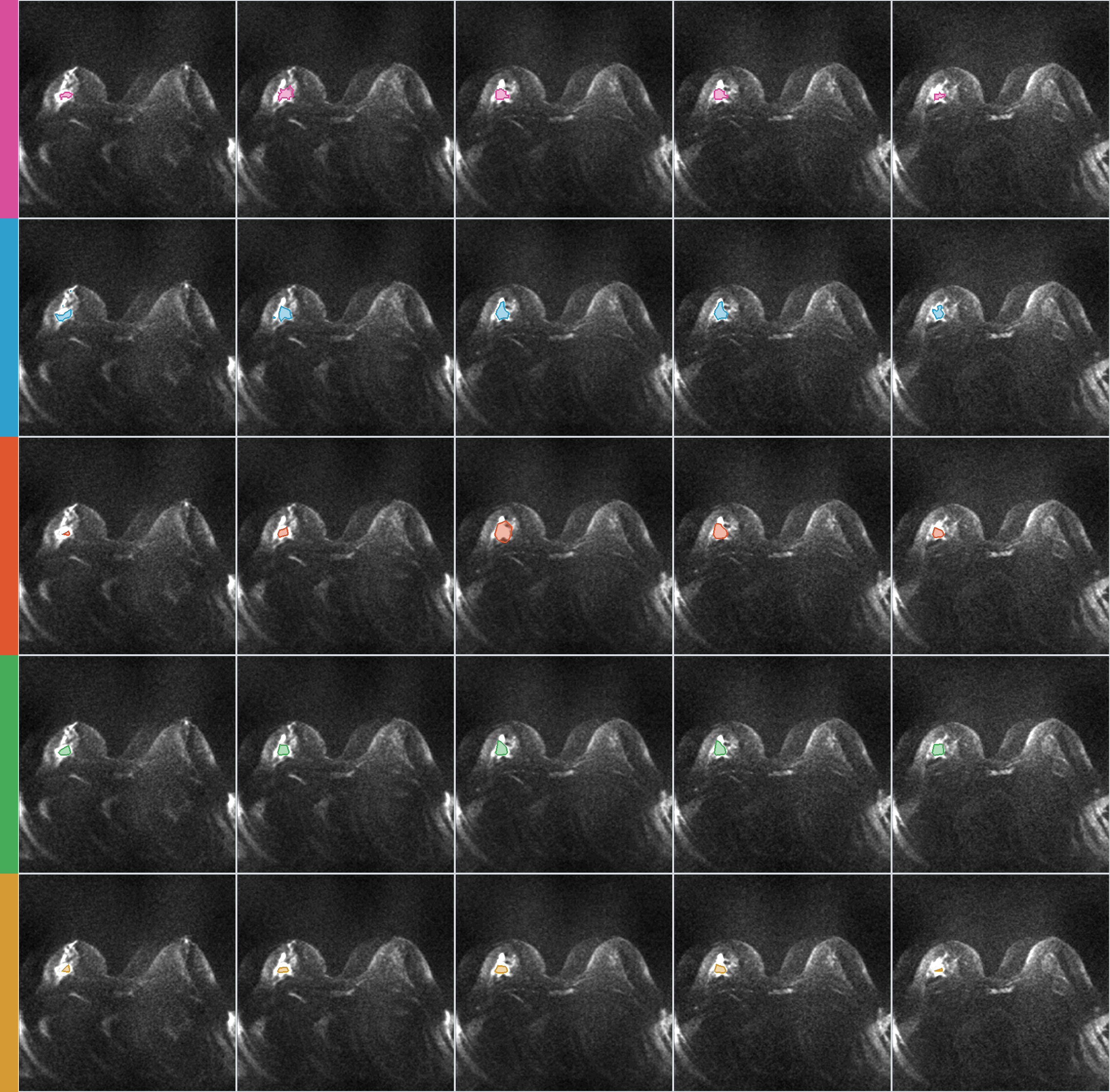}
        \caption{ACRIN-6698 tumor, DWI $b{=}800$.}
        \label{fig:seg_qual_acrin_tumor}
    \end{subfigure}

    \segqualrowend{2}{3}
\end{figure}

\begin{figure}[!htbp]
    \segqualrowstart{3}{2}

    \begin{subfigure}[t]{\segqualw}
        \centering
        \includegraphics[width=\linewidth]{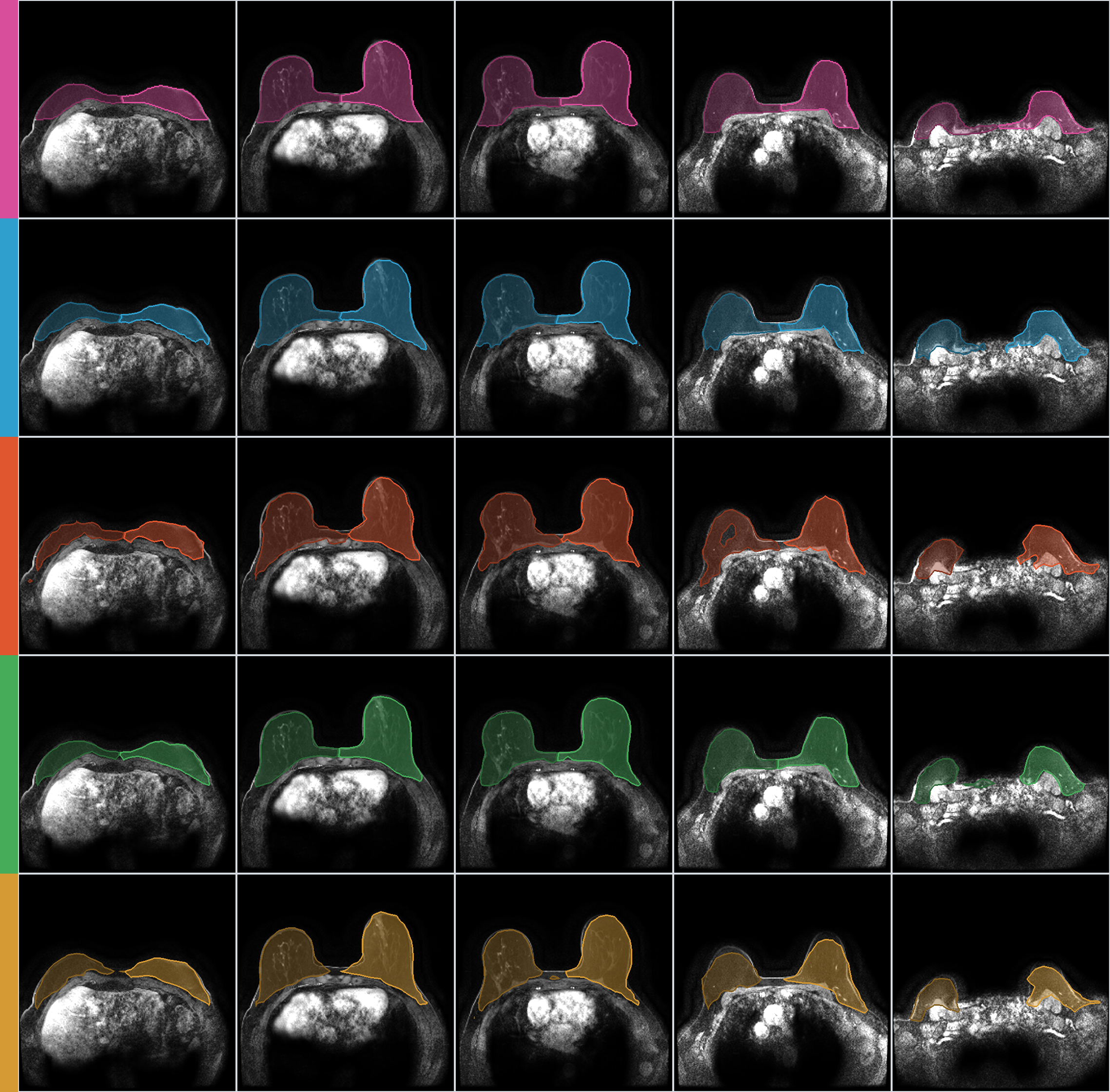}
        \caption{BreastDivider left/right breast, post-1.}
        \label{fig:seg_qual_bd_breast}
    \end{subfigure}\hspace{\segqualgap}%
    \begin{subfigure}[t]{\segqualw}
        \centering
        \includegraphics[width=\linewidth]{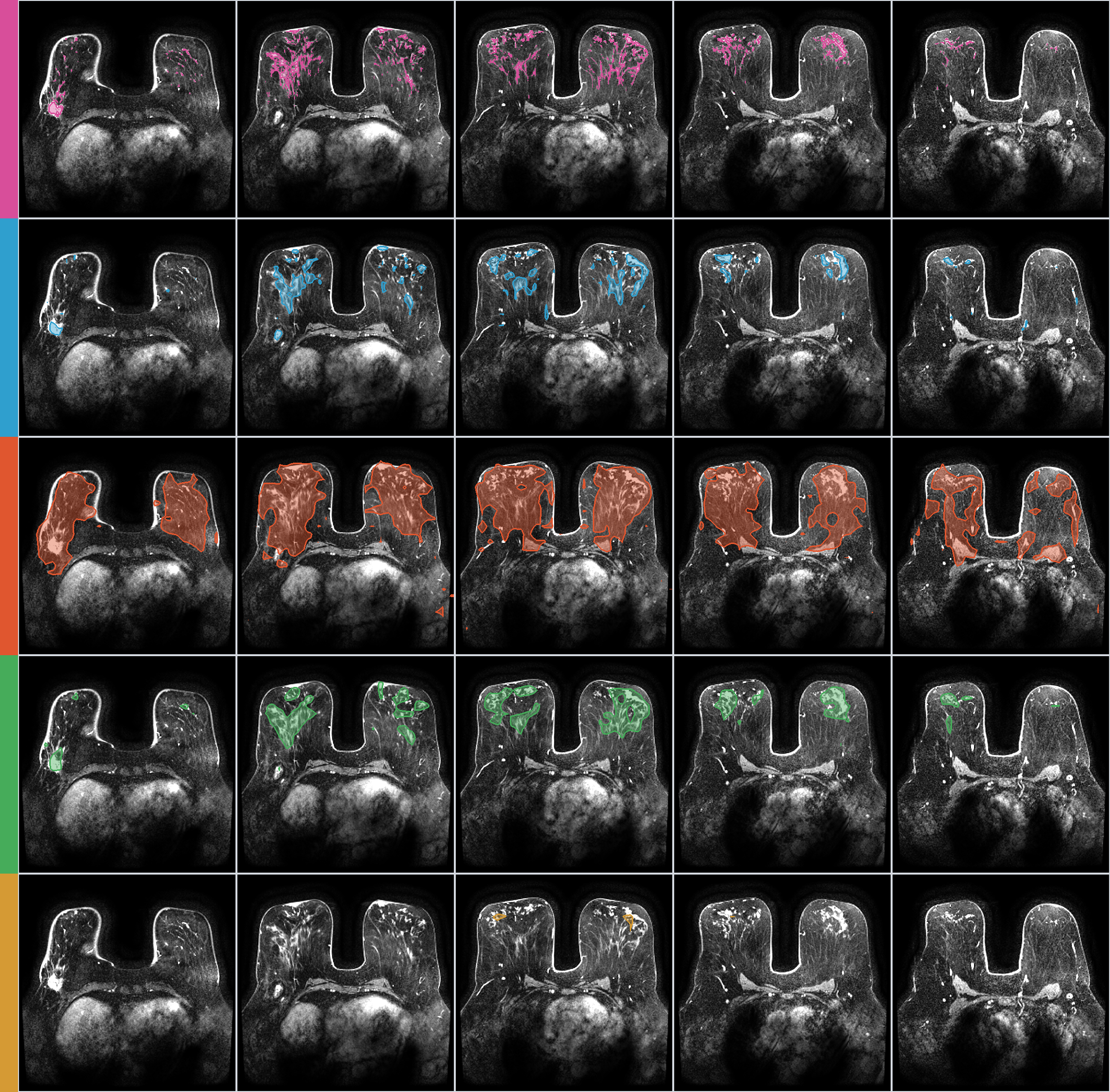}
        \caption{Duke fibroglandular tissue.}
        \label{fig:seg_qual_duke_fgt}
    \end{subfigure}

    \segqualrowend{3}{}
\end{figure}

\FloatBarrier

\subsection{Classification}
\label{sec:cls_results}

Across the evaluated encoders, classification performance follows a recurring task-dependent pattern. Breast density, BMI category, and implant status are accessible from several frozen representations, whereas lesion detection and characterization are weakly captured. Molecular and histopathological targets show little consistent discrimination under the primary CLS-token protocol. These differences between tasks occur across models, while the 3D Juno configuration offers no consistent classification advantage. Acquisition-view and center subgroup analyses are reported in Supplementary Section~\ref{sec:appendix_cls_property}.

The primary ABMIL linear probe comparison covers 11 task--dataset combinations in global anatomical or image attributes (Group~A) and visible pathology (Group~B). Table~\ref{tab:cls_abmil_linear} reports three-seed mean AUROCs and patient-bootstrap $95\%$ intervals; an interval excluding $0.50$ is described as above chance. BreastDivider laterality uses the common six-center classification cohort described in Supplementary Section~\ref{sec:appendix_cohorts}. Cancer detection includes healthy and benign examinations as the negative class.

\begin{figure}[!htbp]
    \centering
    \includegraphics[width=\linewidth]{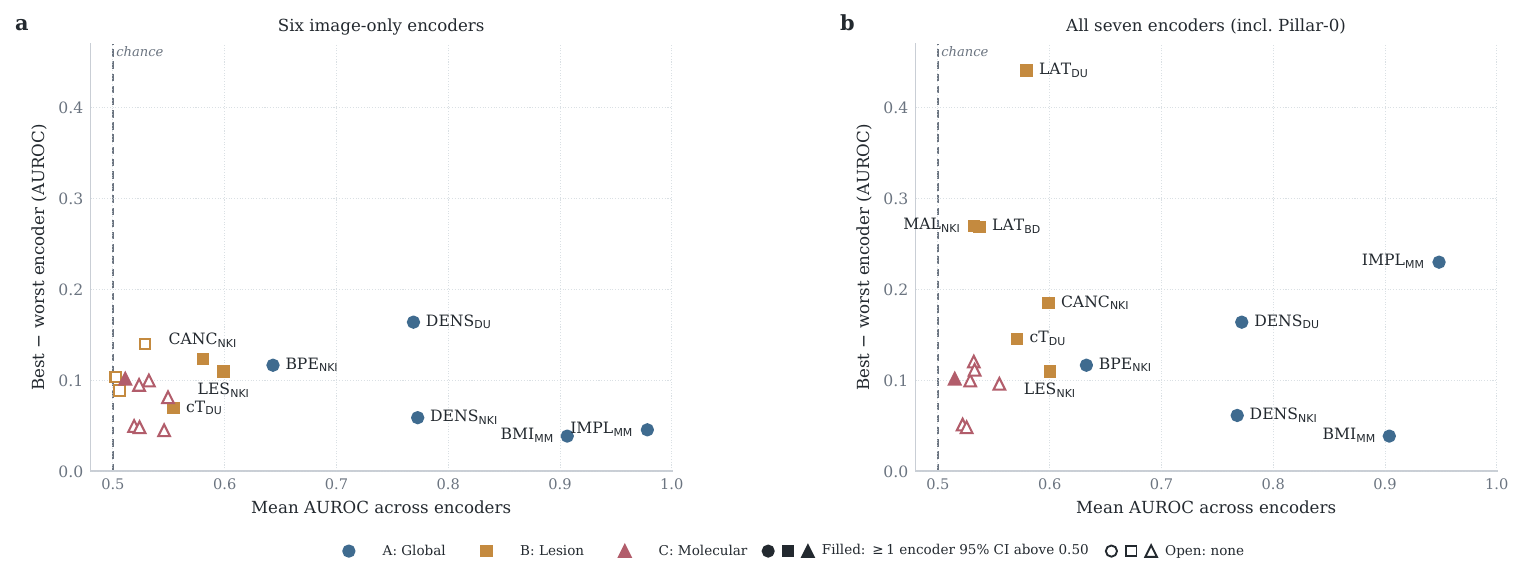}
    \caption{\textbf{Overview of classification performance and spread across encoders.}
Each point is one task--dataset combination (eleven primary Group~A and~B, seven secondary Group~C), from three-seed mean AUROCs with the Attn+Linear decoder.
Abbreviations: LAT, laterality; DENS, breast density; BPE, background parenchymal enhancement; BMI, body mass index group; IMPL, breast implant; LES, lesion presence; CANC, cancer detection; MAL, lesion malignancy; cT, clinical T stage.
Subscripts: DU, Duke; BD, BreastDivider; NKI, NKI-Screening; MM, MAMA-MIA.}
    \label{fig:cls_decodability}
\end{figure}

Figure~\ref{fig:cls_decodability} summarizes task performance and the spread between encoders, including the secondary Group~C molecular targets, without and with Pillar-0. Among the six image-only encoders, BMI and implant status combine high mean AUROC with little separation, breast density on Duke shows the largest spread among tasks above chance, and most molecular and histopathological targets have near-chance mean AUROC. Including Pillar-0 widens the spread mainly for laterality on Duke and BreastDivider and lesion malignancy on NKI-Screening, where Pillar-0 is the strongest encoder, and for implant status, where it is the weakest. Between-model variation relative to decoder-seed variation is reported in Supplementary Section~\ref{sec:appendix_cls_variation}; patient-level uncertainty is assessed separately through the bootstrap intervals and paired comparisons (Supplementary Section~\ref{sec:appendix_cls_paired}).

\subsubsection{Frozen-feature classification on first post-contrast}

\begin{table}[!htbp]
\centering
\caption{\textbf{Classification with the Attn+Linear decoder, Groups A and B.} AUROC as mean over three seeds with the 95\% patient-level bootstrap interval in brackets. Inputs are first post-contrast T1, evaluated on all test examinations of each task. Bold: best per column when its interval excludes 0.50.}
\label{tab:cls_abmil_linear}
\footnotesize
\setlength{\tabcolsep}{3pt}
\renewcommand{\arraystretch}{1.0}
\begin{subtable}{\linewidth}
\centering
\caption{Global anatomy and acquisition attributes.}
\begin{tabular}{lcccccc}
\toprule
\textbf{Model} & \makecell{\textbf{Breast}\\\textbf{density}\\[1pt]{\tiny Duke}} & \makecell{\textbf{Breast}\\\textbf{density}\\[1pt]{\tiny NKI-Screening}} & \makecell{\textbf{BPE}\\[1pt]{\tiny NKI-Screening}} & \makecell{\textbf{BMI}\\\textbf{group}\\[1pt]{\tiny MAMA-MIA}} & \makecell{\textbf{Breast}\\\textbf{implant}\\[1pt]{\tiny MAMA-MIA}} & \\
\cmidrule(l){1-7}
Juno-2D-B & $\mathbf{0.82}$\,{\tiny\textcolor{black!42}{[.67, .94]}} & $0.79$\,{\tiny\textcolor{black!42}{[.72, .86]}} & $0.69$\,{\tiny\textcolor{black!42}{[.56, .79]}} & $0.91$\,{\tiny\textcolor{black!42}{[.86, .95]}} & $0.97$\,{\tiny\textcolor{black!42}{[.90, 1.00]}} & \\
Juno-2.5D-B & $0.82$\,{\tiny\textcolor{black!42}{[.67, .94]}} & $0.77$\,{\tiny\textcolor{black!42}{[.69, .83]}} & $0.64$\,{\tiny\textcolor{black!42}{[.49, .79]}} & $0.90$\,{\tiny\textcolor{black!42}{[.84, .95]}} & $\mathbf{1.00}$\,{\tiny\textcolor{black!42}{[1.00, 1.00]}} & \\
Juno-3D-B & $0.81$\,{\tiny\textcolor{black!42}{[.64, .94]}} & $0.76$\,{\tiny\textcolor{black!42}{[.68, .82]}} & $\mathbf{0.69}$\,{\tiny\textcolor{black!42}{[.58, .79]}} & $0.90$\,{\tiny\textcolor{black!42}{[.85, .95]}} & $0.95$\,{\tiny\textcolor{black!42}{[.86, 1.00]}} & \\
\addlinespace[1pt]
DINOv2-B & $0.66$\,{\tiny\textcolor{black!42}{[.48, .83]}} & $0.78$\,{\tiny\textcolor{black!42}{[.70, .84]}} & $0.60$\,{\tiny\textcolor{black!42}{[.49, .70]}} & $0.89$\,{\tiny\textcolor{black!42}{[.83, .93]}} & $0.98$\,{\tiny\textcolor{black!42}{[.95, 1.00]}} & \\
Curia-B & $0.75$\,{\tiny\textcolor{black!42}{[.58, .89]}} & $\mathbf{0.80}$\,{\tiny\textcolor{black!42}{[.74, .86]}} & $0.68$\,{\tiny\textcolor{black!42}{[.55, .77]}} & $\mathbf{0.92}$\,{\tiny\textcolor{black!42}{[.88, .96]}} & $\mathbf{1.00}$\,{\tiny\textcolor{black!42}{[1.00, 1.00]}} & \\
Curia-2-B & $0.76$\,{\tiny\textcolor{black!42}{[.57, .91]}} & $0.74$\,{\tiny\textcolor{black!42}{[.66, .81]}} & $0.57$\,{\tiny\textcolor{black!42}{[.45, .69]}} & $0.92$\,{\tiny\textcolor{black!42}{[.87, .96]}} & $0.97$\,{\tiny\textcolor{black!42}{[.93, 1.00]}} & \\
Pillar-0 & $0.79$\,{\tiny\textcolor{black!42}{[.61, .93]}} & $0.74$\,{\tiny\textcolor{black!42}{[.66, .81]}} & $0.57$\,{\tiny\textcolor{black!42}{[.47, .68]}} & $0.89$\,{\tiny\textcolor{black!42}{[.83, .94]}} & $0.77$\,{\tiny\textcolor{black!42}{[.44, .97]}} & \\
\bottomrule
\end{tabular}
\end{subtable}

\vspace{6pt}

\begin{subtable}{\linewidth}
\centering
\caption{Lesion detection and characterization tasks.}
\begin{tabular}{lcccccc}
\toprule
\textbf{Model} & \makecell{\textbf{Laterality}\\[1pt]{\tiny Duke}} & \makecell{\textbf{Laterality}\\[1pt]{\tiny BreastDivider}} & \makecell{\textbf{Lesion}\\\textbf{presence}\\[1pt]{\tiny NKI-Screening}} & \makecell{\textbf{Cancer}\\\textbf{detection}\\[1pt]{\tiny NKI-Screening}} & \makecell{\textbf{Lesion}\\\textbf{malignancy}\\[1pt]{\tiny NKI-Screening}} & \makecell{\textbf{Clinical}\\\textbf{T stage}\\[1pt]{\tiny Duke}} \\
\cmidrule(l){1-7}
Juno-2D-B & $0.56$\,{\tiny\textcolor{black!42}{[.45, .66]}} & $0.55$\,{\tiny\textcolor{black!42}{[.42, .69]}} & $0.59$\,{\tiny\textcolor{black!42}{[.502, .68]}} & $0.56$\,{\tiny\textcolor{black!42}{[.44, .68]}} & $0.53$\,{\tiny\textcolor{black!42}{[.38, .66]}} & $0.54$\,{\tiny\textcolor{black!42}{[.46, .61]}} \\
Juno-2.5D-B & $0.58$\,{\tiny\textcolor{black!42}{[.47, .68]}} & $0.51$\,{\tiny\textcolor{black!42}{[.37, .65]}} & $\mathbf{0.66}$\,{\tiny\textcolor{black!42}{[.60, .73]}} & $0.59$\,{\tiny\textcolor{black!42}{[.47, .71]}} & $0.51$\,{\tiny\textcolor{black!42}{[.35, .66]}} & $0.55$\,{\tiny\textcolor{black!42}{[.49, .62]}} \\
Juno-3D-B & $0.44$\,{\tiny\textcolor{black!42}{[.35, .54]}} & $0.49$\,{\tiny\textcolor{black!42}{[.35, .64]}} & $0.55$\,{\tiny\textcolor{black!42}{[.48, .64]}} & $0.52$\,{\tiny\textcolor{black!42}{[.40, .65]}} & $0.47$\,{\tiny\textcolor{black!42}{[.33, .61]}} & $0.59$\,{\tiny\textcolor{black!42}{[.53, .66]}} \\
\addlinespace[1pt]
DINOv2-B & $0.48$\,{\tiny\textcolor{black!42}{[.40, .56]}} & $0.51$\,{\tiny\textcolor{black!42}{[.38, .63]}} & $0.65$\,{\tiny\textcolor{black!42}{[.57, .72]}} & $0.53$\,{\tiny\textcolor{black!42}{[.43, .63]}} & $0.52$\,{\tiny\textcolor{black!42}{[.39, .64]}} & $0.54$\,{\tiny\textcolor{black!42}{[.48, .59]}} \\
Curia-B & $0.53$\,{\tiny\textcolor{black!42}{[.45, .61]}} & $0.46$\,{\tiny\textcolor{black!42}{[.35, .57]}} & $0.58$\,{\tiny\textcolor{black!42}{[.497, .67]}} & $0.65$\,{\tiny\textcolor{black!42}{[.53, .75]}} & $0.55$\,{\tiny\textcolor{black!42}{[.43, .66]}} & $0.53$\,{\tiny\textcolor{black!42}{[.46, .60]}} \\
Curia-2-B & $0.58$\,{\tiny\textcolor{black!42}{[.47, .69]}} & $0.53$\,{\tiny\textcolor{black!42}{[.40, .65]}} & $0.57$\,{\tiny\textcolor{black!42}{[.49, .65]}} & $0.63$\,{\tiny\textcolor{black!42}{[.502, .74]}} & $0.44$\,{\tiny\textcolor{black!42}{[.33, .57]}} & $0.58$\,{\tiny\textcolor{black!42}{[.51, .65]}} \\
Pillar-0 & $\mathbf{0.88}$\,{\tiny\textcolor{black!42}{[.81, .94]}} & $\mathbf{0.73}$\,{\tiny\textcolor{black!42}{[.59, .84]}} & $0.61$\,{\tiny\textcolor{black!42}{[.52, .68]}} & $\mathbf{0.71}$\,{\tiny\textcolor{black!42}{[.58, .83]}} & $\mathbf{0.71}$\,{\tiny\textcolor{black!42}{[.61, .81]}} & $\mathbf{0.67}$\,{\tiny\textcolor{black!42}{[.60, .74]}} \\
\bottomrule
\end{tabular}
\end{subtable}
\end{table}

\paragraph{Global attributes.} Breast density, BMI category, and implant status are decodable above chance by most encoders. Implant AUROC is $0.95$--$1.00$ for most models. BPE is more selective: only Juno-2D-B, Juno-3D-B, and Curia have intervals excluding chance. Juno's Base variants have the highest breast-density estimates on Duke ($0.81$--$0.82$), while Curia has the highest estimate on NKI-Screening ($0.80$).

\paragraph{Lesion detection and characterization.}
Lesion targets are where the report-supervised Pillar-0 separates most clearly from the image-only encoders. For lesion laterality, Pillar-0 reaches AUROCs of $0.88$ on Duke and $0.73$ on BreastDivider, where it retains $0.70$ when evaluated within data sources (Supplementary Section~\ref{sec:appendix_cls_bd_source}). None of the image-only self-supervised encoders exceeds chance for laterality on either cohort; the highest on Duke are Juno-2.5D-B and Curia-2-B ($0.58$).

On NKI-Screening, lesion presence is decoded above chance by several encoders, highest for Juno-2.5D-B ($0.66$) and DINOv2-B ($0.65$). Among the image-only encoders, only Curia and Curia-2 exceed chance for cancer detection, and none exceeds chance for lesion malignancy. Pillar-0 achieves above-chance AUROC for cancer detection and lesion malignancy on NKI-Screening; its relative performance on lesion tasks varies with the classification head (Supplementary Section~\ref{sec:appendix_decoder_group}).
In the supplementary BreastDivider analysis, source membership alone reaches AUROCs of $0.81$, $0.74$ and $0.74$ for lesion presence, cancer detection and lesion malignancy, comparable to the image models' pooled AUROCs; within sources, image-model AUROCs ($0.46$--$0.65$) are similar to those on NKI-Screening (Supplementary Section~\ref{sec:appendix_cls_bd_source}).

Clinical T stage, evaluated on Duke, is difficult across models; intervals exclude chance only for Pillar-0 ($0.67$), Juno-3D-B ($0.59$), and Curia-2 ($0.58$).

\paragraph{Molecular and histopathological targets.}
The secondary Group~C tasks show little consistent discrimination under the primary CLS-token protocol: AUROCs range from $0.45$ to $0.59$, and only 1 of 49 model--task combinations, DINOv2-B for HER2 status on MAMA-MIA, has an interval excluding chance (Supplementary Section~\ref{sec:appendix_cls_group_c}). Above-chance results vary across cohorts and decoder choices. Whole-volume patch aggregation likewise provides little consistent discrimination, whereas restricting aggregation to annotated lesions improves several targets, most consistently triple-negative status on both MAMA-MIA and Duke, which share $20\%$ of MAMA-MIA's patients (Supplementary Table~\ref{tab:patch_cls_c}).

Model ordering also varies with the classification head (Supplementary Section~\ref{sec:appendix_decoder_group}); 3D Juno shows no consistent classification advantage over 2D across the evaluated heads.

\subsubsection{Classification across sequence types}
\label{sec:cls_sequencetype}

Breast MRI sequences depict complementary tissue properties, so a target may be better captured on a sequence other than first post-contrast T1. We therefore test, for each target, how well it can be decoded from each input sequence. On NKI-Screening, we train one decoder per input sequence and score all sequences on the same examinations, those in which all five sequences are available (Figure~\ref{fig:cls_nki_heap_per_seq_heatmap}). Paired differences from first post-contrast T1 are given in Supplementary Table~\ref{tab:cls_nki_seq_paired_differences}. Across the seven encoders shown, mean AUROC on pre-contrast and subtraction differs from first post-contrast T1 by at most $0.04$ per task. ADC gives the highest breast-density AUROC for every encoder, averaging $0.84$ compared with $0.77$ for first post-contrast T1. DWI and ADC also improve BPE, with mean AUROCs of $0.70$ and $0.71$ compared with $0.64$ on first post-contrast T1. These are the only model-averaged sequence differences whose paired intervals exclude zero.

Malignancy AUROCs for the image-only encoders remain between $0.38$ and $0.58$ across sequences. Pillar-0 is the strongest malignancy encoder on first post-contrast T1 and subtraction ($0.68$ and $0.75$). Sequence comparisons for BreastDivider and ACRIN-6698, and pooled-sequence training on NKI-Screening, are reported in Supplementary Sections~\ref{sec:appendix_cls_sequencetype} and~\ref{sec:appendix_nki_pooled}, respectively.

\begin{figure}[htbp]
    \centering
    \includegraphics[width=0.96\linewidth]{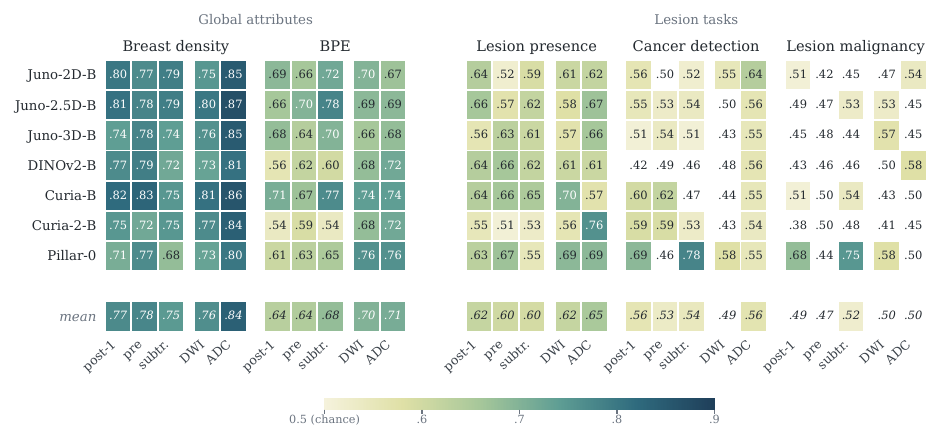}
    \caption{\textbf{NKI-Screening classification across sequence types.} AUROC with one Attn+Linear decoder per input sequence, mean over three seeds. All sequences are scored on the same test examinations, those in which all five sequences are available. Color runs from white at or below chance (0.50) to dark at 0.90; the italic bottom row is the mean over models.}
    \label{fig:cls_nki_heap_per_seq_heatmap}
\end{figure}

\section{Discussion}

Juno provides strong breast MRI segmentation performance with a frozen encoder, and its 3D configuration consistently outperforms its 2D and 2.5D counterparts on tumor, breast, and FGT segmentation. Classification depends more on the target, with generally strong performance on global attributes (Group~A), weak performance on lesion targets (Group~B), and limited discrimination on molecular and histopathological targets (Group~C), and does not consistently improve with 3D processing. The benchmark thus shows which breast MRI tasks current frozen representations support, which reveal differences between encoders, and which remain challenging across encoders.

\subsection{Juno-3D supports accurate segmentation with limited annotations}

Within Juno, the consistent segmentation gains at both Base and Small scales support 3D processing as a useful design choice for breast MRI segmentation. Juno-3D-B also exceeds Curia on all three primary tasks, despite Curia's substantially larger CT/MRI pretraining corpus~\cite{dancette2025curia}. The 2.5D configuration does not reproduce that gain: it matches Juno-2D-B on tumor and trails it on breast and FGT, suggesting that access to neighboring slices alone is insufficient. TAP-CT likewise found segmentation gains without consistent classification gains~\cite{veenboer2025tapct}, suggesting that the value of volumetric processing for segmentation extends across CT and breast MRI. The performance gap between DINOv2-B and the domain-specific encoders was largest for breast segmentation. Delineating the breast requires separating MRI tissue types and boundaries such as the chest wall, which may benefit more from domain-specific features, whereas on first post-contrast T1, enhancement can make a tumor stand out from surrounding tissue for generic features sensitive to local contrast.

These spatial representations also support segmentation development with small annotated training sets. With approximately eleven annotated tumor volumes, the Juno configurations retain most of their full-data Dice, with similar retention for Curia and DINOv2. One potential application is model-assisted annotation, in which predictions from an initial segmentation head provide starting points for expert correction and expansion of the annotated dataset.

For the sequences and segmentation tasks evaluated here, the same frozen encoder can be reused across anatomical, contrast-enhanced, and diffusion inputs with sequence-specific decoders, and retains its advantage over the other encoders on each. MRI-CORE and Pillar-0 also use multiple MRI sequences during pretraining, but expose slice-wise features and examination-level embeddings, respectively~\cite{dong2025mri,agrawal2025pillar0}. Juno combines this breadth of sequence exposure with volumetric spatial features for breast MRI segmentation.

\subsection{Fine-tuning achieves tumor segmentation comparable to nnU-Net}

End-to-end fine-tuning substantially extends Juno's segmentation capabilities beyond the frozen-probe setting. Pretrained volumetric transformers have been adapted to segmentation through multiscale convolutional decoding, trainable feature adapters, and query-based approaches such as SEoMT~\cite{hatamizadeh2022unetr,xu2025generalizable,spectre2025}. Here, joint fine-tuning with a lightweight Primus decoder~\cite{wald2025primus} at the original input depth achieves mean Dice close to nnU-Net~\cite{isensee2021nnunet} ($0.746$ versus $0.764$), using approximately one-fifth of its downstream training time. Increasing the input depth closes the remaining Dice gap, with downstream training time slightly above that of nnU-Net. These results demonstrate the value of Juno's pretrained representations for task-specific segmentation, with fine-tuning reaching mean Dice on par with nnU-Net.

At the original $12$-slice input depth, nnU-Net misses fewer lesions, whereas Juno produces fewer distant false-positive cases, which account for nnU-Net's higher HD95 and mean surface distance; missed lesions, by contrast, are not penalized by these distance metrics. Juno's relative performance is also better in the bilateral subsets, suggesting that its wider in-plane window may help retain relevant spatial context. These complementary error profiles support evaluating segmentation with measures of overlap, boundary accuracy, and lesion detection, matched to the intended application~\cite{maier2024metrics}.

\subsection{Frozen encoders capture global attributes but struggle with lesion characterization}

Beyond segmentation, the classification benchmark identifies global breast and image attributes as a shared strength of the evaluated frozen encoders. Breast density, BMI, and implant status are decodable above chance by most encoders, whereas cancer detection and malignancy prediction remain weak for the image-only models.

Classification performance varied by input sequence and target, with no sequence consistently performing best. BPE prediction was similar on pre- and post-contrast T1. Since pre-contrast T1 is acquired before contrast administration, the encoders may be using features associated with BPE, such as the amount and composition of fibroglandular tissue, which change with menopausal status~\cite{you2018bpe,liao2020bpe}. Fibroglandular tissue is visible on pre-contrast T1 and may be easier to distinguish from fat on ADC maps derived from fat-suppressed diffusion images. This could help explain why ADC improved prediction of both breast density and BPE. For lesion tasks, no sequence consistently improved on first post-contrast T1 across encoders, suggesting that the limitation lies in how lesion information is extracted and aggregated rather than in the input contrast.

\subsection{Aggregation and pretraining may constrain lesion classification}

The weak lesion classification under any sequence type may partly reflect how local features are combined into examination-level predictions. Density and implants affect substantial parts of the image and are decodable by most encoders. Lesion characterization may depend on a small region whose contribution is diluted when features from slices or chunks are aggregated. Learned inter-slice aggregation is one alternative: the Medical Slice Transformer combines frozen 2D DINOv2 slice features through a transformer for breast MRI diagnosis~\cite{mullerfranzes2025mst}. Curia uses masked pooling to aggregate features within regions of interest for lung and kidney lesion classification~\cite{dancette2025curia}. Our supplementary analysis similarly shows that lesion-restricted pooling improves selected molecular and histopathological predictions, although discrimination remains modest (Supplementary Section~\ref{sec:appendix_patch_cls}). Similar findings in chest radiography show that features pooled within annotated lesions support small-lesion discrimination more effectively than global image embeddings across both image-only and vision-language encoders~\cite{muthyala2026frozen}. Related difficulties have been reported in CT, where focal abnormalities were classified less accurately than diffuse abnormalities across several frozen encoders, and more expressive aggregation did not close this gap~\cite{tagscherer2026organabnormality}. A frozen-feature benchmark of 3D CT foundation models likewise found that detectability depended mainly on a finding's contrast with surrounding tissue and its spatial extent, with small, low-contrast focal lesions difficult for all evaluated encoders~\cite{chevli2026big}.

Beyond aggregation, pretraining objectives and supervision may influence which lesion characteristics are accessible for examination-level prediction. Masked-prediction objectives, such as the iBOT term in DINOv2-style pretraining, may underrepresent sparse pathology that cannot be predicted from surrounding anatomy~\cite{drexel2026predictability}, whereas in chest radiography, increasing the weight of masked-patch learning within DINOv2-style pretraining improved disease classification~\cite{yang2025chexfound}. Pillar-0's stronger performance on laterality and NKI-Screening malignancy prediction also suggests a potential benefit from report supervision, which explicitly emphasizes clinically relevant findings~\cite{agrawal2025pillar0}. Juno's strong segmentation performance alongside weaker lesion classification indicates that useful spatial features do not translate equally well to examination-level discrimination. Adjusting the balance of image-level and patch-level learning, together with complementary report supervision, could improve lesion classification while retaining these spatial features.

\subsection{Limitations and future work}

Further development of Juno could address both the diversity and spatial detail of its pretraining inputs. The current corpus comes from one institution and is dominated by one scanner vendor, motivating broader sampling across acquisition conditions. Higher-resolution pretraining could also improve the representation of small structures, as the $1.5$\,mm isotropic resolution and patch-token grid constrain small-lesion delineation. Increasing feature-extraction resolution provides a finer prediction grid, but the underlying spatial detail remains dependent on pretraining resolution and patch geometry.

The model comparisons establish the performance of the evaluated configurations, while several design choices remain coupled. Within Juno, patch geometry and input depth change together, and the contribution of sequence diversity during pretraining was not assessed separately. Across encoders, differences in architecture, training data, and input configuration complicate attribution of performance differences to individual factors, including report supervision and spatial context. Controlled comparisons could clarify which of these choices account for the observed segmentation and classification behavior.

Further downstream evaluation could establish how broadly Juno's adaptation benefits extend across tasks and annotation budgets. The label-fraction experiments assess frozen-feature segmentation, while an advantage over training from scratch at matched label counts remains untested. End-to-end fine-tuning could also be extended from tumor segmentation to breast and FGT segmentation. For classification, small test sets and few positive cases limit the precision of several task-specific and sequence-specific estimates. Larger evaluation cohorts would support assessment of whether encoder fine-tuning and combined-sequence inputs improve discrimination on the challenging lesion-related targets.

\section{Conclusion}

Juno provides reusable breast MRI features for segmentation, with its 3D configuration achieving the highest mean Dice across the three primary frozen-feature segmentation tasks. Its performance across targets, sequences, and label fractions supports its use as a starting point for segmentation development. The benchmark also characterizes task accessibility across the evaluated foundation models: breast density, BMI, and implant status are supported by several frozen representations, lesion prediction is weak, and molecular and histopathological prediction remains challenging under the primary protocol. Classification shows no consistent advantage from the 3D configuration. Together, these findings establish Juno's utility for segmentation and identify capabilities and remaining challenges for frozen foundation-model representations in breast MRI.

\section*{Data availability}

The public evaluation datasets are available from their respective sources,
subject to their access conditions. The NKI pretraining and NKI-Screening data
contain institutional clinical imaging data and cannot be shared publicly.
The Juno model weights are available on Hugging Face at \url{https://huggingface.co/collections/NKI-AI/juno}.

\FloatBarrier

\FloatBarrier
\section*{Acknowledgements}
The authors would like to acknowledge the Research High Performance Computing (RHPC) facility of the Netherlands Cancer Institute (NKI) for providing computational resources. We thank Joren Brunekreef for his feedback on the statistical evaluation.

\textbf{Funding:} This work was supported by the aiEMBRACE project, funded by a Public--Private Partnership (PPP) Allowance from Health\textasciitilde{}Holland, Top Sector Life Sciences \& Health (TKI-LSH). Research at the Netherlands Cancer Institute is supported by institutional grants of the Dutch Cancer Society and of the Dutch Ministry of Health, Welfare and Sport.

\bibliographystyle{unsrt}
\bibliography{references}

\newpage
\appendix

\section{Supplementary Methods}
\label{sec:supp_methods}

\subsection{Downstream evaluation design}
\label{sec:supp_evaluation_design}
Table~\ref{tab:fef_design} summarizes the protocol shared by all frozen-feature evaluations.

\begin{table}[t]
\centering
\caption{\textbf{Frozen-feature downstream evaluation design.} Every encoder is frozen and evaluated under the same task-level protocol; only the lightweight decoder is fit. Patient-level splits are identical across models and spatial variants.}
\label{tab:fef_design}
\begin{tabular}{@{}p{0.23\textwidth}p{0.67\textwidth}@{}}
\toprule
\textbf{Decision} & \textbf{Choice and rationale} \\
\midrule
Backbone            & Frozen; representations extracted before fitting the task-specific decoder \\
Segmentation head   & Linear $1{\times}1{\times}1$ convolution on patch tokens, followed by trilinear upsampling \\
Classification head & Gated attention-based multiple-instance learning followed by a linear head (primary); mean pooling with a linear head and attention pooling with a multilayer-perceptron head are secondary analyses \\
Seg.\ loss          & DiceCE ($\lambda_{\text{Dice}}{=}0.7,\ \lambda_{\text{CE}}{=}0.3$), background excluded \\
Seg.\ evaluation   & Dice within the reference-mask-defined slice range; intervening slices and the full in-plane field of view retained \\
Window aggregation  & Overlapping 2.5D/3D windows combined by Gaussian-weighted averaging of patch tokens \\
Data split          & Patient-level; all samples from one patient share a split \\
Mask handling       & Labels resampled with nearest-neighbor interpolation only \\
Input resolution    & Fixed in-plane size across models, except Pillar-0 at its fixed released input size \\
\bottomrule
\end{tabular}
\end{table}

\subsection{Pretraining}
\label{sec:supp_pretraining}

\subsubsection{Pretraining corpus and preprocessing}
\label{sec:supp_pretraining_corpus}

\paragraph{Data selection and preprocessing.}

The pretraining corpus contains 442{,}900 three-dimensional breast MRI volumes from 11{,}260 patients and 27{,}732 examinations acquired at the Netherlands Cancer Institute between 2004 and 2025. Apart from a small externally acquired subset and a historical Siemens MAGNETOM Vision installation (2004--2007, 1{,}009 examinations), which together account for the non-Philips acquisitions, all data were acquired on site. Clinical indications were derived from free-text DICOM Study Description fields and grouped into seven categories, and derived images (subtraction and ADC) make up 15.5\% of the volumes (Table~\ref{tab:pretraining_composition}). It includes clinically acquired T1-weighted pre- and post-contrast DCE imaging, T2-weighted imaging, diffusion-weighted imaging, subtraction series, and mDixon series. We retained acquisitions that passed institutional quality screening and excluded localizers, unreadable or uniform volumes, volumes without the required spatial metadata, and multidimensional acquisitions that could not be reduced to a usable three-dimensional volume. Eligible volumes had an in-plane spacing of 0.3--2.5\,mm, at least 40\,mm of anatomical coverage, and in-plane matrix dimensions of 112--512 pixels.
\begin{table}[htbp]
\centering
\caption{\textbf{Pretraining cohort.} Categorical variables as $n$ (\%) or \% of examinations (\% of volumes for post-resampling characteristics); age as mean $\pm$ SD with median and range.}
\label{tab:pretraining_cohort}
\begin{tabular}{lr}
\toprule
\textbf{Characteristic} & \textbf{Value} \\
\midrule
Patients & 11{,}260 \\
Examinations  & 27{,}732 \\
Volumes  & 442{,}900 \\
\midrule
\multicolumn{2}{l}{\emph{Examination-level characteristics} ($n = 27{,}732$)} \\
\quad Female                       & 27{,}666 (99.76) \\
\quad Male                         & 19 (0.07) \\
\quad Sex unknown                  & 47 (0.17) \\
\quad Age at scan, years           & 48.6 $\pm$ 12.1 \\
\quad \quad median (range)         & 49 (12--95) \\
\midrule
\multicolumn{2}{l}{\emph{Acquisition}} \\
\quad Scan year, median (range)    & 2018 (2004--2025) \\
\quad Field strength, 3.0\,T       & 58.2 \\
\quad Field strength, 1.5\,T       & 41.7 \\
\quad Field strength, 1.0\,T       & $<$0.1 \\
\quad Field strength, missing      & 0.1 \\
\quad Vendor, Philips              & 93.7 \\
\quad Vendor, Siemens              & 6.1 \\
\quad Vendor, GE                   & 0.2 \\
\quad Vendor, missing              & $<$0.1 \\
\quad Model, Achieva               & 60.6 \\
\quad Model, Achieva dStream       & 24.6 \\
\quad Model, Ingenia               & 8.1 \\
\quad Model, MAGNETOM Vision       & 3.6 \\
\quad Model, MAGNETOM Vida         & 1.4 \\
\quad Model, other                 & 1.6 \\
\midrule
\multicolumn{2}{l}{\emph{Post-resampling volume characteristics} ($n = 442{,}900$ volumes)} \\
\quad Isotropic resample spacing   & 1.5\,mm \\
\quad In-plane matrix size, median & 240 $\times$ 240 \\
\quad Through-plane size, median   & 120 slices \\
\quad Acquisition plane, axial     & 88.1 \\
\quad Acquisition plane, coronal   & 11.7 \\
\quad Acquisition plane, sagittal  & 0.2 \\
\bottomrule
\end{tabular}
\end{table}

\begin{table}[htbp]
\centering
\caption{\textbf{Pretraining corpus by clinical indication and sequence type.} (a)~Indications, grouped into seven categories. (b)~Sequence types: \%vol partitions the volumes; \%exam and \%pt give the share of examinations and patients with at least one volume of that type, so they do not sum to 100.}
\label{tab:pretraining_composition}
\begin{subtable}[t]{0.52\linewidth}
\centering
\caption{Clinical indication}
\label{tab:pretraining_indication}
\small
\setlength{\tabcolsep}{4pt}
\begin{tabular}{lrrrr}
\toprule
\textbf{Indication} & \textbf{Examinations} & \textbf{\%} & \textbf{Volumes} & \textbf{\%} \\
\midrule
Screening                                 & 11{,}293 & 40.7 & 201{,}017 & 45.4 \\
Neoadjuvant monitoring                    &  6{,}506 & 23.5 & 117{,}564 & 26.5 \\
Diagnostic work-up                        &  6{,}297 & 22.7 &  56{,}685 & 12.8 \\
Peri-operative                            &  1{,}796 &  6.5 &  29{,}509 &  6.7 \\
Staging                                   &  1{,}085 &  3.9 &  27{,}420 &  6.2 \\
Re-assessment                             &     706 &  2.5 &  10{,}246 &  2.3 \\
Unspecified                               &      49 &  0.2 &     459 &  0.1 \\
\bottomrule
\end{tabular}
\end{subtable}%
\hfill
\begin{subtable}[t]{0.46\linewidth}
\centering
\caption{Sequence type}
\label{tab:pretraining_sequences}
\small
\setlength{\tabcolsep}{4pt}
\begin{tabular}{lrrrr}
\toprule
\textbf{Sequence} & \textbf{Volumes} & \textbf{\%vol} & \textbf{\%exam} & \textbf{\%pt} \\
\midrule
DCE                   & 257{,}456 & 58.1 & 91.2 & 95.1 \\
\quad ultrafast       & 144{,}026 & 32.5 & 36.4 & 46.6 \\
\quad conventional    & 113{,}430 & 25.6 & 91.0 & 94.9 \\
DWI                   &  70{,}238 & 15.9 & 60.6 & 59.8 \\
Subtraction           &  49{,}497 & 11.2 & 88.7 & 92.1 \\
Dixon                 &  29{,}175 &  6.6 & 23.5 & 29.6 \\
ADC                   &  20{,}499 &  4.6 & 55.6 & 56.7 \\
Other T1-weighted     &   3{,}896 &  0.9 &  9.3 & 15.5 \\
T2-weighted           &   3{,}580 &  0.8 & 12.2 & 20.3 \\
Other                 &   8{,}559 &  1.9 &  4.3 &  9.8 \\
\bottomrule
\end{tabular}
\end{subtable}
\end{table}

We resampled each volume to $1.5$\,mm isotropic spacing with linear interpolation. The slice axis was inferred from the direction matrix. We then mapped the 1st and 99.5th foreground intensity percentiles to 0 and 1 and clipped the result to $[-10,10]$. We did not apply registration or anatomy-specific preprocessing. Table~\ref{tab:pretraining_cohort} describes the resulting corpus.

\paragraph{Sampling and self-supervised training.}

The corpus was indexed by reconstructed volume, with each acquired series or contrast phase forming a separate entry. We did not deduplicate examinations within patients or impose a per-patient sampling cap. Volumes were sampled with replacement and weighted by slice count. From each selected volume, we sampled a slice or subvolume at the configuration-specific input depth described in the main Methods. Samples containing less than 10\% tissue were rejected and redrawn. An epoch represented a fixed optimization budget of 1,250 steps at a global batch size of 1,024 rather than one pass through the corpus.

All models used DINOv2-style teacher--student self-distillation, combining the global DINO objective, patch-level iBOT masked prediction, and KoLeo regularization. The teacher weights were an exponential moving average of the student weights. We replaced standard natural-image augmentations with perturbations representing variation and artifacts encountered in MRI: low-frequency multiplicative fields, multiplicative and additive intensity changes, gamma transforms, smoothing or sharpening, and Rician noise, Gaussian noise, or Gibbs ringing. Each sample produced two global and eight local random-resized crops. Table~\ref{tab:pretrain_hparams} lists the complete objective, masking, augmentation, and optimization settings.

\begin{table}[htbp]
\centering
\caption{\textbf{Self-supervised pretraining configuration.} Shared by all Juno variants; Juno-3D-B uses a 300-epoch schedule (evaluated at 100k steps), all others 100 epochs.}
\label{tab:pretrain_hparams}
\begin{tabular}{ll}
\toprule
\textbf{Group} & \textbf{Setting} \\
\midrule
\multirow{4}{*}{Objective (DINOv2)}
  & DINO + iBOT loss weights $1.0/1.0$; KoLeo weight $0.1$ \\
  & Shared 3-layer MLP head, hidden $2048$, bottleneck $256$, $65{,}536$ prototypes \\
  & iBOT masking: $p_{\text{mask}}{=}0.5$, mask ratio $10$--$50\%$, shared head \\
  & Teacher EMA momentum $0.992{\to}1.0$; temp $0.04{\to}0.07$ (warm-up $30$ ep) \\
\midrule
\multirow{4}{*}{Optimization}
  & AdamW ($\beta_1{=}0.9,\ \beta_2{=}0.999$; Juno-3D-B: $0.95$), weight decay $0.04{\to}0.2$ (cosine) \\
  & Base LR $2{\times}10^{-4}$, scaled $\propto\!\sqrt{\text{batch}/1024}$; min LR $10^{-5}$ \\
  & Cosine schedule, warm-up $20$ ep; gradient clip $3.0$; last layer frozen $1$ ep \\
  & \textbf{Global batch $1024$} (micro-batch $\times$ accumulation $\times$ GPUs); $100$/$300$ epochs \\
\midrule
\multirow{3}{*}{Precision / compute}
  & FSDP (\texttt{FULL\_SHARD}); \textbf{bf16} params/reduce, fp32 buffers (no grad scaler) \\
  & $8\times$ NVIDIA H100; $1{,}250$ iterations per epoch \\
\midrule
\multirow{2}{*}{Crops}
  & $2$ global crops ($224$, scale $0.32$--$1.0$) + $8$ local crops ($96$, scale $0.05$--$0.32$) \\
  & 2.5D/3D crops span the full sub-volume depth ($6$ or $12$ slices) \\
\midrule
\multirow{3}{*}{MRI augmentations}
  & Bias field $p{=}0.5$; intensity scale/shift $p{=}0.7$ ($\pm3\%$); gamma $p{=}0.7$ ($0.95$--$1.05$) \\
  & Gaussian smooth/sharpen (per-crop $p$); Rician/Gaussian noise $p{=}0.5$ (std $0.02$) \\
  & Gibbs ringing $p{=}0.5$ ($\alpha{=}0.15$); no flips or rotations \\
\bottomrule
\end{tabular}
\end{table}

\subsubsection{Model variants and checkpoint selection}
\label{sec:supp_checkpoint_selection}

Table~\ref{tab:architectures} gives the complete architecture, patch geometry, parameter count, and training-resource specification for each Juno variant. This table supplies the implementation detail; the model family and rationale for the dimensionality comparisons are described in the main Methods.

\begin{table}[htbp]
\centering
\caption{\textbf{Juno model variants.} Patch sizes in voxels and in mm at $1.5$\,mm isotropic spacing; tokens for a $224$-pixel input. Micro$\times$acc.: micro-batch $\times$ gradient accumulation (global batch $1024$). Wall: pretraining wall time on $8$ H100 GPUs; GPU-h $=$ wall $\times\,8$.}
\label{tab:architectures}
\label{tab:physical_patch_sizes}
\label{tab:compute}
\setlength{\tabcolsep}{4pt}
\footnotesize
\begin{tabular}{lllllrcrr}
\toprule
\textbf{Model} & \textbf{Params} & \textbf{Input ($D{\times}H{\times}W$)} & \textbf{Patch (vox)} & \textbf{Patch (mm)} & \textbf{Tokens} & \textbf{Micro$\times$acc.} & \textbf{Wall} & \textbf{GPU-h} \\
\midrule
Juno-2D-S   & $22$M & $1{\times}224{\times}224$  & $16{\times}16$          & $24{\times}24$            & $196$     & $128{\times}1$ & $5.5$\,h  & $\approx$44  \\
Juno-2D-B   & $86$M & $1{\times}224{\times}224$  & $16{\times}16$          & $24{\times}24$            & $196$     & $128{\times}1$ & $10.5$\,h & $\approx$84  \\
Juno-2.5D-S & $22$M & $6{\times}224{\times}224$  & $1{\times}16{\times}16$ & $1.5{\times}24{\times}24$ & $1{,}176$ & $64{\times}2$  & $31.9$\,h & $\approx$255 \\
Juno-2.5D-B & $86$M & $6{\times}224{\times}224$  & $1{\times}16{\times}16$ & $1.5{\times}24{\times}24$ & $1{,}176$ & $32{\times}4$  & $57.5$\,h & $\approx$460 \\
Juno-3D-S   & $22$M & $12{\times}224{\times}224$ & $4{\times}8{\times}8$   & $6{\times}12{\times}12$   & $2{,}352$ & $32{\times}4$  & $66.2$\,h & $\approx$529 \\
Juno-3D-B   & $86$M & $12{\times}224{\times}224$ & $4{\times}8{\times}8$   & $6{\times}12{\times}12$   & $2{,}352$ & $16{\times}8$  & $106.9$\,h & $\approx$855 \\
\bottomrule
\end{tabular}
\end{table}

We trained the models with FSDP, bfloat16 mixed precision, AdamW, cosine learning-rate and weight-decay schedules, warm-up, and gradient clipping. Each variant was trained on a single node with eight NVIDIA H100 GPUs and reached the global batch of $1{,}024$ through micro-batching and gradient accumulation. Reported wall time is the pretraining-loop time from the training logs, summed over resumed segments, up to the checkpoint used for evaluation. The five ablation models were trained for 100 epochs; Juno-3D-B was trained on a 300-epoch schedule with query--key normalization to prevent attention-entropy collapse. For each model, we evaluated saved checkpoints with a linear tumor-segmentation probe on the MAMA-MIA validation split, which is disjoint from the test split. The checkpoint with the highest validation Dice was retained: the final checkpoint (125k steps) for each 100-epoch ablation and the 100k-step checkpoint (approximately epoch 80) for Juno-3D-B.

\paragraph{Recipe development.}

The pretraining recipe was selected in preliminary experiments with ViT-Small 2D models, evaluated by linear-probe tumor segmentation on MAMA-MIA under an earlier evaluation setup that is not directly comparable to the results reported here. We compared per-volume percentile normalization with z-score, per-slice, and per-sequence normalization, and retained percentile normalization. Increasing the pretraining resolution from $128{\times}128$ to $224{\times}224$ global crops improved segmentation. Data curation, namely restricting sequence types, capping dynamic time points, and patient-balanced or center-slice-weighted sampling, did not improve on slice-weighted sampling of the full corpus, which we therefore retained. The ViT-Small 2D model benefited from extending pretraining from 100 to 300 epochs.

\subsection{Downstream evaluation}

\subsubsection{Downstream datasets and task selection}
\label{sec:task_suite}

Table~\ref{tab:datasets} provides the detailed cohort inventory for the five downstream datasets introduced in the main Methods, including the available sequence types, labeled volumes, and task coverage.

We grouped classification tasks by how directly their targets are depicted in the image: global image or anatomical properties (Group~A), visible pathology (Group~B), and molecular or histopathological properties determined from tissue (Group~C). The primary classification benchmark contains eleven Group~A and~B task--dataset combinations. The three BreastDivider lesion tasks are supplementary analyses evaluated against a data-source baseline; Group~C contains the secondary molecular and histopathological targets. Table~\ref{tab:task_suite} reports the exact task definitions, patient-level split sizes, and class counts.

\subsubsection{Cohort selection flowcharts}
\label{sec:appendix_cohorts}
Figure~\ref{fig:cohorts} documents the source-manifest filters, resulting base cohort, and usable sample size for each reported task. It makes explicit where task-specific label availability, center restrictions, or sequence availability reduce the downstream cohort. MAMA-MIA contributes post-contrast volumes only, and its task cohorts shrink with label availability. Duke task cohorts are cut from all 922 patients by label availability; laterality drops the patients whose tumor side was not recorded and the 28 with bilateral cancer, whose side is ill-defined, and BI-RADS breast density comes from a three-reader majority vote ($n{=}50$) or, where unavailable, the mammography report ($n{=}156$). ACRIN-6698 provides diffusion imaging only; tumor segmentation uses all 218 patients, and receptor classification all 218 (217 with an ADC map), whose small test split keeps it out of the main classification table. BreastDivider classification uses the six centers that contribute both healthy and lesion-bearing examinations (the remaining sub-studies are cancer-only or unlabeled), with labels as released per breast by BreastDivider and aggregated to the patient. Laterality uses this same six-center classification cohort. Clinical setting varies within the retained centers: CAM combines screening and symptomatic studies, and AMBL includes staging referrals for known tumors. Supplementary Section~\ref{sec:appendix_cls_bd_source} evaluates how well the data source alone predicts the classification labels. The cohort excludes the $23$ AMBL examinations acquired to assess response after neoadjuvant treatment, because the per-breast labels omit lesions whose side was not recorded, which is common after treatment; segmentation uses every center with a left/right mask. For NKI-Screening, the lesion tasks share one label (\texttt{health\_triple}), and tumor segmentation uses malignant examinations only.

\definecolor{cohortblue}{HTML}{2C4F86}
\definecolor{cohortbluebg}{HTML}{E5EBF5}
\definecolor{cohortseg}{HTML}{21675D}
\definecolor{cohortsegbg}{HTML}{E0EDEA}
\definecolor{cohortdrop}{HTML}{93552A}
\definecolor{cohortdropbg}{HTML}{F4E9E0}
\definecolor{cohortgrey}{HTML}{8A9099}

\tikzset{
  cbase/.style={rounded corners=1pt, inner sep=2pt, align=center, anchor=north,
                font=\scriptsize, draw, line width=0.4pt},
  ctrunk/.style={cbase, draw=cohortgrey, fill=white, minimum height=9mm},
  ccohort/.style={cbase, draw=cohortblue, fill=cohortbluebg, minimum height=9mm},
  cleaf/.style={cbase, draw=cohortblue, fill=white, align=left, minimum height=11mm},
  csegleaf/.style={cbase, draw=cohortseg, fill=cohortsegbg, align=left, minimum height=11mm},
  cdrop/.style={cbase, draw=cohortdrop, fill=cohortdropbg, dashed, minimum height=8mm},
  cderiv/.style={cbase, draw=cohortblue, fill=white, dashed, minimum height=10mm},
  cwire/.style={draw=cohortgrey, line width=0.4pt},
  carr/.style={cwire, -{Stealth[length=1.4mm,width=1.1mm]}},
  cdarr/.style={draw=cohortdrop, line width=0.4pt, dashed, -{Stealth[length=1.4mm,width=1.1mm]}},
  cnote/.style={font=\tiny, color=cohortgrey, align=left, anchor=north west},
  cnoteup/.style={font=\tiny, color=cohortgrey, align=left, anchor=south west},
}
\newcommand{\cleafN}[1]{\textcolor{cohortblue}{\bfseries #1}}
\newcommand{\csegN}[1]{\textcolor{cohortseg}{\bfseries #1}}
\newcommand{\cdet}[1]{{\tiny #1}}

\captionsetup[subfigure]{font=footnotesize,skip=4pt,justification=raggedright}

\begin{figure}[p]
\centering

\begin{subfigure}[t]{0.48\linewidth}
\centering
\resizebox{\linewidth}{!}{%
\begin{tikzpicture}[x=1mm,y=1mm]
  \node[ctrunk, text width=38mm] at (20,0) {Manifest\\\cdet{3,012 vols $\cdot$ 1,506 pts}};
  \node[ctrunk, text width=42mm] at (68,0) {\texttt{contrast = post\_1}\\\cdet{T1w post-contrast phase 1}};
  \node[ccohort, text width=46mm] at (120,0) {Base cohort\\\cleafN{1,506 vols = 1,506 pts}};
  \draw[carr] (39,-4.5) -- (47,-4.5);
  \draw[carr] (89,-4.5) -- (97,-4.5);
  \node[cdrop, text width=48mm] at (68,12) {\textcolor{cohortdrop}{removed: 1,506 subtraction vols}};
  \draw[cdarr] (68,0) -- (68,4);

  \draw[cwire] (120,-9) -- (120,-20) -- (0,-20);
  \draw[cwire] (0,-20) -- (142,-20);
  \draw[cwire] (0,-20) -- (0,-39) -- (62,-39);
  \foreach \x in {22,62,102,142} { \draw[carr] (\x,-20) -- (\x,-23); }
  \foreach \x in {22,62} { \draw[carr] (\x,-39) -- (\x,-42); }

  \node[csegleaf, text width=32mm] at (22,-23) {\textbf{Tumor segmentation}\\\csegN{1,506 volumes}};
  \node[cleaf, text width=32mm] at (62,-23) {\textbf{Breast implant}\\\cleafN{1,506 patients}};
  \node[cleaf, text width=32mm] at (102,-23) {\textbf{HER2 status}\\\cleafN{1,484 patients}};
  \node[cleaf, text width=32mm] at (142,-23) {\textbf{BMI group}\\\cleafN{872 patients}};
  \node[cleaf, text width=32mm] at (22,-42) {\textbf{HR status}\\\cleafN{1,490 patients}};
  \node[cleaf, text width=32mm] at (62,-42) {\textbf{Triple-negative}\\\cleafN{1,484 patients}};
\end{tikzpicture}%
}
\caption{MAMA-MIA.}
\label{fig:cohorts_mamamia}
\end{subfigure}\hfill
\begin{subfigure}[t]{0.48\linewidth}
\centering
\resizebox{\linewidth}{!}{%
\begin{tikzpicture}[x=1mm,y=1mm]
  \node[ctrunk, text width=38mm] at (40,0) {Manifest\\\cdet{922 vols $\cdot$ 922 pts $\cdot$ all \texttt{post\_1}}};
  \node[ccohort, text width=46mm] at (108,0) {Base cohort\\\cleafN{922 vols = 922 pts}};
  \draw[carr] (59,-4.5) -- (85,-4.5);
  \node[cnoteup] at (60,1) {no cohort filter: the manifest is\\already one volume per patient};

  \draw[cwire] (108,-9) -- (108,-20) -- (0,-20);
  \draw[cwire] (0,-20) -- (142,-20);
  \draw[cwire] (0,-20) -- (0,-39) -- (142,-39);
  \foreach \x in {22,62,102,142} { \draw[carr] (\x,-20) -- (\x,-23); \draw[carr] (\x,-39) -- (\x,-42); }

  \node[csegleaf, text width=32mm] at (22,-23) {\textbf{FGT segmentation}\\\csegN{100 volumes}};
  \node[cleaf, text width=32mm] at (62,-23) {\textbf{HER2 status}\\\cleafN{922 patients}};
  \node[cleaf, text width=32mm] at (102,-23) {\textbf{HR status}\\\cleafN{922 patients}};
  \node[cleaf, text width=32mm] at (142,-23) {\textbf{Triple-negative}\\\cleafN{922 patients}};
  \node[cleaf, text width=32mm] at (22,-42) {\textbf{Clinical T stage}\\\cleafN{916 patients}};
  \node[cleaf, text width=32mm] at (62,-42) {\textbf{Laterality}\\\cleafN{623 patients}};
  \node[cleaf, text width=32mm] at (102,-42) {\textbf{Nottingham grade}\\\cleafN{638 patients}};
  \node[cleaf, text width=32mm] at (142,-42) {\textbf{Breast density}\\\cleafN{206 patients}};
\end{tikzpicture}%
}
\caption{Duke.}
\label{fig:cohorts_duke}
\end{subfigure}

\vspace{2mm}

\begin{subfigure}[t]{0.48\linewidth}
\centering
\resizebox{\linewidth}{!}{%
\begin{tikzpicture}[x=1mm,y=1mm]
  \node[ctrunk, text width=38mm] at (20,-8) {Manifest (baseline T0)\\\cdet{653 vols $\cdot$ 218 pts}};
  \node[ccohort, text width=40mm, minimum height=8mm] at (70,0) {DWI $b=800$ \quad \cleafN{218 pts}};
  \node[ccohort, text width=40mm, minimum height=8mm] at (70,-11) {ADC \quad \cleafN{217 pts}};
  \node[cdrop, text width=40mm] at (70,-22) {\textcolor{cohortdrop}{DWI $b=0$ --- not evaluated}};
  \draw[cwire] (39,-12.5) -- (48,-12.5);
  \draw[carr] (48,-12.5) -- (48,-4) -- (50,-4);
  \draw[carr] (48,-12.5) -- (50,-15);
  \draw[cdarr] (48,-12.5) -- (48,-26) -- (50,-26);

  \draw[carr] (90,-4) -- (98,-4);
  \node[csegleaf, text width=56mm, minimum height=9mm] at (130,0) {\textbf{Tumor segmentation}\\\csegN{218 volumes} \cdet{(rasterized DWI mask)}};

  \draw[cwire] (90,-15) -- (95,-15) -- (95,-32);
  \draw[cwire] (22,-32) -- (142,-32);
  \foreach \x in {22,62,102,142} { \draw[carr] (\x,-32) -- (\x,-35); }
  \node[cnote] at (97,-25) {both sequences,\\scored separately};

  \node[cleaf, text width=32mm] at (22,-35) {\textbf{HER2 status}\\\cleafN{218 patients}};
  \node[cleaf, text width=32mm] at (62,-35) {\textbf{HR status}\\\cleafN{218 patients}};
  \node[cleaf, text width=32mm] at (102,-35) {\textbf{Triple-negative}\\\cleafN{218 patients}};
  \node[cderiv, text width=32mm, minimum height=11mm] at (142,-35) {\textbf{no post-contrast T1}\\\cdet{sequence analysis only}};
\end{tikzpicture}%
}
\caption{ACRIN-6698.}
\label{fig:cohorts_acrin}
\end{subfigure}\hfill
\begin{subfigure}[t]{0.48\linewidth}
\centering
\resizebox{\linewidth}{!}{%
\begin{tikzpicture}[x=1mm,y=1mm]
  \node[cnote] at (0,12) {\textsc{classification branch}};
  \node[ctrunk, text width=26mm] at (14,0) {Manifest\\\cdet{19,473 vols $\cdot$ 2,732 pts}};
  \node[ctrunk, text width=32mm] at (49,0) {6 selected centers\\\cdet{CAM, AMBL, UMCU, MHA, UKA, RUMC $\cdot$ 1,143 pts}};
  \node[ctrunk, text width=30mm] at (88,0) {labeled \texttt{t1w} + \texttt{post\_1}\\\cdet{1 vol per patient $\cdot$ 707 pts}};
  \node[ccohort, text width=30mm] at (138,0) {CLS base cohort\\\cleafN{684 patients}};
  \draw[carr] (28,-4.5) -- (32,-4.5);
  \draw[carr] (66,-4.5) -- (72,-4.5);
  \draw[carr] (104,-4.5) -- (122,-4.5);
  \node[cdrop, text width=32mm, minimum height=10mm] at (49,19) {\textcolor{cohortdrop}{1,589 pts: cancer-only sub-studies (DUKE, EA1141, ISPY1, ISPY2)}};
  \node[cdrop, text width=26mm, minimum height=10mm] at (85,19) {\textcolor{cohortdrop}{436 AMBL pts without a labeled post-1 volume}};
  \node[cdrop, text width=26mm, minimum height=10mm] at (116,19) {\textcolor{cohortdrop}{23 AMBL post-treatment examinations}};
  \draw[cdarr] (49,0) -- (49,9);
  \draw[cdarr] (85,0) -- (85,9);
  \draw[cdarr] (113,-4.5) -- (113,9);

  \draw[cwire] (138,-9) -- (138,-13) -- (0,-13);
  \draw[cwire] (0,-13) -- (142,-13);
  \foreach \x in {22,62,102,142} { \draw[carr] (\x,-13) -- (\x,-16); }
  \node[cleaf, text width=32mm] at (22,-16) {\textbf{Lesion presence}\\\cleafN{684 patients}};
  \node[cleaf, text width=32mm] at (62,-16) {\textbf{Cancer detection}\\\cleafN{684 patients}};
  \node[cleaf, text width=32mm] at (102,-16) {\textbf{Lesion malignancy}\\\cleafN{438 patients}};
  \node[cleaf, text width=32mm] at (142,-16) {\textbf{Laterality}\\\cleafN{355 patients}};

  \node[cnote] at (0,-32) {\textsc{segmentation branch} --- same manifest, all centers kept};
  \node[ctrunk, text width=34mm] at (18,-38) {Manifest\\\cdet{19,473 vols $\cdot$ 2,732 pts}};
  \node[ctrunk, text width=56mm] at (72,-38) {L/R mask present (1 annotated T1w + its subtraction per pt)\\\cdet{3,019 vols $\cdot$ 1,510 pts}};
  \node[ccohort, text width=46mm] at (133,-38) {SEG base cohort\\\cleafN{1,509 patients}};
  \draw[carr] (35,-42.5) -- (42,-42.5);
  \draw[carr] (102,-42.5) -- (108,-42.5);
  \node[cnote] at (100,-44) {$-1$ pt\\(no T2w)};

  \draw[cwire] (133,-47) -- (133,-51) -- (42,-51);
  \draw[carr] (42,-51) -- (42,-54);
  \node[csegleaf, text width=64mm] at (42,-54) {\textbf{Left/right breast segmentation}\\\csegN{1,509 volumes} \cdet{(3-class voxel mask)}};
  \node[cnote] at (80,-54) {post-contrast-1 in the main table; pre, T2w\\and subtraction reported by sequence type;\\each patient's mask is shared across sequences};
\end{tikzpicture}%
}
\caption{BreastDivider.}
\label{fig:cohorts_breastdivider}
\end{subfigure}

\vspace{2mm}

\begin{subfigure}[t]{0.48\linewidth}
\centering
\resizebox{\linewidth}{!}{%
\begin{tikzpicture}[x=1mm,y=1mm]
  \node[ctrunk, text width=38mm] at (20,0) {Merged manifest\\\cdet{22,931 vols $\cdot$ 1,277 exams $\cdot$ 601 pts}};
  \node[ctrunk, text width=44mm] at (76,0) {\texttt{sequence\_type = t1w}\\\texttt{contrast = post\_1}};
  \node[ccohort, text width=48mm] at (132,0) {Primary cohort\\\cleafN{1,078 exams $\cdot$ 525 pts}\\\cdet{1 vol per exam}};
  \draw[carr] (39,-4.5) -- (52,-4.5);
  \draw[carr] (100,-4.5) -- (106,-4.5);
  \node[cdrop, text width=66mm] at (76,14) {\textcolor{cohortdrop}{21,853 other-sequence vols, incl.\ 199 exams (76 pts)\\without a phase-labelled post-1 vol (2019--20 protocol)}};
  \draw[cdarr] (76,0) -- (76,8);

  \draw[cwire] (132,-9) -- (132,-13) -- (0,-13);
  \draw[cwire] (0,-13) -- (142,-13);

  \draw[carr] (62,-13) -- (62,-16);
  \node[cderiv, text width=72mm] at (62,-16) {\texttt{health\_triple} \quad (derived source)\\\cdet{healthy 424 $\cdot$ benign 531 $\cdot$ malignant 123}};
  \draw[cwire] (62,-26) -- (62,-29) -- (22,-29);
  \draw[cwire] (22,-29) -- (102,-29);
  \foreach \x in {22,62,102} { \draw[carr] (\x,-29) -- (\x,-32); }
  \draw[carr] (142,-13) -- (142,-32);
  \node[cnote] at (144,-16) {read off\\the report};

  \node[cleaf, text width=32mm] at (22,-32) {\textbf{Lesion presence}\\\cleafN{1,078 examinations}};
  \node[cleaf, text width=32mm] at (62,-32) {\textbf{Cancer detection}\\\cleafN{1,078 examinations}};
  \node[cleaf, text width=32mm] at (102,-32) {\textbf{Lesion malignancy}\\\cleafN{654 examinations}};
  \node[cleaf, text width=32mm] at (142,-32) {\textbf{Breast density}\\\cleafN{1,031 examinations}};

  \draw[cwire] (0,-13) -- (0,-48) -- (62,-48);
  \foreach \x in {22,62} { \draw[carr] (\x,-48) -- (\x,-51); }
  \node[cleaf, text width=32mm] at (22,-51) {\textbf{Background enhancement}\\\cleafN{1,025 examinations}};
  \node[csegleaf, text width=32mm] at (62,-51) {\textbf{Tumor segmentation}\\\csegN{122 volumes}};
  \node[cnote] at (84,-51) {Per-sequence variants repeat this whole chain for\\\texttt{t1\_pre}, \texttt{subtraction}, \texttt{adc} and DWI $b=800$, training one\\specialist head per sequence; mixed sequence-type training (Appendix) concatenates all five.};
\end{tikzpicture}%
}
\caption{NKI-Screening.}
\label{fig:cohorts_nki}
\end{subfigure}

\caption{\textbf{Cohort selection from source manifest to task.} Filters applied to each source manifest, the resulting base cohort, and the usable $N$ per task. Teal: segmentation task (unit: volume); dashed boxes: rows removed by a filter or a derived label.}
\label{fig:cohorts}
\end{figure}
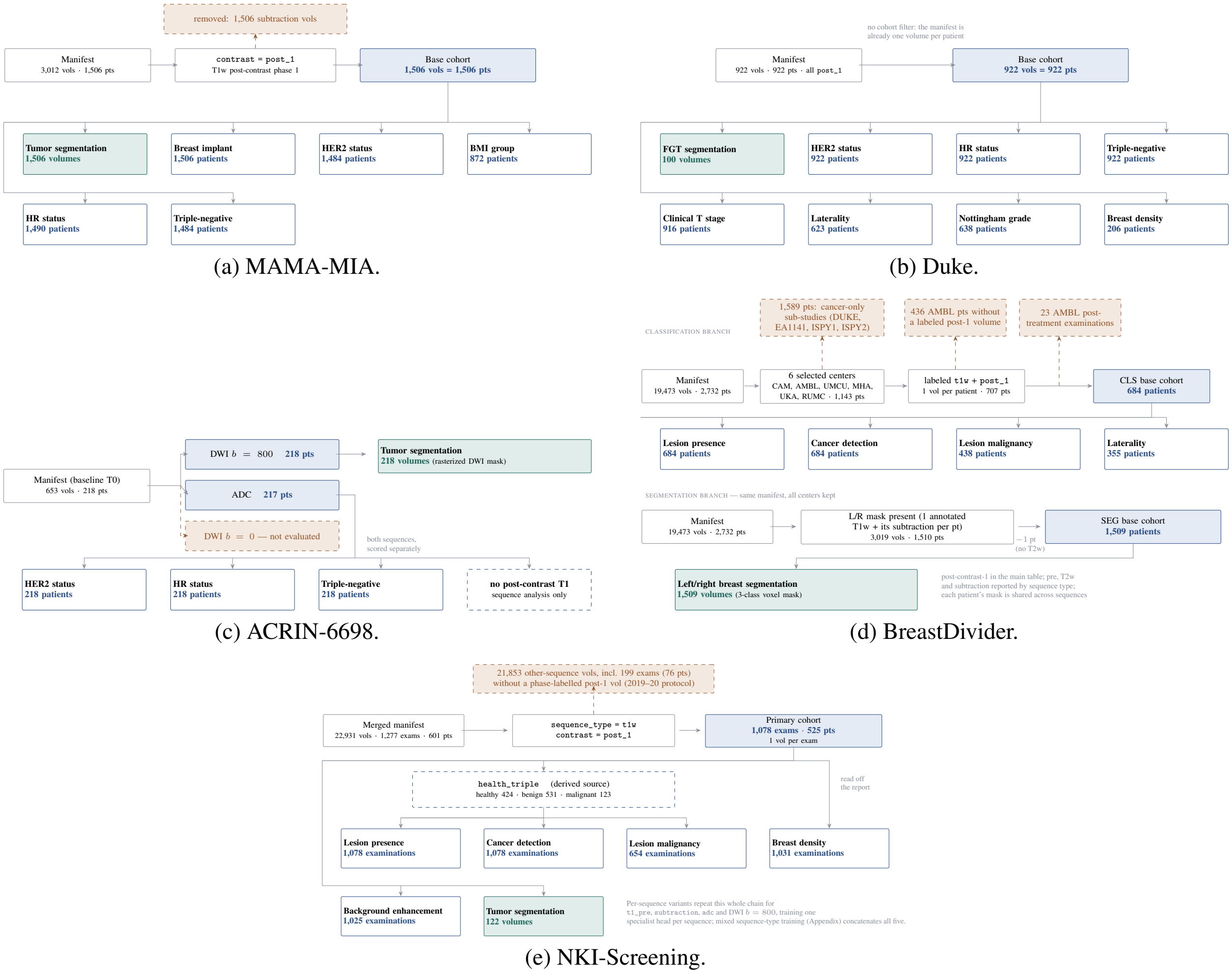

\FloatBarrier

\subsubsection{Downstream task suite and exact splits}
\label{sec:appendix_task_splits}

Table~\ref{tab:task_suite} lists every downstream task with a short description, its labels, the usable cohort size $N$, the train/validation/test split, per-label class counts, and, for classification, the rarest-class test count $n_{\min}$.

\begingroup\footnotesize\setlength{\tabcolsep}{4.5pt}
\newcommand{\task}[1]{\textbf{#1}}
\newcommand{\desc}[1]{\leavevmode\textcolor{black!60}{#1}}
\newcommand{\cls}[1]{\mbox{(\textit{#1})}}
\newcommand{\kind}[1]{\multicolumn{8}{@{}l}{\bfseries #1} \\* \addlinespace[2pt]}
\newcommand{\group}[1]{\multicolumn{8}{@{}l}{\textsc{#1}} \\* \addlinespace[1pt]}
\newcommand{\gap}{\addlinespace[3pt]}
\setlength{\LTcapwidth}{\linewidth}
\setlength{\LTleft}{0pt}\setlength{\LTright}{0pt}
\begin{longtable}{@{}>{\raggedright\arraybackslash}p{6.5cm} l r r r r c r@{}}
\caption{\textbf{Downstream tasks and splits.} One row per task and dataset. $N$: usable cohort (patients; examinations for NKI-Screening; volumes for segmentation). Class counts are over the cohort, in the order of the classes in brackets; $n_{\min}$: rarest-class count in the test split. NKI-Screening rows give the post-contrast-1 split; sequence comparisons use the test examinations with all five sequences. $\dagger$: supplementary BreastDivider lesion task, evaluated against a data-source baseline (Table~\ref{tab:cls_bd_lesion_baseline}); excluded from primary Group~A and~B summaries. Excluded from the primary Group~C summaries.}
\label{tab:task_suite}
\label{tab:task_splits_cls}\label{tab:task_splits_seg}\label{tab:task_list_cls}\label{tab:task_list_seg} \\
\toprule
\textbf{Task} & \textbf{Dataset} & \textbf{$N$} & \textbf{Train} & \textbf{Val} & \textbf{Test} & \textbf{Class counts} & \textbf{$n_{\min}$} \\
\midrule \endfirsthead
\multicolumn{8}{@{}l}{\itshape\tablename\ \thetable{} (continued)} \\ \toprule
\textbf{Task} & \textbf{Dataset} & \textbf{$N$} & \textbf{Train} & \textbf{Val} & \textbf{Test} & \textbf{Class counts} & \textbf{$n_{\min}$} \\
\midrule \endhead
\bottomrule \endfoot
\kind{Classification}
\group{Group A: global anatomical and acquisition attributes}
\task{Breast density}                    & Duke          &   206 &   144 &  31 &  31 &  80 / 126 & 12 \\*
\desc{BI-RADS breast composition, graded a--d and binarized (a+b vs.\ c+d): mammographic density for Duke; amount of fibroglandular tissue on MRI for NKI-Screening \cls{low / high}.}
                                         & NKI-Screening & 1,031 &   647 & 169 & 215 & 593 / 438 & 93 \\ \gap
\task{BPE}                               & NKI-Screening & 1,025 &   661 & 125 & 239 & 885 / 140 & 29 \\*
\desc{Background parenchymal enhancement, from the radiologist's report, binarized \cls{low / high}.} &&&&&&& \\ \gap
\task{BMI group}                         & MAMA-MIA      &   872 &   610 & 130 & 132 & 470 / 402 & 61 \\*
\desc{Patient body-mass-index category \cls{normal / obese}.} &&&&&&& \\ \gap
\task{Breast implant}                    & MAMA-MIA      & 1,506 & 1,054 & 225 & 227 & 1,476 / 30 & 5 \\*
\desc{Presence of a breast implant \cls{no / yes}.} &&&&&&& \\
\cmidrule{1-8}
\group{Group B: lesion detection and characterization}
\task{Laterality}                        & Duke          &   623 &   437 &  95 &  91 & 301 / 322 & 45 \\*
\desc{Which breast contains a lesion \cls{left / right}.}
                                         & BreastDivider &   355 &   246 &  54 &  55 & 180 / 175 & 27 \\ \gap
\task{Lesion presence}                   & BreastDivider$^{\dagger}$ &   684 &   479 & 101 & 104 & 246 / 438 & 38 \\*
\desc{Whether the examination contains any lesion, either benign or malignant \cls{healthy / lesion}.}
                                         & NKI-Screening & 1,078 &   722 & 139 & 217 & 424 / 654 & 91 \\ \gap
\task{Cancer detection}                  & BreastDivider$^{\dagger}$ &   684 &   478 & 101 & 105 & 396 / 288 & 45 \\*
\desc{Whether the examination contains a malignant lesion \cls{no / yes}.}
                                         & NKI-Screening & 1,078 &   692 & 159 & 227 & 955 / 123 & 19 \\ \gap
\task{Lesion malignancy}                 & BreastDivider$^{\dagger}$ &   438 &   308 &  62 &  68 & 150 / 288 & 23 \\*
\desc{Malignancy of a lesion-bearing examination with pathology recorded \cls{benign / malignant}.}
                                         & NKI-Screening &   654 &   427 &  78 & 149 & 531 / 123 & 19 \\ \gap
\task{Clinical T stage}                  & Duke          &   916 &   640 & 137 & 139 & 409 / 395 / 112 & 17 \\*
\desc{Clinical T stage from staging; T4 (chest-wall or skin involvement) is grouped with T3 \cls{T1 / T2 / T3--4}.} &&&&&&& \\
\cmidrule{1-8}
\group{Group C: molecular and histopathological profile}
\task{HER2 status}                       & MAMA-MIA      & 1,484 & 1,039 & 223 & 222 & 1,091 / 393 & 59 \\*
\desc{HER2 receptor status from pathology \cls{neg.\ / pos.}.}
                                         & Duke          &   922 &   645 & 138 & 139 & 759 / 163 & 25 \\*
                                         & ACRIN-6698              &   218 &   153 &  33 &  32 & 160 / 58 & 8 \\ \gap
\task{HR status}                         & MAMA-MIA      & 1,490 & 1,043 & 224 & 223 & 654 / 836 & 97 \\*
\desc{Hormone-receptor status from pathology \cls{neg.\ / pos.}.}
                                         & Duke          &   922 &   645 & 138 & 139 & 223 / 699 & 34 \\*
                                         & ACRIN-6698              &   218 &   153 &  33 &  32 &  91 / 127 & 13 \\ \gap
\task{TNBC status}                       & MAMA-MIA      & 1,484 & 1,039 & 222 & 223 & 985 / 499 & 74 \\*
\desc{Triple-negative breast cancer from pathology \cls{neg.\ / pos.}.}
                                         & Duke          &   922 &   646 & 139 & 137 & 758 / 164 & 24 \\*
                                         & ACRIN-6698              &   218 &   153 &  33 &  32 & 147 / 71 & 10 \\ \gap
\task{Nottingham grade}                  & Duke          &   638 &   447 &  96 &  95 & 113 / 525 & 17 \\*
\desc{Histological (Nottingham) grade, binarized \cls{low / high}.} &&&&&&& \\
\midrule
\kind{Segmentation}
\task{Tumor segmentation}                & MAMA-MIA      & 1,506 & 1,052 & 224 & 230 & -- & -- \\*
\desc{Voxel mask of the tumor \cls{tumor / background}.}
                                         & NKI-Screening &   122 &    86 &  18 &  18 & -- & -- \\*
                                         & ACRIN-6698    &   218 &   152 &  32 &  34 & -- & -- \\ \gap
\task{FGT segmentation}                  & Duke          &   100 &    70 &  15 &  15 & -- & -- \\*
\desc{Voxel mask of fibroglandular tissue with expert masks \cls{FGT / background}.} &&&&&&& \\ \gap
\task{Left/right breast segmentation}    & BreastDivider & 1,509 & 1,056 & 226 & 227 & -- & -- \\*
\desc{3-class voxel mask separating the two breast regions \cls{background / left / right}.} &&&&&&& \\
\end{longtable}\endgroup

\subsubsection{Frozen feature extraction and downstream heads}
\label{sec:appendix_downstream_optim}

The frozen-feature protocol is summarized in the main Methods. Here, all volumes were reoriented and resampled to $1.5$\,mm isotropic spacing, then embedded at $448{\times}448$ pixels except for Pillar-0, which was evaluated at its fixed released $192{\times}384{\times}384$ input, reached by trilinear resizing along all three axes; released baselines retained their published intensity normalization without further model-specific tuning. For every frozen-feature segmentation task and split, the reference mask defined a continuous slice range from its first to its last positive slice. Volumes were restricted to this range, retaining intervening slices and the full in-plane field of view. The 2.5D and 3D encoders covered the resulting cropped volume with overlapping windows, and Gaussian-weighted averaging combined patch tokens in overlap regions. Dice was evaluated over this same cropped extent. Classification used complete volumes; the end-to-end Juno and nnU-Net comparison likewise evaluated whole volumes without reference-defined slice cropping.

Table~\ref{tab:downstream_optim} gives the exact decoder architectures, optimization settings, and checkpoint-selection criteria. The supervised comparison and metric definitions follow the common evaluation protocol described in the main Methods; no model-specific tuning was introduced for the frozen-feature comparisons.

\begin{table}[htbp]
\centering
\caption{\textbf{Downstream decoder optimization.} All decoders are trained on frozen embeddings. ROP: ReduceLROnPlateau. Select: validation metric used to retain a checkpoint.}
\label{tab:downstream_optim}
\footnotesize
\setlength{\tabcolsep}{4pt}
\begin{tabular}{>{\raggedright\arraybackslash}p{0.14\linewidth} >{\raggedright\arraybackslash}p{0.39\linewidth} >{\raggedright\arraybackslash}p{0.39\linewidth}}
\toprule
 & \textbf{Segmentation} (linear / MSConv) & \textbf{Classification} (all 3 heads) \\
\midrule
Loss & DiceCE ($\lambda_{\text{Dice}}{=}0.7$, $\lambda_{\text{CE}}{=}0.3$; squared predictions, softmax, background excluded, Dice smoothing constant $10^{-5}$, mean reduction; no class weighting) & Class-weighted BCE (binary; positive weight from training-split class ratio); class-weighted CE with label smoothing $0.1$ for multi-class variants \\
Optimizer & AdamW ($\beta_1{=}0.9$, $\beta_2{=}0.999$, $\epsilon{=}10^{-8}$), LR $10^{-3}$, weight decay $0.005$ & AdamW, weight decay $10^{-3}$ \\
LR schedule & ROP, factor $0.5$, patience $7$, threshold $0.005$, min LR $10^{-4}$, on val Dice & ROP, factor $0.5$, patience $3$, on val AUROC \\
LR (heads) & --- & Mean+Linear, Attn+Linear $10^{-3}$; Attn+MLP $10^{-4}$ \\
Batch & 1 volume / step, no accumulation & 1 bag / step, accumulate $16$ (effective $16$) \\
Epochs & Linear $25$, MSConv $50$ & $25$ \\
Select & Best val Dice & Best val balanced accuracy \\
Upsampling & Trilinear (\texttt{align\_corners=False}) to stored mask grid & --- \\
Head & Linear: $1{\times}1{\times}1$ \texttt{Conv3d}. MSConv: two $2\times$ upsampling stages + two $3{\times}3{\times}3$ convolutions (patch embedding $\to64$ channels $\to$ classes) & Projector to 128-d; gated attention (hidden $64$, or $[128,64]$ for MLP); Attn+MLP classifier $[128,64]$, dropout $0.1/0.3/0.2$ \\
\bottomrule
\end{tabular}
\end{table}

\subsubsection{End-to-end tumor segmentation}
\label{sec:supp_end_to_end}

The supervised comparison uses the same five MAMA-MIA folds over all $1{,}506$ volumes for both models, with $1.5$\,mm isotropic preprocessing and whole-volume evaluation without reference-defined slice cropping. nnU-Net v2 is trained from random initialization for $1000$ epochs in its default \texttt{3d\_fullres} configuration, a plain 3D U-Net with $30.8$M parameters, with a $112{\times}128{\times}128$-voxel training window and batch size $3$. For Juno, only the encoder is initialized from the pretrained checkpoint; the Primus decoder (\texttt{PatchDecode}) is randomly initialized, and both are fine-tuned jointly for $150$ epochs at batch size $8$ and learning rate $4{\times}10^{-5}$ with $12{\times}224{\times}224$, $24{\times}224{\times}224$, or $48{\times}224{\times}224$-voxel inputs. Positional embeddings are interpolated to the deeper token grids for the $24$- and $48$-slice models. Table~\ref{tab:nnunet_comparison} reports means across the five folds, with standard deviations of the fold means for Dice and IoU. The $12$-slice error analysis is reported in Supplementary Section~\ref{sec:appendix_whole_volume_errors}. The seg-metrics v1.2.7 convention is described in the main statistical analysis: empty predictions contribute zero to overlap metrics and are omitted from HD95 and MSD. Fine-tuning compute in Table~\ref{tab:nnunet_comparison} is the sum of the per-epoch training and validation times in the nnU-Net training logs; each fold ran uninterrupted on one RTX A6000. It excludes preprocessing and final inference. Pretraining compute is the logged training-loop wall time from initialization to the $100$k-step checkpoint ($106.9$\,h) multiplied by eight GPUs.

\section{Supplementary Results}
\label{sec:appendix}

This section reports the extended analyses that support the primary results in the main text: generalization across acquisition properties and lesion size, and additional segmentation and classification analyses, including the small-scale encoders. Each subsection introduces the comparison before its table or figure; sequence-specific and decoder-sensitivity analyses are descriptive rather than additional primary endpoints.

\subsection{Generalization across acquisition properties and lesion size}
\label{sec:appendix_acq}

These analyses ask whether the primary results hold across acquisition properties (view, scanner manufacturer and contributing center) and lesion size, rather than only in the pooled test sets. The tumor-segmentation subgroup analysis shows that the pooled result is not restricted to the predominant acquisition subgroup: despite predominantly axial and Philips pretraining, Juno remains competitive on sagittal examinations and across scanner vendors. View, vendor, center and case mix are partly confounded in MAMA-MIA, so these observations do not identify an independent effect of any acquisition property; they do show that the primary segmentation result is not confined to the dominant pretraining view or vendor. Absolute performance nonetheless depends on the examination. Duke is the most difficult contributing cohort for every model, and the smallest lesion quartile is the lowest-scoring group for every model. Juno-3D-B retains its relative advantage in all but one subgroup, and the shared lesion-size gradient emphasizes that representation comparisons and absolute segmentation performance answer different questions. Part of that gradient reflects the patch-grid resolution of the frozen evaluation (last subsection). The classification analysis repeats the view and center breakdown for the Attn+Linear decoder.

\FloatBarrier
\subsubsection{Tumor segmentation across acquisition properties and lesion size}
\label{sec:seg_data_axis}
We repeat the linear-decoder comparison \emph{within} subgroups of the test split, on MAMA-MIA tumor segmentation ($n{=}230$ test volumes; each volume's Dice averaged over the three decoder seeds), the only segmentation task whose manifest carries acquisition view, contributing center and scanner manufacturer for every examination. All seven models are scored on the identical split, so each subgroup is one fixed set of volumes evaluated seven times and the comparison across models within a panel is paired. Only subgroups with at least $10$ examinations are reported; no subgroup on this split falls below this threshold. Tumor size is binned on the lesion volume in mm$^3$ measured on the full-resolution expert mask rather than on any model's resampled grid, since the downstream in-plane resize scales each examination by a factor that depends on its own acquisition matrix and a voxel count taken after preprocessing would conflate lesion size with field of view. The bins are therefore defined once and applied to every model.

\begin{figure*}[htbp]
    \centering
    \includegraphics[width=\textwidth]{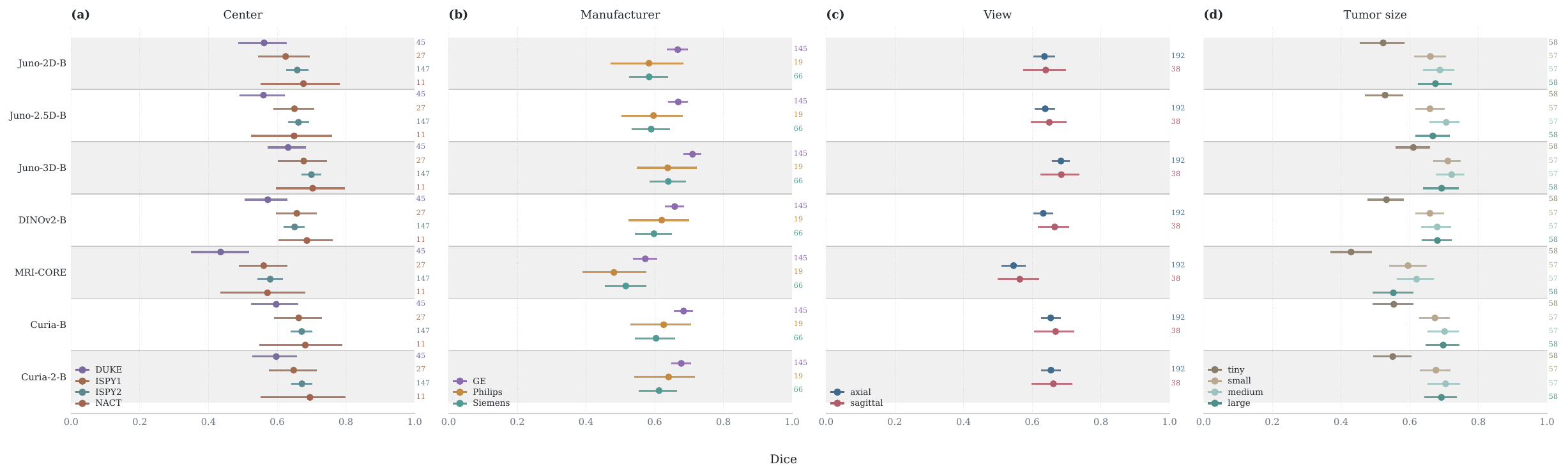}
    \caption{\textbf{MAMA-MIA tumor segmentation by subgroup.} Dice by (a)~contributing center, (b)~scanner manufacturer, (c)~acquisition view and (d)~tumor-volume quartile; linear decoder, per-volume Dice averaged over three seeds ($n{=}230$). Points are subgroup means with 95\% bootstrap intervals; numbers at right give the subgroup $n$.}
    \label{fig:seg_property}
\end{figure*}

\paragraph{Acquisition view.} Sagittal Dice exceeds axial for all seven models, by up to $0.033$ (DINOv2-B) and by only $0.001$ for Juno-3D-B (Figure~\ref{fig:seg_property}c). The direction is notable given that our pretraining corpus is $88.1\%$ axial and only $0.2\%$ sagittal (Table~\ref{tab:pretraining_cohort}): near-total absence of a view in pretraining is not visible as a deficit on that view downstream. Because the effect holds for the public baselines as well, we read it as a property of the sagittal subset rather than a signature of any model's pretraining distribution.

\paragraph{Scanner vendor.} Although $93.7\%$ of the pretraining examinations were acquired on Philips systems, GE is the highest-scoring vendor for all seven models in MAMA-MIA, leading the next-best vendor by $0.037$--$0.083$ Dice (Figure~\ref{fig:seg_property}b; GE $n{=}145$, Siemens $n{=}66$, Philips $n{=}19$). Which vendor is lowest varies by model. The consistent performance on GE provides evidence that the learned representations transfer beyond the dominant pretraining vendor, but the vendor groups also differ in center and case mix and should not be interpreted as an intrinsic advantage of GE imaging.

\paragraph{Contributing center.} Duke is the lowest-scoring center for all seven models, and no other center is lowest for any of them; the gap from Duke to ISPY2 ranges from $0.068$ (Juno-3D-B) to $0.144$ (MRI-CORE) (Figure~\ref{fig:seg_property}a; ISPY2 $n{=}147$, Duke $n{=}45$, ISPY1 $n{=}27$, NACT $n{=}11$).

These three groupings are not independent on this cohort. Sagittal is exactly ISPY1 together with NACT, NACT is entirely GE, and Duke contains no Philips examinations, so the same volumes are being regrouped three ways and the panels should be read together rather than as separate axes. What they establish jointly is that a handful of sub-cohorts are uniformly harder or easier for every model in the comparison, which is a property of those examinations and not of any representation.

\paragraph{Tumor size.} The smallest quartile of native lesion volume is the lowest-scoring subgroup for every one of the seven models, and the rise from it to each model's peak is large, from $0.111$ (Juno-3D-B) to $0.191$ (MRI-CORE) Dice (Figure~\ref{fig:seg_property}d; quartile edges $5.3$, $9.8$ and $25.8\,\mathrm{cm}^3$, $57$--$58$ volumes each). This is the one effect in the analysis that does not rest on agreement across models: for every model individually, the smallest-quartile interval is disjoint from the peak interval. The gradient is not monotone, since for six of the seven models the peak is the third quartile with the largest falling back, but those two intervals overlap for every model, so we read the axis as a strong small-lesion penalty that flattens out rather than as evidence that the largest lesions are harder. Section~\ref{sec:resolution_limit} quantifies how much of that penalty the patch grid accounts for.

The subgroup view supports the pooled ranking of Table~\ref{tab:segmentation} rather than qualifying it: Juno-3D-B leads Curia, the strongest public baseline on this task, in twelve of these thirteen subgroups, the exception being the largest tumor quartile (by $0.005$ Dice).

\subsubsection{Classification across acquisition properties}
\label{sec:appendix_cls_property}
\begin{figure}[p]
    \centering
    \begin{subfigure}{\linewidth}
        \centering
        \includegraphics[width=\linewidth]{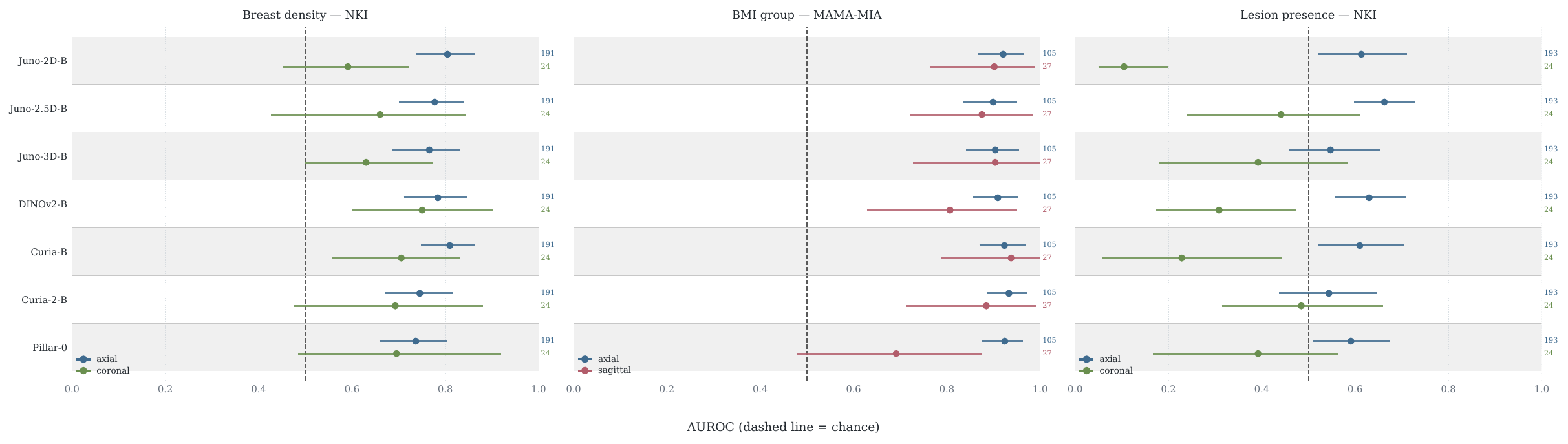}
        \caption{By acquisition view.}
        \label{fig:cls_property_view}
    \end{subfigure}\\[6pt]
    \begin{subfigure}{\linewidth}
        \centering
        \includegraphics[width=\linewidth]{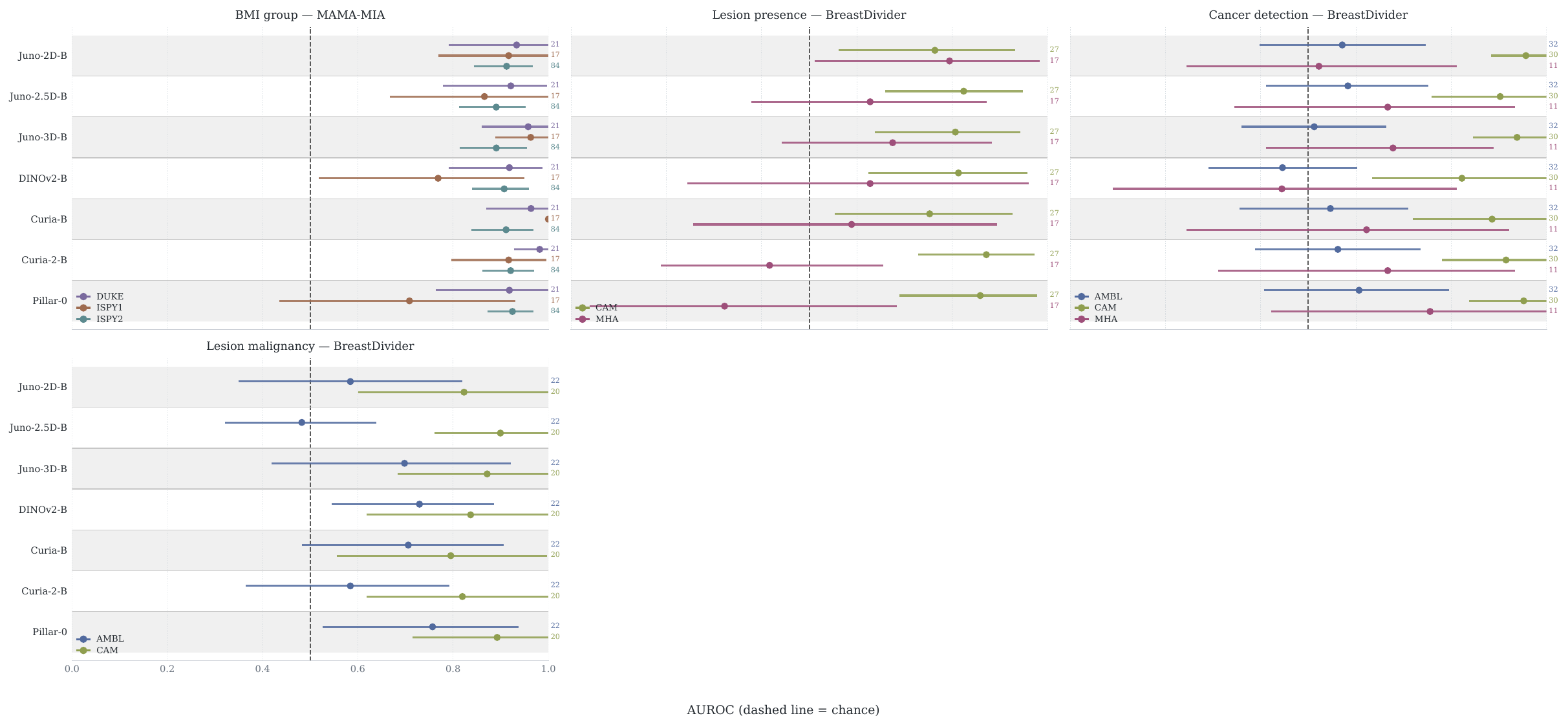}
        \caption{By contributing center.}
        \label{fig:cls_property_center}
    \end{subfigure}
    \caption{\textbf{Classification by acquisition property.} Attn+Linear AUROC, mean over three seeds, per subgroup with 95\% patient-level bootstrap intervals. Dashed line: chance.}
    \label{fig:cls_property}
\end{figure}

We repeated the Attn+Linear evaluation within subgroups defined by acquisition view and, in multicenter cohorts (MAMA-MIA and the six-center BreastDivider subset), contributing center (Figure~\ref{fig:cls_property}). Only subgroups with at least $10$ examinations and at least five in the minority class are reported, and a task--dataset row is shown only when at least two subgroups remain. On NKI-Screening breast-density classification, every model was lower on coronal than axial examinations; on BreastDivider lesion tasks, performance also varied substantially by contributing center. These patterns were shared across models and are reported as cohort-level descriptive analyses. The CAM center subgroup combines BRAID1 and TRICKS; Supplementary Section~\ref{sec:appendix_cls_bd_source} evaluates the source baseline with these studies separated.

\subsubsection{Patch-grid resolution and the small-lesion gradient}
\label{sec:appendix_patch_grid}

\label{sec:resolution_limit}
\label{sec:tumor_size}
Part of the small-lesion gradient reflects the spatial resolution of the frozen evaluation. The linear decoder predicts on the patch-token grid before upsampling, so the grid limits the attainable Dice for lesions covered by few tokens (Supplementary Table~\ref{tab:dice_ceiling}). On the $16{\times}16$ grid, the ceiling rises from $0.88$ for lesions covering five to nine tokens to $0.94$ for lesions covering twenty or more, a smaller range than the small-lesion penalty of $0.11$--$0.19$ Dice observed for every model. The finer in-plane grid of Juno-3D raises the ceiling by about $0.01$ in every bin ($0.934$ versus $0.921$ across the MAMA-MIA test split), less than half of its margin over Juno-2D-B. The two grids differ more on screening-sized lesions: $84\%$ of NKI-Screening lesions cover at most four tokens on the $16{\times}16$ grid, compared with $16\%$ on the Juno-3D grid (Table~\ref{tab:tumor_size}). The low Dice on these lesions should therefore be read as a matched representation comparison rather than as the performance attainable with task-specific segmentation design.

{\def\junoforcedplacement{!htbp}\begin{table}[htbp]
\centering
\caption{\textbf{Oracle Dice ceiling of the patch-token grid.} Highest Dice found for a labeling of the token grid at $448^2$ input, MAMA-MIA test split. $16{\times}16$: all 16-pixel-patch encoders; Juno-3D: $4{\times}8{\times}8$-voxel patches. Lesions binned by $16{\times}16$ tokens covered. Ceilings are lower bounds.}
\label{tab:dice_ceiling}
\setlength{\tabcolsep}{6pt}
\begin{tabular}{l c c c c}
\toprule
 & & \textbf{Juno-3D tokens} & \multicolumn{2}{c}{\textbf{Oracle Dice ceiling}} \\
\cmidrule(lr){4-5}
$16{\times}16$ tokens covered & Test cases & (median) & $16{\times}16$ grid & Juno-3D grid \\
\midrule
$\le 4$        & $2$ & $7$ & $0.76$ & $0.78$ \\
$5$--$9$       & $30$ & $20$ & $0.88$ & $0.90$ \\
$10$--$19$     & $56$ & $40$ & $0.90$ & $0.92$ \\
$20$--$49$     & $90$ & $97$ & $0.94$ & $0.95$ \\
$\ge 50$       & $52$ & $316$ & $0.94$ & $0.95$ \\
\midrule
All            & $230$ & $80$ & $0.92$ & $0.93$ \\
\bottomrule
\end{tabular}
\end{table}

\begin{table}[htbp]
\centering
\caption{\textbf{Lesion size and patch-grid coverage in the tumor segmentation test sets.} Median~[IQR] over test lesions. Equivalent diameter: diameter of a sphere of the same volume. Tokens covered: in-plane patch columns touched by the lesion on the $16{\times}16$ grid at $448^2$ ($28{\times}28$ tokens) and $224^2$ ($14{\times}14$ tokens), and on Juno-3D's $8{\times}8$ in-plane grid at $448^2$ ($56{\times}56$ tokens; each token also spans four slices).}
\label{tab:tumor_size}
\setlength{\tabcolsep}{6pt}
\begin{tabular}{l c c c}
\toprule
& \textbf{NKI-Screening} & \textbf{MAMA-MIA} & \textbf{ACRIN-6698} \\
\midrule
Native volume (mm$^3$)                   & $489$        & $9849$          & $3727$ \\
Equiv.\ diameter (mm)                    & $9.8$        & $26.6$          & $19.2$ \\
\midrule
\multicolumn{4}{@{}l}{\textit{Evaluation grid, $448^2$ ($28{\times}28$ tokens)}} \\
\quad Tokens covered                     & $4$ $[2,4]$  & $26$ $[14,44]$  & $8$ $[6,12]$ \\
\quad \% lesions $\le 4$ tokens          & $84\%$       & $1\%$           & $12\%$ \\
\midrule
\multicolumn{4}{@{}l}{\textit{Native grid, $224^2$ ($14{\times}14$ tokens)}} \\
\quad Tokens covered                     & $2$ $[1,2]$  & $9$ $[6,15]$    & $4$ $[3,4]$ \\
\quad \% lesions $\le 4$ tokens          & $95\%$       & $17\%$          & $76\%$ \\
\midrule
\multicolumn{4}{@{}l}{\textit{Juno-3D grid, $448^2$ ($56{\times}56$ in-plane tokens)}} \\
\quad Tokens covered                     & $8$ $[6,8]$  & $80$ $[39,144]$ & $18$ $[13,29]$ \\
\quad \% lesions $\le 4$ tokens          & $16\%$       & $0\%$           & $0\%$ \\
\bottomrule
\end{tabular}
\end{table}
}

\FloatBarrier
\subsection{Segmentation}
\label{sec:appendix_seg}

Extended segmentation analyses that support the primary results: paired model comparisons, the small-scale encoders, further sequence-type analyses, and probes with higher-capacity decoders. Each subsection introduces the comparison before its table or figure.

\FloatBarrier
\subsubsection{Paired model comparisons}
\label{sec:appendix_seg_paired}
Table~\ref{tab:seg_paired_differences} gives, for each segmentation task, the Dice difference between every model and Juno-3D-B with a paired bootstrap interval over the shared test patients.

{\def\junoforcedplacement{!htbp}\begin{table}[t]
\centering
\caption{\textbf{Paired Dice differences against Juno-3D-B, linear decoder.} Tumor, left/right breast and FGT segmentation; model minus Juno-3D-B, so a negative value favours Juno-3D-B. The point estimate is the difference in 3-seed mean Dice; below it is the 95\% paired percentile bootstrap interval, which applies the same 2{,}000 resampled test-patient indices to both models. Intervals that exclude zero are in \textbf{bold}.}
\label{tab:seg_paired_differences}
\setlength{\tabcolsep}{6pt}
\begin{tabular}{lccc}
\toprule
\textbf{Model} & \textbf{Tumor} & \textbf{Breast (L/R)} & \textbf{FGT} \\
\midrule
Juno-2D-S   & $\mathbf{-0.0713}$\,{\tiny\textcolor{black!42}{[-.0866, -.0580]}} & $\mathbf{-0.0183}$\,{\tiny\textcolor{black!42}{[-.0203, -.0164]}} & $\mathbf{-0.0268}$\,{\tiny\textcolor{black!42}{[-.0345, -.0185]}} \\
Juno-2D-B   & $\mathbf{-0.0476}$\,{\tiny\textcolor{black!42}{[-.0612, -.0350]}} & $\mathbf{-0.0107}$\,{\tiny\textcolor{black!42}{[-.0122, -.0092]}} & $\mathbf{-0.0213}$\,{\tiny\textcolor{black!42}{[-.0305, -.0126]}} \\
Juno-2.5D-S   & $\mathbf{-0.0638}$\,{\tiny\textcolor{black!42}{[-.0779, -.0505]}} & $\mathbf{-0.0253}$\,{\tiny\textcolor{black!42}{[-.0276, -.0230]}} & $\mathbf{-0.0309}$\,{\tiny\textcolor{black!42}{[-.0426, -.0191]}} \\
Juno-2.5D-B   & $\mathbf{-0.0440}$\,{\tiny\textcolor{black!42}{[-.0553, -.0326]}} & $\mathbf{-0.0148}$\,{\tiny\textcolor{black!42}{[-.0164, -.0131]}} & $\mathbf{-0.0279}$\,{\tiny\textcolor{black!42}{[-.0380, -.0184]}} \\
Juno-3D-S   & $\mathbf{-0.0314}$\,{\tiny\textcolor{black!42}{[-.0443, -.0189]}} & $\mathbf{-0.0080}$\,{\tiny\textcolor{black!42}{[-.0093, -.0069]}} & $\mathbf{-0.0062}$\,{\tiny\textcolor{black!42}{[-.0122, -.0006]}} \\
DINOv2-S   & $\mathbf{-0.0601}$\,{\tiny\textcolor{black!42}{[-.0743, -.0463]}} & $\mathbf{-0.0805}$\,{\tiny\textcolor{black!42}{[-.0845, -.0763]}} & $\mathbf{-0.0496}$\,{\tiny\textcolor{black!42}{[-.0675, -.0332]}} \\
DINOv2-B   & $\mathbf{-0.0461}$\,{\tiny\textcolor{black!42}{[-.0596, -.0319]}} & $\mathbf{-0.0634}$\,{\tiny\textcolor{black!42}{[-.0668, -.0600]}} & $\mathbf{-0.0355}$\,{\tiny\textcolor{black!42}{[-.0490, -.0226]}} \\
MRI-CORE   & $\mathbf{-0.1351}$\,{\tiny\textcolor{black!42}{[-.1550, -.1147]}} & $\mathbf{-0.0603}$\,{\tiny\textcolor{black!42}{[-.0639, -.0568]}} & $\mathbf{-0.1637}$\,{\tiny\textcolor{black!42}{[-.2292, -.1075]}} \\
Curia-B   & $\mathbf{-0.0276}$\,{\tiny\textcolor{black!42}{[-.0405, -.0153]}} & $\mathbf{-0.0104}$\,{\tiny\textcolor{black!42}{[-.0122, -.0083]}} & $\mathbf{-0.0223}$\,{\tiny\textcolor{black!42}{[-.0329, -.0110]}} \\
Curia-2-B   & $\mathbf{-0.0282}$\,{\tiny\textcolor{black!42}{[-.0412, -.0152]}} & $\mathbf{-0.0096}$\,{\tiny\textcolor{black!42}{[-.0111, -.0080]}} & $\mathbf{-0.0250}$\,{\tiny\textcolor{black!42}{[-.0377, -.0134]}} \\
\bottomrule
\end{tabular}
\end{table}
}

\FloatBarrier
\subsubsection{Small-scale encoders}
\label{sec:appendix_small}
Each Juno spatial configuration was also pretrained with a ViT-Small backbone (Juno-2D-S, Juno-2.5D-S, Juno-3D-S) on the same corpus, with the same objective and 100-epoch schedule as the Base ablations. Together with DINOv2-S, these models were evaluated with the identical frozen-feature protocol, test sets, and decoders as the main-text comparisons, and are reported here alongside their Base-size counterparts for comparison; the public baselines are omitted.

Table~\ref{tab:segmentation_small} is the small-scale counterpart of Table~\ref{tab:segmentation}. The spatial-configuration ordering matches the Base scale: Juno-3D-S exceeds Juno-2D-S on tumor ($0.6524$ versus $0.6125$), breast ($0.9305$ versus $0.9202$), and FGT ($0.5635$ versus $0.5428$), whereas Juno-2.5D-S is lower than Juno-2D-S on breast and FGT and slightly higher on tumor ($0.6200$ versus $0.6125$). Every Base model exceeds its Small counterpart on every task.

{\def\junoforcedplacement{!htbp}\begin{table}[t]
\centering
\caption{\textbf{Frozen-feature segmentation with a linear decoder, small-scale encoders.} Dice on tumor (MAMA-MIA), left/right breast (BreastDivider) and FGT (Duke), next to the base-size counterparts; mean over three seeds with the 95\% patient-level bootstrap interval in brackets.}
\label{tab:segmentation_small}
\setlength{\tabcolsep}{6pt}
\begin{tabular}{lccc}
\toprule
\textbf{Model} & \textbf{Tumor} & \textbf{Breast (L/R)} & \textbf{FGT} \\
\midrule
Juno-2D-S   & $0.6125$\,{\tiny\textcolor{black!42}{[.586, .641]}} & $0.9202$\,{\tiny\textcolor{black!42}{[.913, .926]}} & $0.5428$\,{\tiny\textcolor{black!42}{[.422, .651]}} \\
Juno-2D-B   & $0.6362$\,{\tiny\textcolor{black!42}{[.609, .664]}} & $0.9279$\,{\tiny\textcolor{black!42}{[.921, .933]}} & $0.5483$\,{\tiny\textcolor{black!42}{[.429, .655]}} \\
Juno-2.5D-S   & $0.6200$\,{\tiny\textcolor{black!42}{[.592, .647]}} & $0.9133$\,{\tiny\textcolor{black!42}{[.906, .919]}} & $0.5387$\,{\tiny\textcolor{black!42}{[.414, .649]}} \\
Juno-2.5D-B   & $0.6398$\,{\tiny\textcolor{black!42}{[.614, .665]}} & $0.9238$\,{\tiny\textcolor{black!42}{[.917, .929]}} & $0.5417$\,{\tiny\textcolor{black!42}{[.422, .648]}} \\
Juno-3D-S   & $0.6524$\,{\tiny\textcolor{black!42}{[.626, .678]}} & $0.9305$\,{\tiny\textcolor{black!42}{[.923, .936]}} & $0.5635$\,{\tiny\textcolor{black!42}{[.440, .672]}} \\
Juno-3D-B   & $0.6838$\,{\tiny\textcolor{black!42}{[.659, .708]}} & $0.9385$\,{\tiny\textcolor{black!42}{[.933, .943]}} & $0.5696$\,{\tiny\textcolor{black!42}{[.446, .680]}} \\
\midrule
DINOv2-S   & $0.6238$\,{\tiny\textcolor{black!42}{[.598, .650]}} & $0.8580$\,{\tiny\textcolor{black!42}{[.851, .865]}} & $0.5201$\,{\tiny\textcolor{black!42}{[.400, .627]}} \\
DINOv2-B   & $0.6377$\,{\tiny\textcolor{black!42}{[.614, .661]}} & $0.8752$\,{\tiny\textcolor{black!42}{[.868, .882]}} & $0.5341$\,{\tiny\textcolor{black!42}{[.415, .640]}} \\
\bottomrule
\end{tabular}
\end{table}
}

\FloatBarrier
\subsubsection{Segmentation across sequence type}
\label{sec:appendix_seg_sequencetype}
Sequence-type analyses beyond those in the main text: the linear probe on MAMA-MIA subtraction images and the small-scale encoders on the sequence-type benchmarks.

\paragraph{Linear probe on MAMA-MIA subtraction images.}
\label{sec:appendix_additional_seg_sequences}
Table~\ref{tab:tumor_contrast} compares post-contrast and subtraction inputs for MAMA-MIA tumor segmentation with the linear probe. Dice is higher with subtraction input for every model.

{\def\junoforcedplacement{!htbp}\begin{table}[t]
\centering
\caption{\textbf{MAMA-MIA tumor segmentation from post-contrast versus subtraction input.} Linear-decoder Dice, mean over seeds with the 95\% patient-level bootstrap interval in brackets; $\Delta$: subtraction minus post1. Best per column in bold; largest $\Delta$ in italics.}
\label{tab:tumor_contrast}
\setlength{\tabcolsep}{6pt}
\begin{tabular}{lccc}
\toprule
\textbf{Model} & \textbf{post1} & \textbf{sub} & $\boldsymbol{\Delta}$ \\
\midrule
Juno-2D-S   & $0.6125$\,{\tiny\textcolor{black!42}{[.586, .641]}} & $0.6313$\,{\tiny\textcolor{black!42}{[.603, .661]}} & $+0.0188$ \\
Juno-2D-B   & $0.6362$\,{\tiny\textcolor{black!42}{[.609, .664]}} & $0.6446$\,{\tiny\textcolor{black!42}{[.618, .673]}} & $+0.0084$ \\
Juno-2.5D-S   & $0.6200$\,{\tiny\textcolor{black!42}{[.592, .647]}} & $0.6327$\,{\tiny\textcolor{black!42}{[.606, .661]}} & $+0.0127$ \\
Juno-2.5D-B   & $0.6398$\,{\tiny\textcolor{black!42}{[.614, .665]}} & $0.6594$\,{\tiny\textcolor{black!42}{[.635, .685]}} & $+0.0196$ \\
Juno-3D-S   & $0.6524$\,{\tiny\textcolor{black!42}{[.626, .678]}} & $0.6597$\,{\tiny\textcolor{black!42}{[.635, .685]}} & $+0.0073$ \\
Juno-3D-B   & $\mathbf{0.6838}$\,{\tiny\textcolor{black!42}{[.659, .708]}} & $\mathbf{0.6887}$\,{\tiny\textcolor{black!42}{[.666, .712]}} & $+0.0049$ \\
\midrule
DINOv2-S   & $0.6238$\,{\tiny\textcolor{black!42}{[.598, .650]}} & $0.6292$\,{\tiny\textcolor{black!42}{[.604, .656]}} & $+0.0054$ \\
DINOv2-B   & $0.6377$\,{\tiny\textcolor{black!42}{[.614, .661]}} & $0.6446$\,{\tiny\textcolor{black!42}{[.620, .671]}} & $+0.0069$ \\
MRI-CORE   & $0.5487$\,{\tiny\textcolor{black!42}{[.519, .579]}} & $0.5826$\,{\tiny\textcolor{black!42}{[.553, .613]}} & $\textit{+0.0339}$ \\
Curia-B   & $0.6562$\,{\tiny\textcolor{black!42}{[.630, .681]}} & $0.6678$\,{\tiny\textcolor{black!42}{[.641, .694]}} & $+0.0116$ \\
Curia-2-B   & $0.6557$\,{\tiny\textcolor{black!42}{[.630, .681]}} & $0.6693$\,{\tiny\textcolor{black!42}{[.643, .696]}} & $+0.0136$ \\
\bottomrule
\end{tabular}
\end{table}
}

\paragraph{Small-scale encoders across sequence type.}
On BreastDivider (Table~\ref{tab:seg_breastdivider_sequencetype_small}), Juno-3D-S has the highest Dice among the small-scale encoders for all four sequence types, and, as at Base scale, subtraction is the lowest- and T2w the highest-scoring sequence for every model. On ACRIN-6698 (Table~\ref{tab:acrin_tumor_segmentation_small}), Juno-3D-S is highest on both diffusion sequences and every model performs better on DWI than on ADC. On NKI-Screening (Table~\ref{tab:nki_seg_heap_per_seq_small}), the ordering of sequence types matches the Base models: post-contrast and subtraction are strongest and pre-contrast is weak.

{\def\junoforcedplacement{!htbp}\begin{table}[t]
\centering
\caption{\textbf{BreastDivider left/right breast segmentation across sequence types, small-scale encoders.} Dice with one linear decoder per input sequence, next to the base-size counterparts; mean over three seeds with the 95\% patient-level bootstrap interval in brackets.}
\label{tab:seg_breastdivider_sequencetype_small}
\setlength{\tabcolsep}{3pt}
\begin{tabular}{lcccc}
\toprule
\textbf{Model} & \textbf{Pre} & \textbf{Post1} & \textbf{Sub} & \textbf{T2w} \\
\midrule
Juno-2D-S   & $0.9153$\,{\tiny\textcolor{black!42}{[.908, .921]}} & $0.9202$\,{\tiny\textcolor{black!42}{[.913, .926]}} & $0.8878$\,{\tiny\textcolor{black!42}{[.879, .895]}} & $0.9243$\,{\tiny\textcolor{black!42}{[.916, .930]}} \\
Juno-2D-B   & $0.9241$\,{\tiny\textcolor{black!42}{[.918, .929]}} & $0.9279$\,{\tiny\textcolor{black!42}{[.921, .933]}} & $0.8982$\,{\tiny\textcolor{black!42}{[.890, .905]}} & $0.9294$\,{\tiny\textcolor{black!42}{[.922, .935]}} \\
Juno-2.5D-S   & $0.9073$\,{\tiny\textcolor{black!42}{[.899, .914]}} & $0.9133$\,{\tiny\textcolor{black!42}{[.906, .919]}} & $0.8697$\,{\tiny\textcolor{black!42}{[.859, .879]}} & $0.9170$\,{\tiny\textcolor{black!42}{[.909, .924]}} \\
Juno-2.5D-B   & $0.9215$\,{\tiny\textcolor{black!42}{[.915, .927]}} & $0.9238$\,{\tiny\textcolor{black!42}{[.917, .929]}} & $0.8928$\,{\tiny\textcolor{black!42}{[.884, .900]}} & $0.9288$\,{\tiny\textcolor{black!42}{[.922, .934]}} \\
Juno-3D-S   & $0.9272$\,{\tiny\textcolor{black!42}{[.920, .932]}} & $0.9305$\,{\tiny\textcolor{black!42}{[.923, .936]}} & $0.9047$\,{\tiny\textcolor{black!42}{[.895, .912]}} & $0.9314$\,{\tiny\textcolor{black!42}{[.924, .937]}} \\
Juno-3D-B   & $0.9370$\,{\tiny\textcolor{black!42}{[.931, .941]}} & $0.9385$\,{\tiny\textcolor{black!42}{[.933, .943]}} & $0.9212$\,{\tiny\textcolor{black!42}{[.913, .927]}} & $0.9407$\,{\tiny\textcolor{black!42}{[.934, .945]}} \\
\midrule
DINOv2-S   & $0.8582$\,{\tiny\textcolor{black!42}{[.851, .865]}} & $0.8580$\,{\tiny\textcolor{black!42}{[.851, .865]}} & $0.8407$\,{\tiny\textcolor{black!42}{[.832, .848]}} & $0.8746$\,{\tiny\textcolor{black!42}{[.867, .881]}} \\
DINOv2-B   & $0.8760$\,{\tiny\textcolor{black!42}{[.869, .882]}} & $0.8752$\,{\tiny\textcolor{black!42}{[.868, .882]}} & $0.8603$\,{\tiny\textcolor{black!42}{[.852, .867]}} & $0.8883$\,{\tiny\textcolor{black!42}{[.881, .895]}} \\
\bottomrule
\end{tabular}
\end{table}
}

{\def\junoforcedplacement{!htbp}\begin{table}[htbp]
\centering
\caption{\textbf{Tumor segmentation across sequence types on NKI-Screening and ACRIN-6698, small-scale encoders.} Dice with one linear decoder per input sequence, next to the base-size counterparts; mean over three seeds with the 95\% patient-level bootstrap interval in brackets. Numbers under each NKI-Screening sequence: training/validation/test patients.}
\label{tab:nki_seg_heap_per_seq_small}
\label{tab:acrin_tumor_segmentation_small}
\footnotesize
\setlength{\tabcolsep}{2.5pt}
\begin{tabular}{lccc@{\hspace{12pt}}cc}
\toprule
 & \multicolumn{3}{c}{\textbf{NKI-Screening}} & \multicolumn{2}{c}{\textbf{ACRIN-6698}} \\
\cmidrule(lr){2-4} \cmidrule(lr){5-6}
\textbf{Model} & \textbf{Pre} & \textbf{Post1} & \textbf{Sub} & \textbf{ADC} & \textbf{DWI-b800} \\
& {\scriptsize 84/18/18} & {\scriptsize 86/18/18} & {\scriptsize 86/18/18} &  &  \\
\midrule
Juno-2D-S & $0.107$\,{\tiny\textcolor{black!42}{[.043, .182]}} & $0.294$\,{\tiny\textcolor{black!42}{[.194, .398]}} & $0.314$\,{\tiny\textcolor{black!42}{[.205, .426]}} & $0.316$\,{\tiny\textcolor{black!42}{[.244, .391]}} & $0.368$\,{\tiny\textcolor{black!42}{[.300, .436]}} \\
Juno-2D-B & $0.074$\,{\tiny\textcolor{black!42}{[.025, .134]}} & $0.313$\,{\tiny\textcolor{black!42}{[.216, .410]}} & $0.306$\,{\tiny\textcolor{black!42}{[.206, .411]}} & $0.324$\,{\tiny\textcolor{black!42}{[.255, .390]}} & $0.366$\,{\tiny\textcolor{black!42}{[.299, .433]}} \\
Juno-2.5D-S & $0.112$\,{\tiny\textcolor{black!42}{[.041, .198]}} & $0.331$\,{\tiny\textcolor{black!42}{[.233, .427]}} & $0.324$\,{\tiny\textcolor{black!42}{[.220, .432]}} & $0.336$\,{\tiny\textcolor{black!42}{[.264, .405]}} & $0.376$\,{\tiny\textcolor{black!42}{[.314, .436]}} \\
Juno-2.5D-B & $0.115$\,{\tiny\textcolor{black!42}{[.049, .188]}} & $0.359$\,{\tiny\textcolor{black!42}{[.262, .456]}} & $0.334$\,{\tiny\textcolor{black!42}{[.234, .428]}} & $0.349$\,{\tiny\textcolor{black!42}{[.275, .420]}} & $0.363$\,{\tiny\textcolor{black!42}{[.296, .430]}} \\
Juno-3D-S & $0.164$\,{\tiny\textcolor{black!42}{[.077, .255]}} & $0.456$\,{\tiny\textcolor{black!42}{[.351, .556]}} & $0.451$\,{\tiny\textcolor{black!42}{[.350, .546]}} & $0.403$\,{\tiny\textcolor{black!42}{[.324, .481]}} & $0.471$\,{\tiny\textcolor{black!42}{[.406, .530]}} \\
Juno-3D-B & $0.163$\,{\tiny\textcolor{black!42}{[.091, .241]}} & $0.466$\,{\tiny\textcolor{black!42}{[.358, .563]}} & $0.462$\,{\tiny\textcolor{black!42}{[.353, .566]}} & $0.414$\,{\tiny\textcolor{black!42}{[.339, .487]}} & $0.468$\,{\tiny\textcolor{black!42}{[.403, .528]}} \\
\midrule
DINOv2-S & $0.034$\,{\tiny\textcolor{black!42}{[.009, .071]}} & $0.286$\,{\tiny\textcolor{black!42}{[.195, .385]}} & $0.282$\,{\tiny\textcolor{black!42}{[.185, .386]}} & $0.280$\,{\tiny\textcolor{black!42}{[.212, .346]}} & $0.379$\,{\tiny\textcolor{black!42}{[.309, .446]}} \\
DINOv2-B & $0.074$\,{\tiny\textcolor{black!42}{[.028, .131]}} & $0.290$\,{\tiny\textcolor{black!42}{[.204, .381]}} & $0.294$\,{\tiny\textcolor{black!42}{[.203, .390]}} & $0.302$\,{\tiny\textcolor{black!42}{[.237, .365]}} & $0.400$\,{\tiny\textcolor{black!42}{[.334, .462]}} \\
\bottomrule
\end{tabular}
\end{table}
}

\paragraph{Paired sequence comparisons.}
Table~\ref{tab:seg_seq_paired_differences} gives, for each model, the Dice difference between each sequence and the reference sequence of its dataset. On BreastDivider, subtraction is lower than post-contrast~1 for every model, whereas pre-contrast and T2w differ by less than $0.015$. On NKI-Screening, pre-contrast is lower than post-contrast~1 by $0.22$ on average, whereas subtraction does not differ reliably. On ACRIN-6698, ADC is lower than DWI $b{=}800$ on average, with intervals excluding zero for four of the seven models.

{\def\junoforcedplacement{!htbp}\begin{table}[!htbp]
\centering
\caption{\textbf{Paired Dice differences between input sequences, linear decoder.} Companion of Tables~\ref{tab:seg_breastdivider_sequencetype} and~\ref{tab:nki_seg_heap_per_seq}: for each model, Dice on a sequence minus Dice on the reference sequence, post-contrast~1 for BreastDivider left/right breast and NKI-Screening tumor, and DWI-$b$800 for ACRIN-6698 tumor, which has no post-contrast input. A positive value favours the compared sequence. Within a dataset every sequence is scored on the same test patients (BreastDivider 227, NKI-Screening 18, ACRIN-6698 34). The point estimate is the difference in 3-seed mean Dice; below it is the 95\% paired percentile bootstrap interval (2{,}000 resamples of test patients, per-patient Dice averaged over seeds, the same resampled patients for both sequences). \textit{Mean} averages the differences over the models shown. Intervals that exclude zero are in \textbf{bold}.}
\label{tab:seg_seq_paired_differences}
\small
\setlength{\tabcolsep}{3pt}
\renewcommand{\arraystretch}{1.0}
\begin{tabular}{lcccccc}
\toprule
& \multicolumn{3}{c}{\textbf{BreastDivider} {\scriptsize($-$\,Post1)}} & \multicolumn{2}{c}{\textbf{NKI-Screening} {\scriptsize($-$\,Post1)}} & \multicolumn{1}{c}{\textbf{ACRIN-6698} {\scriptsize($-$\,DWI-$b$800)}} \\
\cmidrule(lr){2-4}\cmidrule(lr){5-6}\cmidrule(lr){7-7}
\textbf{Model} & \textbf{Pre} & \textbf{Sub} & \textbf{T2w} & \textbf{Pre} & \textbf{Sub} & \textbf{ADC} \\
\midrule
Juno-2D-B & \makecell[tc]{$\mathbf{-0.0038}$\\[-1pt]{\tiny\textcolor{black!42}{[-0.0046, -0.0030]}}} & \makecell[tc]{$\mathbf{-0.0297}$\\[-1pt]{\tiny\textcolor{black!42}{[-0.0328, -0.0268]}}} & \makecell[tc]{$+0.0015$\\[-1pt]{\tiny\textcolor{black!42}{[-0.0015, +0.0041]}}} & \makecell[tc]{$\mathbf{-0.2394}$\\[-1pt]{\tiny\textcolor{black!42}{[-0.3277, -0.1544]}}} & \makecell[tc]{$-0.0074$\\[-1pt]{\tiny\textcolor{black!42}{[-0.0700, +0.0482]}}} & \makecell[tc]{$-0.0419$\\[-1pt]{\tiny\textcolor{black!42}{[-0.0923, +0.0139]}}} \\
Juno-2.5D-B & \makecell[tc]{$\mathbf{-0.0022}$\\[-1pt]{\tiny\textcolor{black!42}{[-0.0031, -0.0015]}}} & \makecell[tc]{$\mathbf{-0.0310}$\\[-1pt]{\tiny\textcolor{black!42}{[-0.0346, -0.0279]}}} & \makecell[tc]{$\mathbf{+0.0050}$\\[-1pt]{\tiny\textcolor{black!42}{[+0.0016, +0.0077]}}} & \makecell[tc]{$\mathbf{-0.2443}$\\[-1pt]{\tiny\textcolor{black!42}{[-0.3352, -0.1676]}}} & \makecell[tc]{$-0.0257$\\[-1pt]{\tiny\textcolor{black!42}{[-0.0754, +0.0148]}}} & \makecell[tc]{$-0.0144$\\[-1pt]{\tiny\textcolor{black!42}{[-0.0657, +0.0408]}}} \\
Juno-3D-B & \makecell[tc]{$\mathbf{-0.0015}$\\[-1pt]{\tiny\textcolor{black!42}{[-0.0022, -0.0008]}}} & \makecell[tc]{$\mathbf{-0.0173}$\\[-1pt]{\tiny\textcolor{black!42}{[-0.0203, -0.0147]}}} & \makecell[tc]{$+0.0022$\\[-1pt]{\tiny\textcolor{black!42}{[-0.0001, +0.0043]}}} & \makecell[tc]{$\mathbf{-0.3038}$\\[-1pt]{\tiny\textcolor{black!42}{[-0.4072, -0.1982]}}} & \makecell[tc]{$-0.0042$\\[-1pt]{\tiny\textcolor{black!42}{[-0.0576, +0.0436]}}} & \makecell[tc]{$-0.0542$\\[-1pt]{\tiny\textcolor{black!42}{[-0.1203, +0.0119]}}} \\
\addlinespace[1pt]
DINOv2-B & \makecell[tc]{$+0.0008$\\[-1pt]{\tiny\textcolor{black!42}{[-0.0006, +0.0023]}}} & \makecell[tc]{$\mathbf{-0.0149}$\\[-1pt]{\tiny\textcolor{black!42}{[-0.0183, -0.0117]}}} & \makecell[tc]{$\mathbf{+0.0131}$\\[-1pt]{\tiny\textcolor{black!42}{[+0.0092, +0.0167]}}} & \makecell[tc]{$\mathbf{-0.2155}$\\[-1pt]{\tiny\textcolor{black!42}{[-0.2824, -0.1490]}}} & \makecell[tc]{$+0.0040$\\[-1pt]{\tiny\textcolor{black!42}{[-0.0362, +0.0407]}}} & \makecell[tc]{$\mathbf{-0.0984}$\\[-1pt]{\tiny\textcolor{black!42}{[-0.1466, -0.0475]}}} \\
MRI-CORE & \makecell[tc]{$\mathbf{-0.0027}$\\[-1pt]{\tiny\textcolor{black!42}{[-0.0042, -0.0011]}}} & \makecell[tc]{$\mathbf{-0.0579}$\\[-1pt]{\tiny\textcolor{black!42}{[-0.0658, -0.0508]}}} & \makecell[tc]{$\mathbf{+0.0141}$\\[-1pt]{\tiny\textcolor{black!42}{[+0.0093, +0.0185]}}} & \makecell[tc]{$0.0000$\\[-1pt]{\tiny\textcolor{black!42}{[+0.0000, +0.0000]}}} & \makecell[tc]{$+0.0024$\\[-1pt]{\tiny\textcolor{black!42}{[+0.0000, +0.0061]}}} & \makecell[tc]{$\mathbf{-0.2212}$\\[-1pt]{\tiny\textcolor{black!42}{[-0.2894, -0.1509]}}} \\
Curia-B & \makecell[tc]{$\mathbf{-0.0028}$\\[-1pt]{\tiny\textcolor{black!42}{[-0.0035, -0.0021]}}} & \makecell[tc]{$\mathbf{-0.0367}$\\[-1pt]{\tiny\textcolor{black!42}{[-0.0408, -0.0328]}}} & \makecell[tc]{$\mathbf{+0.0038}$\\[-1pt]{\tiny\textcolor{black!42}{[+0.0008, +0.0066]}}} & \makecell[tc]{$\mathbf{-0.2469}$\\[-1pt]{\tiny\textcolor{black!42}{[-0.3392, -0.1628]}}} & \makecell[tc]{$+0.0033$\\[-1pt]{\tiny\textcolor{black!42}{[-0.0632, +0.0482]}}} & \makecell[tc]{$\mathbf{-0.0778}$\\[-1pt]{\tiny\textcolor{black!42}{[-0.1221, -0.0320]}}} \\
Curia-2-B & \makecell[tc]{$\mathbf{-0.0030}$\\[-1pt]{\tiny\textcolor{black!42}{[-0.0040, -0.0021]}}} & \makecell[tc]{$\mathbf{-0.0329}$\\[-1pt]{\tiny\textcolor{black!42}{[-0.0363, -0.0298]}}} & \makecell[tc]{$\mathbf{+0.0048}$\\[-1pt]{\tiny\textcolor{black!42}{[+0.0023, +0.0073]}}} & \makecell[tc]{$\mathbf{-0.2711}$\\[-1pt]{\tiny\textcolor{black!42}{[-0.3598, -0.1913]}}} & \makecell[tc]{$\mathbf{-0.0654}$\\[-1pt]{\tiny\textcolor{black!42}{[-0.1266, -0.0134]}}} & \makecell[tc]{$\mathbf{-0.0811}$\\[-1pt]{\tiny\textcolor{black!42}{[-0.1360, -0.0262]}}} \\
\midrule
\textit{Mean} & \makecell[tc]{$\mathbf{-0.0022}$\\[-1pt]{\tiny\textcolor{black!42}{[-0.0028, -0.0016]}}} & \makecell[tc]{$\mathbf{-0.0315}$\\[-1pt]{\tiny\textcolor{black!42}{[-0.0348, -0.0284]}}} & \makecell[tc]{$\mathbf{+0.0064}$\\[-1pt]{\tiny\textcolor{black!42}{[+0.0034, +0.0090]}}} & \makecell[tc]{$\mathbf{-0.2173}$\\[-1pt]{\tiny\textcolor{black!42}{[-0.2865, -0.1526]}}} & \makecell[tc]{$-0.0133$\\[-1pt]{\tiny\textcolor{black!42}{[-0.0558, +0.0149]}}} & \makecell[tc]{$\mathbf{-0.0842}$\\[-1pt]{\tiny\textcolor{black!42}{[-0.1235, -0.0438]}}} \\
\bottomrule
\end{tabular}
\end{table}
}

\FloatBarrier
\subsubsection{Probing with higher-capacity decoders}
\label{sec:decoder_capacity}
We repeated the frozen-feature segmentation evaluation with a higher-capacity nonlinear decoder (MSConv-50) trained on the same patch tokens. This sensitivity analysis differs from the primary linear probe in decoder capacity and training duration; it therefore assesses the dependence of the observed model ordering on the chosen decoder rather than representation quality in isolation.

\paragraph{Post-contrast MSConv-50 probes.}
Table~\ref{tab:decoder} reports the MSConv-50 decoder on the three primary segmentation tasks (tumor, left/right breast and FGT) with the same post-contrast~1 inputs as the linear probe.

{\def\junoforcedplacement{!htbp}\begin{table}[t]
\centering
\caption{\textbf{Segmentation with the MSConv-50 decoder.} Dice on frozen features, mean over three seeds with the 95\% patient-level bootstrap interval in brackets; $\Delta$: change from the linear decoder. Best per column in bold; largest $\Delta$ per task in italics.}
\label{tab:decoder}
\setlength{\tabcolsep}{4pt}
\begin{tabular}{lcccccc}
\toprule
& \multicolumn{2}{c}{\textbf{Tumor}} & \multicolumn{2}{c}{\textbf{Breast (L/R)}} & \multicolumn{2}{c}{\textbf{FGT}} \\
\cmidrule(lr){2-3} \cmidrule(lr){4-5} \cmidrule(lr){6-7}
\textbf{Model} & \textbf{Dice} & $\boldsymbol{\Delta}$ & \textbf{Dice} & $\boldsymbol{\Delta}$ & \textbf{Dice} & $\boldsymbol{\Delta}$ \\
\midrule
Juno-2D-S   & $0.6658$\,{\tiny\textcolor{black!42}{[.640, .691]}} & $+0.0533$ & $0.9461$\,{\tiny\textcolor{black!42}{[.940, .950]}} & $+0.0259$ & $\mathbf{0.5989}$\,{\tiny\textcolor{black!42}{[.478, .705]}} & $+0.0561$ \\
Juno-2D-B   & $0.6829$\,{\tiny\textcolor{black!42}{[.658, .708]}} & $+0.0466$ & $0.9516$\,{\tiny\textcolor{black!42}{[.946, .955]}} & $+0.0237$ & $0.5935$\,{\tiny\textcolor{black!42}{[.476, .697]}} & $+0.0452$ \\
Juno-2.5D-S   & $0.6752$\,{\tiny\textcolor{black!42}{[.649, .702]}} & $+0.0552$ & $0.9438$\,{\tiny\textcolor{black!42}{[.937, .948]}} & $+0.0305$ & $0.5920$\,{\tiny\textcolor{black!42}{[.471, .698]}} & $+0.0532$ \\
Juno-2.5D-B   & $0.6907$\,{\tiny\textcolor{black!42}{[.666, .716]}} & $+0.0509$ & $0.9509$\,{\tiny\textcolor{black!42}{[.945, .955]}} & $+0.0271$ & $0.5954$\,{\tiny\textcolor{black!42}{[.476, .699]}} & $+0.0536$ \\
Juno-3D-S   & $0.6930$\,{\tiny\textcolor{black!42}{[.668, .719]}} & $+0.0406$ & $0.9482$\,{\tiny\textcolor{black!42}{[.942, .953]}} & $+0.0177$ & $0.5891$\,{\tiny\textcolor{black!42}{[.465, .698]}} & $+0.0256$ \\
Juno-3D-B   & $\mathbf{0.7166}$\,{\tiny\textcolor{black!42}{[.695, .739]}} & $+0.0328$ & $\mathbf{0.9550}$\,{\tiny\textcolor{black!42}{[.951, .958]}} & $+0.0164$ & $0.5950$\,{\tiny\textcolor{black!42}{[.474, .702]}} & $+0.0254$ \\
\midrule
DINOv2-S   & $0.6526$\,{\tiny\textcolor{black!42}{[.627, .679]}} & $+0.0288$ & $0.9099$\,{\tiny\textcolor{black!42}{[.904, .915]}} & $\textit{+0.0519}$ & $0.5468$\,{\tiny\textcolor{black!42}{[.429, .654]}} & $+0.0268$ \\
DINOv2-B   & $0.6653$\,{\tiny\textcolor{black!42}{[.641, .690]}} & $+0.0276$ & $0.9194$\,{\tiny\textcolor{black!42}{[.913, .925]}} & $+0.0442$ & $0.5442$\,{\tiny\textcolor{black!42}{[.423, .652]}} & $+0.0101$ \\
MRI-CORE   & $0.6296$\,{\tiny\textcolor{black!42}{[.601, .658]}} & $\textit{+0.0809}$ & $0.9273$\,{\tiny\textcolor{black!42}{[.920, .933]}} & $+0.0491$ & $0.5725$\,{\tiny\textcolor{black!42}{[.452, .678]}} & $\textit{+0.1666}$ \\
Curia-B   & $0.6928$\,{\tiny\textcolor{black!42}{[.666, .718]}} & $+0.0365$ & $0.9501$\,{\tiny\textcolor{black!42}{[.946, .954]}} & $+0.0220$ & $0.5967$\,{\tiny\textcolor{black!42}{[.476, .701]}} & $+0.0494$ \\
Curia-2-B   & $0.6944$\,{\tiny\textcolor{black!42}{[.668, .721]}} & $+0.0388$ & $0.9511$\,{\tiny\textcolor{black!42}{[.947, .954]}} & $+0.0222$ & $0.5769$\,{\tiny\textcolor{black!42}{[.454, .684]}} & $+0.0323$ \\
\bottomrule
\end{tabular}
\end{table}
}

Juno-3D-B retains the highest mean tumor and breast Dice with MSConv-50. On FGT, the Juno variants and Curia converge to within $0.010$ Dice (from $0.5891$ for Juno-3D-S to $0.5989$ for Juno-2D-S, with $0.5950$ for Juno-3D-B and $0.5967$ for Curia), well inside bootstrap intervals spanning roughly $0.23$ Dice on the 15-volume test split. MRI-CORE also improves substantially, particularly on FGT.

\paragraph{NKI-Screening sequence-type segmentation with the MSConv-50 decoder.}
\label{sec:appendix_nki_seg_msconv}
Table~\ref{tab:nki_seg_heap_per_seq_msconv} repeats the NKI-Screening sequence-type segmentation comparison above with the MSConv-50 decoder in place of the linear one, on the identical embeddings, runs and test patients. The MSConv decoder raises Dice for most encoders and sequences. The ordering among our Base models is unchanged.

{\def\junoforcedplacement{!htbp}\begin{table}[htbp]
\centering
\caption{\textbf{NKI-Screening tumor segmentation with the MSConv-50 decoder.} Dice per input sequence, mean over three seeds with the 95\% patient-level bootstrap interval in brackets. One decoder per sequence. Numbers under each sequence: training/validation/test patients. Best per column in bold.}
\label{tab:nki_seg_heap_per_seq_msconv}
\setlength{\tabcolsep}{3pt}

\normalsize
\begin{tabular}{lccc}
\toprule
\textbf{Model} & \textbf{Pre} & \textbf{Post1} & \textbf{Sub} \\
 & {\scriptsize 84/18/18} & {\scriptsize 86/18/18} & {\scriptsize 86/18/18} \\
\midrule
Juno-2D-S & $0.117$\,{\tiny\textcolor{black!42}{[.054, .189]}} & $0.402$\,{\tiny\textcolor{black!42}{[.282, .523]}} & $0.443$\,{\tiny\textcolor{black!42}{[.324, .550]}} \\
Juno-2D-B & $0.108$\,{\tiny\textcolor{black!42}{[.043, .183]}} & $0.403$\,{\tiny\textcolor{black!42}{[.296, .509]}} & $0.423$\,{\tiny\textcolor{black!42}{[.307, .535]}} \\
Juno-2.5D-S & $0.165$\,{\tiny\textcolor{black!42}{[.078, .261]}} & $0.448$\,{\tiny\textcolor{black!42}{[.342, .550]}} & $0.452$\,{\tiny\textcolor{black!42}{[.336, .564]}} \\
Juno-2.5D-B & $0.146$\,{\tiny\textcolor{black!42}{[.070, .231]}} & $0.441$\,{\tiny\textcolor{black!42}{[.319, .557]}} & $0.433$\,{\tiny\textcolor{black!42}{[.317, .545]}} \\
Juno-3D-S & $0.127$\,{\tiny\textcolor{black!42}{[.062, .200]}} & $0.455$\,{\tiny\textcolor{black!42}{[.356, .550]}} & $0.479$\,{\tiny\textcolor{black!42}{[.359, .588]}} \\
Juno-3D-B & $\mathbf{0.178}$\,{\tiny\textcolor{black!42}{[.103, .258]}} & $\mathbf{0.520}$\,{\tiny\textcolor{black!42}{[.411, .618]}} & $\mathbf{0.495}$\,{\tiny\textcolor{black!42}{[.380, .603]}} \\
\midrule
DINOv2-S & $0.101$\,{\tiny\textcolor{black!42}{[.053, .155]}} & $0.325$\,{\tiny\textcolor{black!42}{[.229, .426]}} & $0.295$\,{\tiny\textcolor{black!42}{[.202, .395]}} \\
DINOv2-B & $0.072$\,{\tiny\textcolor{black!42}{[.030, .126]}} & $0.289$\,{\tiny\textcolor{black!42}{[.192, .392]}} & $0.312$\,{\tiny\textcolor{black!42}{[.213, .420]}} \\
MRI-CORE & $0.074$\,{\tiny\textcolor{black!42}{[.027, .131]}} & $0.365$\,{\tiny\textcolor{black!42}{[.250, .491]}} & $0.404$\,{\tiny\textcolor{black!42}{[.280, .520]}} \\
Curia-B & $0.081$\,{\tiny\textcolor{black!42}{[.044, .122]}} & $0.363$\,{\tiny\textcolor{black!42}{[.252, .482]}} & $0.384$\,{\tiny\textcolor{black!42}{[.273, .495]}} \\
Curia-2-B & $0.115$\,{\tiny\textcolor{black!42}{[.057, .181]}} & $0.415$\,{\tiny\textcolor{black!42}{[.308, .522]}} & $0.399$\,{\tiny\textcolor{black!42}{[.277, .522]}} \\
\bottomrule
\end{tabular}
\end{table}
}

\FloatBarrier
\subsubsection{Whole-volume error patterns and field of view}
\label{sec:appendix_whole_volume_errors}

At the $12$-slice input depth, the two models show different error patterns. nnU-Net has higher tumor recall ($0.81$ versus $0.76$) and fewer entirely missed lesions ($23$ versus $47$ of $1{,}506$). Juno has higher precision ($0.81$ versus $0.78$) and fewer cases with a predicted region at least $10$\,cm from the reference lesion ($52$ versus $354$).

Performance also varies by contributing cohort. On Duke, Juno reaches $0.694$ Dice versus $0.650$ for nnU-Net (Table~\ref{tab:nnunet_comparison}); on the other, predominantly single-breast cohorts, nnU-Net leads by $0.03$--$0.04$. Duke acquisitions have a wide bilateral field of view, and nnU-Net produces a distant false positive in $79\%$ of Duke cases. At $1.5$\,mm spacing, the median Duke volume is $233$ voxels wide in-plane, so nnU-Net's $128$-voxel training window covers about half of it, whereas Juno's $224$-voxel window covers nearly all of it. In the other cohorts, the median in-plane extent is $120$--$133$ voxels. The same pattern appears within ISPY2. On the $77$ ISPY2 scans with a bilateral field of view wider than Juno's window, Juno reaches $0.793$ Dice versus $0.711$ for nnU-Net, whereas nnU-Net leads on the $903$ single-breast ISPY2 scans ($0.806$ versus $0.764$). These are exploratory subsets, and acquisition site and scanner may also differ between them.

\FloatBarrier
\subsection{Classification}
\label{sec:appendix_cls}

These extended classification analyses report the primary tasks, the secondary Group~C targets, and the supplementary BreastDivider lesion tasks. Summaries of primary Group~A and~B performance use the eleven task--dataset combinations in Table~\ref{tab:cls_abmil_linear}. All analyses use the Attn+Linear protocol unless a different decoder is stated.

\FloatBarrier
\subsubsection{Secondary molecular and histopathological targets}
\label{sec:appendix_cls_group_c}
Table~\ref{tab:cls_group_c} gives the complete Attn+Linear results for the secondary Group~C targets.

{\def\junoforcedplacement{!htbp}\begin{table}[!htbp]
\centering
\caption{\textbf{Classification with the Attn+Linear decoder, Group C.} AUROC as mean over three seeds with the 95\% patient-level bootstrap interval in brackets. Bold: best per column when its interval excludes 0.50.}
\label{tab:cls_group_c}
\normalsize
\setlength{\tabcolsep}{3pt}
\renewcommand{\arraystretch}{1.0}
\begin{tabular}{lccccccc}
\toprule
\textbf{Model} & \makecell{\textbf{HER2}\\\textbf{status}\\[1pt]{\tiny MAMA-MIA}} & \makecell{\textbf{HER2}\\\textbf{status}\\[1pt]{\tiny Duke}} & \makecell{\textbf{HR}\\\textbf{status}\\[1pt]{\tiny MAMA-MIA}} & \makecell{\textbf{HR}\\\textbf{status}\\[1pt]{\tiny Duke}} & \makecell{\textbf{Triple-negative}\\\textbf{status}\\[1pt]{\tiny MAMA-MIA}} & \makecell{\textbf{Triple-negative}\\\textbf{status}\\[1pt]{\tiny Duke}} & \makecell{\textbf{Nottingham}\\\textbf{grade}\\[1pt]{\tiny Duke}} \\
\cmidrule(l){1-8}
Juno-2D-S & $0.48$\,{\tiny\textcolor{black!42}{[.42, .55]}} & $0.53$\,{\tiny\textcolor{black!42}{[.42, .62]}} & $0.51$\,{\tiny\textcolor{black!42}{[.45, .57]}} & $0.58$\,{\tiny\textcolor{black!42}{[.48, .67]}} & $0.48$\,{\tiny\textcolor{black!42}{[.41, .55]}} & $0.53$\,{\tiny\textcolor{black!42}{[.40, .66]}} & $0.47$\,{\tiny\textcolor{black!42}{[.34, .60]}} \\
Juno-2D-B & $0.51$\,{\tiny\textcolor{black!42}{[.44, .58]}} & $0.57$\,{\tiny\textcolor{black!42}{[.48, .67]}} & $0.51$\,{\tiny\textcolor{black!42}{[.45, .58]}} & $0.57$\,{\tiny\textcolor{black!42}{[.46, .66]}} & $0.51$\,{\tiny\textcolor{black!42}{[.45, .58]}} & $0.53$\,{\tiny\textcolor{black!42}{[.44, .63]}} & $0.50$\,{\tiny\textcolor{black!42}{[.37, .63]}} \\
Juno-2.5D-S & $0.56$\,{\tiny\textcolor{black!42}{[.48, .64]}} & $0.62$\,{\tiny\textcolor{black!42}{[.49, .75]}} & $0.54$\,{\tiny\textcolor{black!42}{[.47, .60]}} & $0.59$\,{\tiny\textcolor{black!42}{[.497, .67]}} & $0.47$\,{\tiny\textcolor{black!42}{[.41, .54]}} & $0.47$\,{\tiny\textcolor{black!42}{[.34, .58]}} & $0.50$\,{\tiny\textcolor{black!42}{[.37, .62]}} \\
Juno-2.5D-B & $0.50$\,{\tiny\textcolor{black!42}{[.42, .56]}} & $0.56$\,{\tiny\textcolor{black!42}{[.45, .67]}} & $0.49$\,{\tiny\textcolor{black!42}{[.42, .56]}} & $0.53$\,{\tiny\textcolor{black!42}{[.43, .62]}} & $0.55$\,{\tiny\textcolor{black!42}{[.48, .61]}} & $0.55$\,{\tiny\textcolor{black!42}{[.43, .67]}} & $0.57$\,{\tiny\textcolor{black!42}{[.43, .71]}} \\
Juno-3D-S & $0.54$\,{\tiny\textcolor{black!42}{[.46, .61]}} & $0.54$\,{\tiny\textcolor{black!42}{[.43, .66]}} & $0.49$\,{\tiny\textcolor{black!42}{[.42, .55]}} & $0.55$\,{\tiny\textcolor{black!42}{[.45, .65]}} & $0.48$\,{\tiny\textcolor{black!42}{[.41, .54]}} & $0.53$\,{\tiny\textcolor{black!42}{[.41, .66]}} & $0.60$\,{\tiny\textcolor{black!42}{[.46, .72]}} \\
Juno-3D-B & $0.47$\,{\tiny\textcolor{black!42}{[.40, .55]}} & $0.53$\,{\tiny\textcolor{black!42}{[.43, .62]}} & $0.54$\,{\tiny\textcolor{black!42}{[.47, .60]}} & $0.54$\,{\tiny\textcolor{black!42}{[.44, .64]}} & $0.50$\,{\tiny\textcolor{black!42}{[.43, .58]}} & $0.51$\,{\tiny\textcolor{black!42}{[.37, .64]}} & $0.56$\,{\tiny\textcolor{black!42}{[.42, .70]}} \\
\addlinespace[1pt]
DINOv2-S & $0.50$\,{\tiny\textcolor{black!42}{[.44, .57]}} & $0.51$\,{\tiny\textcolor{black!42}{[.41, .62]}} & $0.51$\,{\tiny\textcolor{black!42}{[.44, .57]}} & $0.54$\,{\tiny\textcolor{black!42}{[.45, .64]}} & $0.53$\,{\tiny\textcolor{black!42}{[.46, .59]}} & $\mathbf{0.61}$\,{\tiny\textcolor{black!42}{[.51, .71]}} & $0.49$\,{\tiny\textcolor{black!42}{[.38, .61]}} \\
DINOv2-B & $\mathbf{0.58}$\,{\tiny\textcolor{black!42}{[.51, .64]}} & $0.57$\,{\tiny\textcolor{black!42}{[.45, .68]}} & $0.50$\,{\tiny\textcolor{black!42}{[.44, .56]}} & $0.56$\,{\tiny\textcolor{black!42}{[.47, .65]}} & $0.51$\,{\tiny\textcolor{black!42}{[.45, .58]}} & $0.53$\,{\tiny\textcolor{black!42}{[.43, .62]}} & $0.52$\,{\tiny\textcolor{black!42}{[.41, .64]}} \\
Curia-B & $0.50$\,{\tiny\textcolor{black!42}{[.43, .57]}} & $0.49$\,{\tiny\textcolor{black!42}{[.38, .62]}} & $0.53$\,{\tiny\textcolor{black!42}{[.46, .61]}} & $0.53$\,{\tiny\textcolor{black!42}{[.43, .63]}} & $0.55$\,{\tiny\textcolor{black!42}{[.48, .62]}} & $0.48$\,{\tiny\textcolor{black!42}{[.39, .58]}} & $0.48$\,{\tiny\textcolor{black!42}{[.34, .62]}} \\
Curia-2-B & $0.52$\,{\tiny\textcolor{black!42}{[.45, .59]}} & $0.57$\,{\tiny\textcolor{black!42}{[.45, .68]}} & $0.54$\,{\tiny\textcolor{black!42}{[.47, .60]}} & $0.55$\,{\tiny\textcolor{black!42}{[.49, .61]}} & $0.51$\,{\tiny\textcolor{black!42}{[.44, .58]}} & $0.58$\,{\tiny\textcolor{black!42}{[.49, .67]}} & $0.51$\,{\tiny\textcolor{black!42}{[.37, .65]}} \\
Pillar-0 & $0.54$\,{\tiny\textcolor{black!42}{[.45, .62]}} & $0.59$\,{\tiny\textcolor{black!42}{[.47, .70]}} & $0.54$\,{\tiny\textcolor{black!42}{[.47, .61]}} & $0.45$\,{\tiny\textcolor{black!42}{[.33, .57]}} & $0.54$\,{\tiny\textcolor{black!42}{[.46, .62]}} & $0.51$\,{\tiny\textcolor{black!42}{[.39, .62]}} & $0.59$\,{\tiny\textcolor{black!42}{[.43, .73]}} \\
\bottomrule
\end{tabular}
\end{table}

}

\FloatBarrier
\subsubsection{Paired model comparisons}
\label{sec:appendix_cls_paired}
Table~\ref{tab:cls_paired_differences} gives paired AUROC differences against Juno-3D-B for the primary Group~A and~B tasks and the supplementary BreastDivider lesion tasks, using the shared test patients for each comparison.

{\def\junoforcedplacement{!htbp}\begin{table}[!htbp]
\centering
\caption{\textbf{Paired AUROC differences against Juno-3D-B, Attn+Linear decoder.} Model minus Juno-3D-B, so a negative value favors Juno-3D-B; primary tasks from Table~\ref{tab:cls_abmil_linear} and supplementary BreastDivider lesion tasks from Table~\ref{tab:cls_bd_lesion_baseline}. The point estimate is the difference in three-seed mean AUROC; below it is the 95\% paired percentile bootstrap interval, which applies the same 2{,}000 class-stratified patient-level resamples to every seed of both models. Bold: largest difference per column when its interval excludes 0.}
\label{tab:cls_paired_differences}
\normalsize
\setlength{\tabcolsep}{2pt}
\renewcommand{\arraystretch}{1.0}
\begin{subtable}{\linewidth}
\centering
\caption{Global anatomy and acquisition attributes.}
\begin{tabular}{lccccccccc}
\toprule
\textbf{Model} & \makecell{\textbf{Breast}\\\textbf{density}\\[1pt]{\tiny Duke}} & \makecell{\textbf{Breast}\\\textbf{density}\\[1pt]{\tiny NKI-Screening}} & \makecell{\textbf{BPE}\\[1pt]{\tiny NKI-Screening}} & \makecell{\textbf{BMI}\\\textbf{group}\\[1pt]{\tiny MAMA-MIA}} & \makecell{\textbf{Breast}\\\textbf{implant}\\[1pt]{\tiny MAMA-MIA}} & & & & \\
\cmidrule(l){1-10}
Juno-2D-B & \makecell[tc]{$+0.02$\\[-1pt]{\tiny\textcolor{black!42}{[-0.08, +0.13]}}} & \makecell[tc]{$+0.03$\\[-1pt]{\tiny\textcolor{black!42}{[-0.02, +0.08]}}} & \makecell[tc]{$0.00$\\[-1pt]{\tiny\textcolor{black!42}{[-0.10, +0.09]}}} & \makecell[tc]{$+0.01$\\[-1pt]{\tiny\textcolor{black!42}{[-0.02, +0.04]}}} & \makecell[tc]{$+0.01$\\[-1pt]{\tiny\textcolor{black!42}{[0.00, +0.04]}}} & & & & \\
Juno-2.5D-B & \makecell[tc]{$+0.01$\\[-1pt]{\tiny\textcolor{black!42}{[-0.04, +0.07]}}} & \makecell[tc]{$+0.01$\\[-1pt]{\tiny\textcolor{black!42}{[-0.03, +0.05]}}} & \makecell[tc]{$-0.04$\\[-1pt]{\tiny\textcolor{black!42}{[-0.12, +0.03]}}} & \makecell[tc]{$0.00$\\[-1pt]{\tiny\textcolor{black!42}{[-0.03, +0.02]}}} & \makecell[tc]{$+0.05$\\[-1pt]{\tiny\textcolor{black!42}{[0.00, +0.13]}}} & & & & \\
\addlinespace[1pt]
DINOv2-B & \makecell[tc]{$-0.15$\\[-1pt]{\tiny\textcolor{black!42}{[-0.29, -0.01]}}} & \makecell[tc]{$+0.02$\\[-1pt]{\tiny\textcolor{black!42}{[-0.03, +0.07]}}} & \makecell[tc]{$-0.09$\\[-1pt]{\tiny\textcolor{black!42}{[-0.25, +0.05]}}} & \makecell[tc]{$-0.01$\\[-1pt]{\tiny\textcolor{black!42}{[-0.05, +0.03]}}} & \makecell[tc]{$+0.03$\\[-1pt]{\tiny\textcolor{black!42}{[-0.04, +0.12]}}} & & & & \\
Curia-B & \makecell[tc]{$-0.06$\\[-1pt]{\tiny\textcolor{black!42}{[-0.14, +0.02]}}} & \makecell[tc]{$+0.04$\\[-1pt]{\tiny\textcolor{black!42}{[-0.003, +0.09]}}} & \makecell[tc]{$-0.01$\\[-1pt]{\tiny\textcolor{black!42}{[-0.10, +0.07]}}} & \makecell[tc]{$\mathbf{+0.03}$\\[-1pt]{\tiny\textcolor{black!42}{[+0.005, +0.05]}}} & \makecell[tc]{$+0.05$\\[-1pt]{\tiny\textcolor{black!42}{[0.00, +0.13]}}} & & & & \\
Curia-2-B & \makecell[tc]{$-0.05$\\[-1pt]{\tiny\textcolor{black!42}{[-0.20, +0.11]}}} & \makecell[tc]{$-0.02$\\[-1pt]{\tiny\textcolor{black!42}{[-0.08, +0.04]}}} & \makecell[tc]{$-0.12$\\[-1pt]{\tiny\textcolor{black!42}{[-0.27, +0.04]}}} & \makecell[tc]{$+0.02$\\[-1pt]{\tiny\textcolor{black!42}{[-0.01, +0.05]}}} & \makecell[tc]{$+0.01$\\[-1pt]{\tiny\textcolor{black!42}{[-0.06, +0.11]}}} & & & & \\
Pillar-0 & \makecell[tc]{$-0.02$\\[-1pt]{\tiny\textcolor{black!42}{[-0.18, +0.13]}}} & \makecell[tc]{$-0.02$\\[-1pt]{\tiny\textcolor{black!42}{[-0.09, +0.04]}}} & \makecell[tc]{$-0.12$\\[-1pt]{\tiny\textcolor{black!42}{[-0.24, +0.01]}}} & \makecell[tc]{$-0.01$\\[-1pt]{\tiny\textcolor{black!42}{[-0.06, +0.04]}}} & \makecell[tc]{$-0.18$\\[-1pt]{\tiny\textcolor{black!42}{[-0.54, +0.05]}}} & & & & \\
\bottomrule
\end{tabular}
\end{subtable}

\vspace{6pt}

\begin{subtable}{\linewidth}
\centering
\caption{Lesion detection and characterization tasks.}
\begin{tabular}{lccccccccc}
\toprule
\textbf{Model} & \makecell{\textbf{Laterality}\\[1pt]{\tiny Duke}} & \makecell{\textbf{Laterality}\\[1pt]{\tiny BreastDivider}} & \makecell{\textbf{Lesion}\\\textbf{presence}\\[1pt]{\tiny BreastDivider}} & \makecell{\textbf{Lesion}\\\textbf{presence}\\[1pt]{\tiny NKI-Screening}} & \makecell{\textbf{Cancer}\\\textbf{detection}\\[1pt]{\tiny BreastDivider}} & \makecell{\textbf{Cancer}\\\textbf{detection}\\[1pt]{\tiny NKI-Screening}} & \makecell{\textbf{Lesion}\\\textbf{malignancy}\\[1pt]{\tiny BreastDivider}} & \makecell{\textbf{Lesion}\\\textbf{malignancy}\\[1pt]{\tiny NKI-Screening}} & \makecell{\textbf{Clinical}\\\textbf{T stage}\\[1pt]{\tiny Duke}} \\
\cmidrule(l){1-10}
Juno-2D-B & \makecell[tc]{$+0.11$\\[-1pt]{\tiny\textcolor{black!42}{[-0.02, +0.24]}}} & \makecell[tc]{$+0.06$\\[-1pt]{\tiny\textcolor{black!42}{[-0.02, +0.14]}}} & \makecell[tc]{$-0.03$\\[-1pt]{\tiny\textcolor{black!42}{[-0.08, +0.02]}}} & \makecell[tc]{$+0.03$\\[-1pt]{\tiny\textcolor{black!42}{[-0.05, +0.12]}}} & \makecell[tc]{$-0.04$\\[-1pt]{\tiny\textcolor{black!42}{[-0.11, +0.04]}}} & \makecell[tc]{$+0.04$\\[-1pt]{\tiny\textcolor{black!42}{[-0.09, +0.17]}}} & \makecell[tc]{$-0.14$\\[-1pt]{\tiny\textcolor{black!42}{[-0.25, -0.03]}}} & \makecell[tc]{$+0.06$\\[-1pt]{\tiny\textcolor{black!42}{[-0.07, +0.18]}}} & \makecell[tc]{$-0.06$\\[-1pt]{\tiny\textcolor{black!42}{[-0.13, +0.01]}}} \\
Juno-2.5D-B & \makecell[tc]{$+0.13$\\[-1pt]{\tiny\textcolor{black!42}{[+0.03, +0.23]}}} & \makecell[tc]{$+0.02$\\[-1pt]{\tiny\textcolor{black!42}{[-0.09, +0.11]}}} & \makecell[tc]{$-0.03$\\[-1pt]{\tiny\textcolor{black!42}{[-0.08, +0.02]}}} & \makecell[tc]{$\mathbf{+0.11}$\\[-1pt]{\tiny\textcolor{black!42}{[+0.04, +0.18]}}} & \makecell[tc]{$-0.02$\\[-1pt]{\tiny\textcolor{black!42}{[-0.07, +0.03]}}} & \makecell[tc]{$+0.07$\\[-1pt]{\tiny\textcolor{black!42}{[-0.05, +0.18]}}} & \makecell[tc]{$-0.01$\\[-1pt]{\tiny\textcolor{black!42}{[-0.09, +0.07]}}} & \makecell[tc]{$+0.04$\\[-1pt]{\tiny\textcolor{black!42}{[-0.05, +0.13]}}} & \makecell[tc]{$-0.04$\\[-1pt]{\tiny\textcolor{black!42}{[-0.10, +0.004]}}} \\
\addlinespace[1pt]
DINOv2-B & \makecell[tc]{$+0.04$\\[-1pt]{\tiny\textcolor{black!42}{[-0.08, +0.15]}}} & \makecell[tc]{$+0.02$\\[-1pt]{\tiny\textcolor{black!42}{[-0.11, +0.14]}}} & \makecell[tc]{$-0.02$\\[-1pt]{\tiny\textcolor{black!42}{[-0.08, +0.04]}}} & \makecell[tc]{$+0.09$\\[-1pt]{\tiny\textcolor{black!42}{[+0.01, +0.17]}}} & \makecell[tc]{$-0.08$\\[-1pt]{\tiny\textcolor{black!42}{[-0.15, -0.02]}}} & \makecell[tc]{$0.00$\\[-1pt]{\tiny\textcolor{black!42}{[-0.12, +0.12]}}} & \makecell[tc]{$+0.06$\\[-1pt]{\tiny\textcolor{black!42}{[-0.03, +0.17]}}} & \makecell[tc]{$+0.05$\\[-1pt]{\tiny\textcolor{black!42}{[-0.06, +0.15]}}} & \makecell[tc]{$-0.06$\\[-1pt]{\tiny\textcolor{black!42}{[-0.12, +0.01]}}} \\
Curia-B & \makecell[tc]{$+0.09$\\[-1pt]{\tiny\textcolor{black!42}{[-0.01, +0.19]}}} & \makecell[tc]{$-0.03$\\[-1pt]{\tiny\textcolor{black!42}{[-0.17, +0.12]}}} & \makecell[tc]{$-0.02$\\[-1pt]{\tiny\textcolor{black!42}{[-0.08, +0.04]}}} & \makecell[tc]{$+0.03$\\[-1pt]{\tiny\textcolor{black!42}{[-0.04, +0.09]}}} & \makecell[tc]{$-0.03$\\[-1pt]{\tiny\textcolor{black!42}{[-0.09, +0.03]}}} & \makecell[tc]{$+0.12$\\[-1pt]{\tiny\textcolor{black!42}{[-0.01, +0.26]}}} & \makecell[tc]{$0.00$\\[-1pt]{\tiny\textcolor{black!42}{[-0.07, +0.08]}}} & \makecell[tc]{$+0.08$\\[-1pt]{\tiny\textcolor{black!42}{[-0.02, +0.17]}}} & \makecell[tc]{$-0.07$\\[-1pt]{\tiny\textcolor{black!42}{[-0.14, -0.0003]}}} \\
Curia-2-B & \makecell[tc]{$+0.14$\\[-1pt]{\tiny\textcolor{black!42}{[+0.04, +0.24]}}} & \makecell[tc]{$+0.03$\\[-1pt]{\tiny\textcolor{black!42}{[-0.10, +0.16]}}} & \makecell[tc]{$-0.04$\\[-1pt]{\tiny\textcolor{black!42}{[-0.10, +0.02]}}} & \makecell[tc]{$+0.01$\\[-1pt]{\tiny\textcolor{black!42}{[-0.08, +0.10]}}} & \makecell[tc]{$-0.02$\\[-1pt]{\tiny\textcolor{black!42}{[-0.09, +0.04]}}} & \makecell[tc]{$+0.11$\\[-1pt]{\tiny\textcolor{black!42}{[-0.03, +0.24]}}} & \makecell[tc]{$-0.04$\\[-1pt]{\tiny\textcolor{black!42}{[-0.13, +0.06]}}} & \makecell[tc]{$-0.03$\\[-1pt]{\tiny\textcolor{black!42}{[-0.15, +0.09]}}} & \makecell[tc]{$-0.01$\\[-1pt]{\tiny\textcolor{black!42}{[-0.07, +0.05]}}} \\
Pillar-0 & \makecell[tc]{$\mathbf{+0.44}$\\[-1pt]{\tiny\textcolor{black!42}{[+0.32, +0.55]}}} & \makecell[tc]{$\mathbf{+0.24}$\\[-1pt]{\tiny\textcolor{black!42}{[+0.06, +0.39]}}} & \makecell[tc]{$-0.02$\\[-1pt]{\tiny\textcolor{black!42}{[-0.09, +0.06]}}} & \makecell[tc]{$+0.05$\\[-1pt]{\tiny\textcolor{black!42}{[-0.04, +0.13]}}} & \makecell[tc]{$-0.01$\\[-1pt]{\tiny\textcolor{black!42}{[-0.09, +0.06]}}} & \makecell[tc]{$\mathbf{+0.18}$\\[-1pt]{\tiny\textcolor{black!42}{[+0.03, +0.36]}}} & \makecell[tc]{$-0.01$\\[-1pt]{\tiny\textcolor{black!42}{[-0.15, +0.14]}}} & \makecell[tc]{$\mathbf{+0.24}$\\[-1pt]{\tiny\textcolor{black!42}{[+0.08, +0.39]}}} & \makecell[tc]{$+0.08$\\[-1pt]{\tiny\textcolor{black!42}{[-0.001, +0.16]}}} \\
\bottomrule
\end{tabular}
\end{subtable}
\end{table}

}

\FloatBarrier
\subsubsection{Between-model and decoder-seed variation}
\label{sec:appendix_cls_variation}
\begin{figure}[!htbp]
    \centering
    \includegraphics[width=\linewidth]{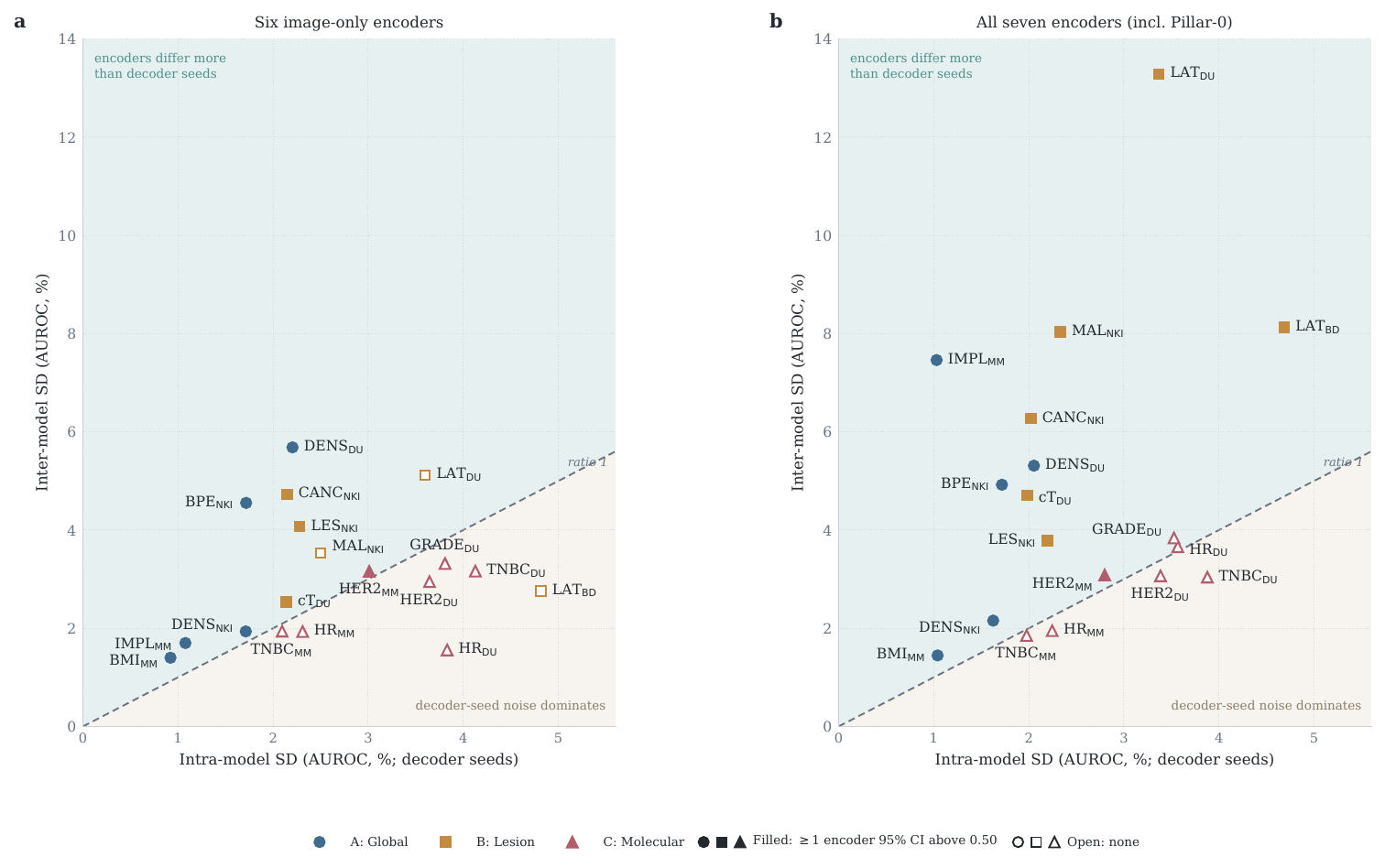}
    \caption{\textbf{Between-model and decoder-seed variation in classification.}
    Each point is one of the eleven primary Group~A and~B or seven secondary Group~C task--dataset combinations with the Attn+Linear decoder: inter-model standard deviation (population SD of the encoders' three-seed mean AUROCs) against intra-model standard deviation (root-mean-square of each encoder's SD across three decoder seeds). The three supplementary BreastDivider lesion tasks are reported separately with a source baseline in Table~\ref{tab:cls_bd_lesion_baseline}.
    \textbf{(a)}~The six image-only encoders. \textbf{(b)}~All seven encoders, including Pillar-0. Both panels share their axes.
    Above the dashed line, encoders differ more than decoder seeds. Filled markers: the 95\% patient-bootstrap interval of at least one encoder lies above $0.50$. These dispersion measures are descriptive; patient-level uncertainty is reported in the tables.
    Abbreviations as in Figure~\ref{fig:cls_decodability}; additionally HER2, HER2 status; HR, hormone receptor status; TNBC, triple-negative status; GRADE, Nottingham grade.}
    \label{fig:cls_variation}
\end{figure}

Figure~\ref{fig:cls_variation} compares, for each task, the variation between encoders with the variation across decoder seeds, without and with Pillar-0. Among the six image-only encoders, BPE and cancer detection on NKI-Screening and breast density on Duke show the largest between-model variation relative to decoder-seed variation (ratios $2.2$--$2.7$), whereas most molecular and histopathological targets have between-model variation comparable to or smaller than seed variation. Including Pillar-0 raises the between-model variation most for laterality on Duke and BreastDivider, lesion malignancy on NKI-Screening, and implant status; the molecular and histopathological targets remain near or below the line of equal variation.

\FloatBarrier
\subsubsection{BreastDivider classification and data source}
\label{sec:appendix_cls_bd_source}
The BreastDivider classification subset excludes cancer-only centers, but lesion prevalence still differs between the retained data sources: $24\%$ of examinations have a lesion in BRAID1, compared with $52$--$84\%$ at the other centers and $100\%$ in TRICKS. We define an examination's \emph{source} as its contributing center, separating CAM's two studies: BRAID1, supplemental screening of women with dense breasts, and TRICKS, symptomatic patients. The baseline uses seven sources, with AMBL treated as one source. Each task uses its own cohort and split; Table~\ref{tab:cls_bd_lesion_baseline} reports the three lesion tasks together with laterality.

The source baseline assigns each test examination the positive-class fraction among training examinations from the same source. We compare its pooled test AUROC with the image models' pooled AUROCs on the same examinations. Image-model AUROCs are averaged over three decoder seeds. Patient-level $95\%$ intervals use $2{,}000$ class-stratified bootstrap resamples.

Within-source AUROC is reported as a supplementary sensitivity analysis. We compute AUROC in each source with both classes in the test split and average these estimates with weights proportional to the source's test size. The source baseline is constant within each source and therefore scores $0.50$ on this measure. Single-class sources are excluded: TRICKS for all three lesion tasks, and MHA and RUMC additionally for lesion malignancy. For its interval, each included source is resampled separately and stratified by class, retaining both classes in every replicate.

The source baseline achieves AUROCs of $0.81$ ($95\%$ CI $0.72$--$0.89$), $0.74$ ($0.64$--$0.83$) and $0.74$ ($0.61$--$0.85$) for lesion presence, cancer detection and lesion malignancy, respectively. The corresponding image-model AUROCs range from $0.77$ to $0.81$, $0.70$ to $0.78$, and $0.60$ to $0.80$. Source membership thus provides a strong predictor of the lesion labels in this pooled cohort. For laterality, the source baseline reaches $0.63$ ($95\%$ CI $0.48$--$0.77$), while Pillar-0 has the highest image-model estimate at $0.73$.

In the within-source sensitivity analysis, AUROCs range from $0.57$ to $0.64$ for lesion presence, $0.46$ to $0.65$ for cancer detection, and $0.47$ to $0.65$ for lesion malignancy. These summaries use $96$, $96$, and $51$ test examinations, respectively, from sources containing both test classes. Pillar-0 reaches a within-source laterality AUROC of $0.70$ ($95\%$ CI $0.60$--$0.80$). Five of the seven sources contribute fewer than ten laterality test examinations, so bootstrap intervals understate the within-source uncertainty. Under within-source label permutation, Pillar-0 lies above the null range ($p{=}0.02$), whereas the image-only encoders ($0.35$--$0.49$) are consistent with chance after correction for the seven encoders compared.

{\def\junoforcedplacement{!htbp}\begin{table}[!htbp]
\centering
\caption{\textbf{BreastDivider classification and data source.} Attn+Linear decoder, same runs and protocol as Table~\ref{tab:cls_abmil_linear}. A source is a contributing center, with CAM's two studies (BRAID1, supplemental screening; TRICKS, symptomatic patients) treated as separate sources. \textbf{(a)}~Pooled AUROC over the test split. The \emph{Source baseline} row scores each test examination with the positive-class rate of its source in the training split, without using the image. \textbf{(b)}~Within-source AUROC: AUROC within each source whose test split contains both classes, averaged with weights proportional to the source's test examinations; the source baseline is constant within a source, so its within-source AUROC is $0.50$. Numbers under each task: test examinations and, in (b), the sources included. Values are three-seed means with 95\% intervals from 2{,}000 class-stratified patient-level bootstrap resamples. Bold: best model per column, in (a) and (b), when its interval excludes $0.50$.}
\label{tab:cls_bd_lesion_baseline}
\normalsize
\setlength{\tabcolsep}{3pt}
\begin{subtable}{\linewidth}
\centering
\caption{Pooled AUROC.}
\begin{tabular*}{\linewidth}{@{\extracolsep{\fill}}lcccc}
\toprule
\textbf{Model} & \makecell{\textbf{Laterality}\\[1pt]{\tiny $n{=}55$}} & \makecell{\textbf{Lesion}\\\textbf{presence}\\[1pt]{\tiny $n{=}104$}} & \makecell{\textbf{Cancer}\\\textbf{detection}\\[1pt]{\tiny $n{=}105$}} & \makecell{\textbf{Lesion}\\\textbf{malignancy}\\[1pt]{\tiny $n{=}68$}} \\
\midrule
\textit{Source baseline} & $0.63$\,{\tiny\textcolor{black!42}{[.48, .77]}} & $0.81$\,{\tiny\textcolor{black!42}{[.72, .89]}} & $0.74$\,{\tiny\textcolor{black!42}{[.64, .83]}} & $0.74$\,{\tiny\textcolor{black!42}{[.61, .85]}} \\
\midrule
Juno-2D-B & $0.55$\,{\tiny\textcolor{black!42}{[.42, .69]}} & $0.78$\,{\tiny\textcolor{black!42}{[.68, .86]}} & $0.74$\,{\tiny\textcolor{black!42}{[.65, .82]}} & $0.60$\,{\tiny\textcolor{black!42}{[.48, .72]}} \\
Juno-2.5D-B & $0.51$\,{\tiny\textcolor{black!42}{[.37, .65]}} & $0.77$\,{\tiny\textcolor{black!42}{[.69, .85]}} & $0.76$\,{\tiny\textcolor{black!42}{[.66, .84]}} & $0.73$\,{\tiny\textcolor{black!42}{[.61, .82]}} \\
Juno-3D-B & $0.49$\,{\tiny\textcolor{black!42}{[.35, .64]}} & $\mathbf{0.81}$\,{\tiny\textcolor{black!42}{[.72, .88]}} & $\mathbf{0.78}$\,{\tiny\textcolor{black!42}{[.69, .85]}} & $0.74$\,{\tiny\textcolor{black!42}{[.61, .84]}} \\
\addlinespace[1pt]
DINOv2-B & $0.51$\,{\tiny\textcolor{black!42}{[.38, .63]}} & $0.79$\,{\tiny\textcolor{black!42}{[.69, .87]}} & $0.70$\,{\tiny\textcolor{black!42}{[.60, .79]}} & $\mathbf{0.80}$\,{\tiny\textcolor{black!42}{[.71, .89]}} \\
Curia-B & $0.46$\,{\tiny\textcolor{black!42}{[.35, .57]}} & $0.79$\,{\tiny\textcolor{black!42}{[.69, .88]}} & $0.74$\,{\tiny\textcolor{black!42}{[.65, .83]}} & $0.74$\,{\tiny\textcolor{black!42}{[.62, .85]}} \\
Curia-2-B & $0.53$\,{\tiny\textcolor{black!42}{[.40, .65]}} & $0.77$\,{\tiny\textcolor{black!42}{[.68, .85]}} & $0.75$\,{\tiny\textcolor{black!42}{[.66, .84]}} & $0.70$\,{\tiny\textcolor{black!42}{[.57, .81]}} \\
Pillar-0 & $\mathbf{0.73}$\,{\tiny\textcolor{black!42}{[.59, .84]}} & $0.79$\,{\tiny\textcolor{black!42}{[.69, .88]}} & $0.76$\,{\tiny\textcolor{black!42}{[.66, .84]}} & $0.73$\,{\tiny\textcolor{black!42}{[.61, .84]}} \\
\bottomrule
\end{tabular*}
\end{subtable}

\vspace{6pt}

\begin{subtable}{\linewidth}
\centering
\caption{Within-source AUROC.}
\begin{tabular*}{\linewidth}{@{\extracolsep{\fill}}lcccc}
\toprule
\textbf{Model} & \makecell{\textbf{Laterality}\\[1pt]{\tiny $n{=}55$, 7 sources}} & \makecell{\textbf{Lesion}\\\textbf{presence}\\[1pt]{\tiny $n{=}96$, 6 sources}} & \makecell{\textbf{Cancer}\\\textbf{detection}\\[1pt]{\tiny $n{=}96$, 6 sources}} & \makecell{\textbf{Lesion}\\\textbf{malignancy}\\[1pt]{\tiny $n{=}51$, 4 sources}} \\
\midrule
Juno-2D-B & $0.42$\,{\tiny\textcolor{black!42}{[.30, .56]}} & $0.59$\,{\tiny\textcolor{black!42}{[.47, .71]}} & $0.63$\,{\tiny\textcolor{black!42}{[.54, .71]}} & $0.48$\,{\tiny\textcolor{black!42}{[.34, .62]}} \\
Juno-2.5D-B & $0.42$\,{\tiny\textcolor{black!42}{[.31, .53]}} & $0.61$\,{\tiny\textcolor{black!42}{[.47, .75]}} & $0.62$\,{\tiny\textcolor{black!42}{[.495, .72]}} & $0.55$\,{\tiny\textcolor{black!42}{[.44, .66]}} \\
Juno-3D-B & $0.35$\,{\tiny\textcolor{black!42}{[.25, .45]}} & $0.59$\,{\tiny\textcolor{black!42}{[.49, .70]}} & $0.64$\,{\tiny\textcolor{black!42}{[.54, .74]}} & $0.59$\,{\tiny\textcolor{black!42}{[.42, .76]}} \\
\addlinespace[1pt]
DINOv2-B & $0.45$\,{\tiny\textcolor{black!42}{[.35, .56]}} & $0.57$\,{\tiny\textcolor{black!42}{[.41, .71]}} & $0.46$\,{\tiny\textcolor{black!42}{[.36, .55]}} & $0.59$\,{\tiny\textcolor{black!42}{[.46, .73]}} \\
Curia-B & $0.48$\,{\tiny\textcolor{black!42}{[.37, .60]}} & $0.61$\,{\tiny\textcolor{black!42}{[.48, .73]}} & $0.58$\,{\tiny\textcolor{black!42}{[.45, .69]}} & $0.56$\,{\tiny\textcolor{black!42}{[.41, .71]}} \\
Curia-2-B & $0.49$\,{\tiny\textcolor{black!42}{[.37, .59]}} & $0.63$\,{\tiny\textcolor{black!42}{[.53, .74]}} & $0.62$\,{\tiny\textcolor{black!42}{[.497, .73]}} & $0.47$\,{\tiny\textcolor{black!42}{[.33, .61]}} \\
Pillar-0 & $\mathbf{0.70}$\,{\tiny\textcolor{black!42}{[.60, .80]}} & $\mathbf{0.64}$\,{\tiny\textcolor{black!42}{[.501, .76]}} & $\mathbf{0.65}$\,{\tiny\textcolor{black!42}{[.52, .76]}} & $0.65$\,{\tiny\textcolor{black!42}{[.49, .79]}} \\
\bottomrule
\end{tabular*}
\end{subtable}
\end{table}
}

\FloatBarrier
\subsubsection{Small-scale encoders}
\label{sec:appendix_small_cls}
The small-scale encoders of Section~\ref{sec:appendix_small} were evaluated with the same classification protocol, shown here next to their Base-size counterparts. Table~\ref{tab:cls_abmil_linear_small} compares the small- and Base-scale encoders on the primary tasks and the supplementary BreastDivider lesion tasks. BPE was decoded above chance by Juno-2.5D-S and Juno-3D-S. On Duke clinical T stage, the intervals of Juno-2.5D-S ($0.58$) and Juno-3D-S ($0.61$) excluded chance, and Juno-2.5D-S was the only small-scale encoder above chance for cancer detection on NKI-Screening ($0.66$). Laterality remained near chance ($0.47$--$0.56$). Unlike segmentation, classification shows no consistent advantage for the larger backbone across the eleven primary task--dataset combinations; the direction of the Small--Base difference varies across tasks and encoder families. Among the secondary Group~C targets (Supplementary Table~\ref{tab:cls_group_c}), DINOv2-S exceeded chance for triple-negative status on Duke ($0.61$), which was not reproduced on MAMA-MIA.

{\def\junoforcedplacement{!htbp}\begin{table}[!htbp]
\centering
\caption{\textbf{Classification with the Attn+Linear decoder, small-scale encoders, Groups A and B.} Next to the base-size counterparts. AUROC as mean over three seeds with the 95\% patient-level bootstrap interval in brackets. Bold: best per column when its interval excludes 0.50. Includes the supplementary BreastDivider lesion tasks, whose source baseline is reported in Table~\ref{tab:cls_bd_lesion_baseline}.}
\label{tab:cls_abmil_linear_small}
\scriptsize
\setlength{\tabcolsep}{3pt}
\renewcommand{\arraystretch}{1.0}
\begin{subtable}{\linewidth}
\centering
\caption{Global anatomy and acquisition attributes.}
\begin{tabular}{lccccccccc}
\toprule
\textbf{Model} & \makecell{\textbf{Breast}\\\textbf{density}\\[1pt]{\tiny Duke}} & \makecell{\textbf{Breast}\\\textbf{density}\\[1pt]{\tiny NKI-Screening}} & \makecell{\textbf{BPE}\\[1pt]{\tiny NKI-Screening}} & \makecell{\textbf{BMI}\\\textbf{group}\\[1pt]{\tiny MAMA-MIA}} & \makecell{\textbf{Breast}\\\textbf{implant}\\[1pt]{\tiny MAMA-MIA}} & & & & \\
\cmidrule(l){1-10}
Juno-2D-S & $0.81$\,{\tiny\textcolor{black!42}{[.63, .95]}} & $0.78$\,{\tiny\textcolor{black!42}{[.71, .84]}} & $0.63$\,{\tiny\textcolor{black!42}{[.49, .75]}} & $0.90$\,{\tiny\textcolor{black!42}{[.84, .94]}} & $0.97$\,{\tiny\textcolor{black!42}{[.92, 1.00]}} & & & & \\
Juno-2D-B & $\mathbf{0.82}$\,{\tiny\textcolor{black!42}{[.67, .94]}} & $\mathbf{0.79}$\,{\tiny\textcolor{black!42}{[.72, .86]}} & $0.69$\,{\tiny\textcolor{black!42}{[.56, .79]}} & $\mathbf{0.91}$\,{\tiny\textcolor{black!42}{[.86, .95]}} & $0.97$\,{\tiny\textcolor{black!42}{[.90, 1.00]}} & & & & \\
Juno-2.5D-S & $0.78$\,{\tiny\textcolor{black!42}{[.61, .92]}} & $0.76$\,{\tiny\textcolor{black!42}{[.69, .83]}} & $\mathbf{0.69}$\,{\tiny\textcolor{black!42}{[.55, .81]}} & $0.88$\,{\tiny\textcolor{black!42}{[.82, .93]}} & $0.97$\,{\tiny\textcolor{black!42}{[.93, 1.00]}} & & & & \\
Juno-2.5D-B & $0.82$\,{\tiny\textcolor{black!42}{[.67, .94]}} & $0.77$\,{\tiny\textcolor{black!42}{[.69, .83]}} & $0.64$\,{\tiny\textcolor{black!42}{[.49, .79]}} & $0.90$\,{\tiny\textcolor{black!42}{[.84, .95]}} & $1.00$\,{\tiny\textcolor{black!42}{[1.00, 1.00]}} & & & & \\
Juno-3D-S & $0.73$\,{\tiny\textcolor{black!42}{[.55, .88]}} & $0.75$\,{\tiny\textcolor{black!42}{[.68, .82]}} & $0.64$\,{\tiny\textcolor{black!42}{[.53, .75]}} & $0.89$\,{\tiny\textcolor{black!42}{[.83, .94]}} & $\mathbf{1.00}$\,{\tiny\textcolor{black!42}{[1.00, 1.00]}} & & & & \\
Juno-3D-B & $0.81$\,{\tiny\textcolor{black!42}{[.64, .94]}} & $0.76$\,{\tiny\textcolor{black!42}{[.68, .82]}} & $0.69$\,{\tiny\textcolor{black!42}{[.58, .79]}} & $0.90$\,{\tiny\textcolor{black!42}{[.85, .95]}} & $0.95$\,{\tiny\textcolor{black!42}{[.86, 1.00]}} & & & & \\
\addlinespace[1pt]
DINOv2-S & $0.74$\,{\tiny\textcolor{black!42}{[.54, .92]}} & $0.77$\,{\tiny\textcolor{black!42}{[.69, .84]}} & $0.58$\,{\tiny\textcolor{black!42}{[.49, .67]}} & $0.87$\,{\tiny\textcolor{black!42}{[.80, .92]}} & $1.00$\,{\tiny\textcolor{black!42}{[.99, 1.00]}} & & & & \\
DINOv2-B & $0.66$\,{\tiny\textcolor{black!42}{[.48, .83]}} & $0.78$\,{\tiny\textcolor{black!42}{[.70, .84]}} & $0.60$\,{\tiny\textcolor{black!42}{[.49, .70]}} & $0.89$\,{\tiny\textcolor{black!42}{[.83, .93]}} & $0.98$\,{\tiny\textcolor{black!42}{[.95, 1.00]}} & & & & \\
\bottomrule
\end{tabular}
\end{subtable}

\vspace{6pt}

\begin{subtable}{\linewidth}
\centering
\caption{Lesion detection and characterization tasks.}
\begin{tabular}{lccccccccc}
\toprule
\textbf{Model} & \makecell{\textbf{Laterality}\\[1pt]{\tiny Duke}} & \makecell{\textbf{Laterality}\\[1pt]{\tiny BreastDivider}} & \makecell{\textbf{Lesion}\\\textbf{presence}\\[1pt]{\tiny BreastDivider}} & \makecell{\textbf{Lesion}\\\textbf{presence}\\[1pt]{\tiny NKI-Screening}} & \makecell{\textbf{Cancer}\\\textbf{detection}\\[1pt]{\tiny BreastDivider}} & \makecell{\textbf{Cancer}\\\textbf{detection}\\[1pt]{\tiny NKI-Screening}} & \makecell{\textbf{Lesion}\\\textbf{malignancy}\\[1pt]{\tiny BreastDivider}} & \makecell{\textbf{Lesion}\\\textbf{malignancy}\\[1pt]{\tiny NKI-Screening}} & \makecell{\textbf{Clinical}\\\textbf{T stage}\\[1pt]{\tiny Duke}} \\
\cmidrule(l){1-10}
Juno-2D-S & $0.53$\,{\tiny\textcolor{black!42}{[.43, .62]}} & $0.49$\,{\tiny\textcolor{black!42}{[.35, .64]}} & $0.77$\,{\tiny\textcolor{black!42}{[.67, .85]}} & $0.59$\,{\tiny\textcolor{black!42}{[.52, .67]}} & $0.74$\,{\tiny\textcolor{black!42}{[.65, .82]}} & $0.64$\,{\tiny\textcolor{black!42}{[.504, .76]}} & $0.69$\,{\tiny\textcolor{black!42}{[.57, .80]}} & $0.52$\,{\tiny\textcolor{black!42}{[.38, .65]}} & $0.54$\,{\tiny\textcolor{black!42}{[.48, .60]}} \\
Juno-2D-B & $0.56$\,{\tiny\textcolor{black!42}{[.45, .66]}} & $0.55$\,{\tiny\textcolor{black!42}{[.42, .69]}} & $0.78$\,{\tiny\textcolor{black!42}{[.68, .86]}} & $0.59$\,{\tiny\textcolor{black!42}{[.502, .68]}} & $0.74$\,{\tiny\textcolor{black!42}{[.65, .82]}} & $0.56$\,{\tiny\textcolor{black!42}{[.44, .68]}} & $0.60$\,{\tiny\textcolor{black!42}{[.48, .72]}} & $0.53$\,{\tiny\textcolor{black!42}{[.38, .66]}} & $0.54$\,{\tiny\textcolor{black!42}{[.46, .61]}} \\
Juno-2.5D-S & $0.48$\,{\tiny\textcolor{black!42}{[.37, .58]}} & $0.49$\,{\tiny\textcolor{black!42}{[.35, .63]}} & $0.80$\,{\tiny\textcolor{black!42}{[.71, .88]}} & $0.64$\,{\tiny\textcolor{black!42}{[.57, .70]}} & $0.74$\,{\tiny\textcolor{black!42}{[.64, .82]}} & $\mathbf{0.66}$\,{\tiny\textcolor{black!42}{[.55, .77]}} & $0.77$\,{\tiny\textcolor{black!42}{[.65, .86]}} & $0.50$\,{\tiny\textcolor{black!42}{[.35, .66]}} & $0.58$\,{\tiny\textcolor{black!42}{[.52, .65]}} \\
Juno-2.5D-B & $0.58$\,{\tiny\textcolor{black!42}{[.47, .68]}} & $0.51$\,{\tiny\textcolor{black!42}{[.37, .65]}} & $0.77$\,{\tiny\textcolor{black!42}{[.69, .85]}} & $\mathbf{0.66}$\,{\tiny\textcolor{black!42}{[.60, .73]}} & $0.76$\,{\tiny\textcolor{black!42}{[.66, .84]}} & $0.59$\,{\tiny\textcolor{black!42}{[.47, .71]}} & $0.73$\,{\tiny\textcolor{black!42}{[.61, .82]}} & $0.51$\,{\tiny\textcolor{black!42}{[.35, .66]}} & $0.55$\,{\tiny\textcolor{black!42}{[.49, .62]}} \\
Juno-3D-S & $0.47$\,{\tiny\textcolor{black!42}{[.38, .56]}} & $0.48$\,{\tiny\textcolor{black!42}{[.35, .61]}} & $0.79$\,{\tiny\textcolor{black!42}{[.70, .87]}} & $0.61$\,{\tiny\textcolor{black!42}{[.54, .69]}} & $0.76$\,{\tiny\textcolor{black!42}{[.66, .84]}} & $0.61$\,{\tiny\textcolor{black!42}{[.497, .70]}} & $0.76$\,{\tiny\textcolor{black!42}{[.64, .86]}} & $0.50$\,{\tiny\textcolor{black!42}{[.35, .64]}} & $\mathbf{0.61}$\,{\tiny\textcolor{black!42}{[.54, .67]}} \\
Juno-3D-B & $0.44$\,{\tiny\textcolor{black!42}{[.35, .54]}} & $0.49$\,{\tiny\textcolor{black!42}{[.35, .64]}} & $\mathbf{0.81}$\,{\tiny\textcolor{black!42}{[.72, .88]}} & $0.55$\,{\tiny\textcolor{black!42}{[.48, .64]}} & $\mathbf{0.78}$\,{\tiny\textcolor{black!42}{[.69, .85]}} & $0.52$\,{\tiny\textcolor{black!42}{[.40, .65]}} & $0.74$\,{\tiny\textcolor{black!42}{[.61, .84]}} & $0.47$\,{\tiny\textcolor{black!42}{[.33, .61]}} & $0.59$\,{\tiny\textcolor{black!42}{[.53, .66]}} \\
\addlinespace[1pt]
DINOv2-S & $0.48$\,{\tiny\textcolor{black!42}{[.39, .57]}} & $0.56$\,{\tiny\textcolor{black!42}{[.42, .70]}} & $0.80$\,{\tiny\textcolor{black!42}{[.71, .88]}} & $0.60$\,{\tiny\textcolor{black!42}{[.52, .68]}} & $0.72$\,{\tiny\textcolor{black!42}{[.63, .81]}} & $0.55$\,{\tiny\textcolor{black!42}{[.46, .63]}} & $0.73$\,{\tiny\textcolor{black!42}{[.61, .84]}} & $0.52$\,{\tiny\textcolor{black!42}{[.39, .65]}} & $0.56$\,{\tiny\textcolor{black!42}{[.49, .62]}} \\
DINOv2-B & $0.48$\,{\tiny\textcolor{black!42}{[.40, .56]}} & $0.51$\,{\tiny\textcolor{black!42}{[.38, .63]}} & $0.79$\,{\tiny\textcolor{black!42}{[.69, .87]}} & $0.65$\,{\tiny\textcolor{black!42}{[.57, .72]}} & $0.70$\,{\tiny\textcolor{black!42}{[.60, .79]}} & $0.53$\,{\tiny\textcolor{black!42}{[.43, .63]}} & $\mathbf{0.80}$\,{\tiny\textcolor{black!42}{[.71, .89]}} & $0.52$\,{\tiny\textcolor{black!42}{[.39, .64]}} & $0.54$\,{\tiny\textcolor{black!42}{[.48, .59]}} \\
\bottomrule
\end{tabular}
\end{subtable}
\end{table}

}

\FloatBarrier
\subsubsection{Alternative decoder archetypes}
\label{sec:appendix_decoder_group}
\begin{figure}[!htbp]
    \centering
    \includegraphics[width=0.95\linewidth]{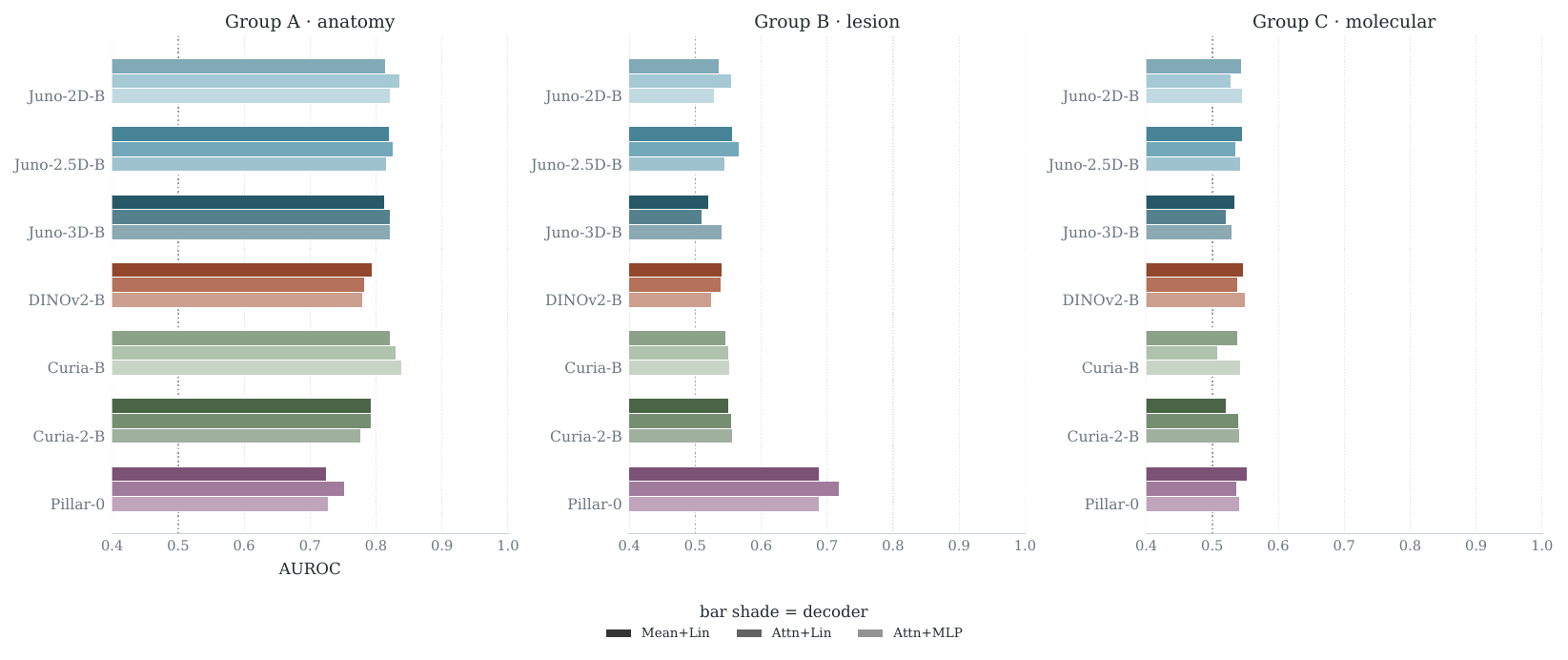}
    \caption{\textbf{Classification across decoder architectures.} Mean AUROC across five primary Group~A tasks, six primary Group~B tasks, and seven secondary Group~C tasks, using each model's three-seed mean per task. The three supplementary BreastDivider lesion tasks are excluded from these group means.}
    \label{fig:decoder_trend}
\end{figure}

The following tables give Mean+Linear and Attn+MLP results for all three task groups, including the supplementary BreastDivider lesion tasks. Figure~\ref{fig:decoder_trend} summarizes the eleven primary Group~A and~B tasks and the seven secondary Group~C tasks.

{\def\junoforcedplacement{!htbp}\begin{table}[!htbp]
\centering
\caption{\textbf{Classification with the Mean+Linear decoder.} AUROC as mean over three seeds with the 95\% patient-level bootstrap interval in brackets. Bold: best per column when its interval excludes 0.50. Includes the supplementary BreastDivider lesion tasks, whose source baseline is reported in Table~\ref{tab:cls_bd_lesion_baseline}.}
\label{tab:cls_meanpool}
\scriptsize
\setlength{\tabcolsep}{3pt}
\renewcommand{\arraystretch}{1.0}
\begin{subtable}{\linewidth}
\centering
\caption{Global anatomy and acquisition attributes.}
\begin{tabular}{lccccccccc}
\toprule
\textbf{Model} & \makecell{\textbf{Breast}\\\textbf{density}\\[1pt]{\tiny Duke}} & \makecell{\textbf{Breast}\\\textbf{density}\\[1pt]{\tiny NKI-Screening}} & \makecell{\textbf{BPE}\\[1pt]{\tiny NKI-Screening}} & \makecell{\textbf{BMI}\\\textbf{group}\\[1pt]{\tiny MAMA-MIA}} & \makecell{\textbf{Breast}\\\textbf{implant}\\[1pt]{\tiny MAMA-MIA}} & & & & \\
\cmidrule(l){1-10}
Juno-2D-S & $0.77$\,{\tiny\textcolor{black!42}{[.61, .92]}} & $\mathbf{0.80}$\,{\tiny\textcolor{black!42}{[.72, .86]}} & $0.63$\,{\tiny\textcolor{black!42}{[.51, .75]}} & $0.91$\,{\tiny\textcolor{black!42}{[.86, .96]}} & $0.92$\,{\tiny\textcolor{black!42}{[.79, 1.00]}} & & & & \\
Juno-2D-B & $0.76$\,{\tiny\textcolor{black!42}{[.59, .90]}} & $0.77$\,{\tiny\textcolor{black!42}{[.70, .84]}} & $0.68$\,{\tiny\textcolor{black!42}{[.56, .78]}} & $0.92$\,{\tiny\textcolor{black!42}{[.87, .96]}} & $0.94$\,{\tiny\textcolor{black!42}{[.83, 1.00]}} & & & & \\
Juno-2.5D-S & $0.73$\,{\tiny\textcolor{black!42}{[.55, .88]}} & $0.77$\,{\tiny\textcolor{black!42}{[.69, .84]}} & $0.65$\,{\tiny\textcolor{black!42}{[.54, .74]}} & $0.90$\,{\tiny\textcolor{black!42}{[.85, .95]}} & $0.92$\,{\tiny\textcolor{black!42}{[.82, 1.00]}} & & & & \\
Juno-2.5D-B & $0.76$\,{\tiny\textcolor{black!42}{[.58, .91]}} & $0.78$\,{\tiny\textcolor{black!42}{[.70, .85]}} & $\mathbf{0.69}$\,{\tiny\textcolor{black!42}{[.54, .81]}} & $0.90$\,{\tiny\textcolor{black!42}{[.85, .95]}} & $0.97$\,{\tiny\textcolor{black!42}{[.92, 1.00]}} & & & & \\
Juno-3D-S & $0.71$\,{\tiny\textcolor{black!42}{[.54, .86]}} & $0.74$\,{\tiny\textcolor{black!42}{[.66, .81]}} & $0.66$\,{\tiny\textcolor{black!42}{[.55, .76]}} & $0.90$\,{\tiny\textcolor{black!42}{[.84, .95]}} & $0.97$\,{\tiny\textcolor{black!42}{[.90, 1.00]}} & & & & \\
Juno-3D-B & $\mathbf{0.78}$\,{\tiny\textcolor{black!42}{[.60, .93]}} & $0.78$\,{\tiny\textcolor{black!42}{[.69, .85]}} & $0.63$\,{\tiny\textcolor{black!42}{[.51, .73]}} & $0.92$\,{\tiny\textcolor{black!42}{[.86, .96]}} & $0.95$\,{\tiny\textcolor{black!42}{[.88, 1.00]}} & & & & \\
\addlinespace[1pt]
DINOv2-S & $0.75$\,{\tiny\textcolor{black!42}{[.56, .93]}} & $0.75$\,{\tiny\textcolor{black!42}{[.67, .82]}} & $0.59$\,{\tiny\textcolor{black!42}{[.48, .69]}} & $0.90$\,{\tiny\textcolor{black!42}{[.85, .95]}} & $0.97$\,{\tiny\textcolor{black!42}{[.94, .99]}} & & & & \\
DINOv2-B & $0.71$\,{\tiny\textcolor{black!42}{[.52, .89]}} & $0.77$\,{\tiny\textcolor{black!42}{[.69, .85]}} & $0.61$\,{\tiny\textcolor{black!42}{[.52, .71]}} & $0.92$\,{\tiny\textcolor{black!42}{[.87, .96]}} & $0.96$\,{\tiny\textcolor{black!42}{[.92, .99]}} & & & & \\
Curia-B & $0.77$\,{\tiny\textcolor{black!42}{[.58, .92]}} & $0.76$\,{\tiny\textcolor{black!42}{[.69, .84]}} & $0.66$\,{\tiny\textcolor{black!42}{[.53, .77]}} & $0.93$\,{\tiny\textcolor{black!42}{[.88, .97]}} & $\mathbf{0.99}$\,{\tiny\textcolor{black!42}{[.97, 1.00]}} & & & & \\
Curia-2-B & $0.71$\,{\tiny\textcolor{black!42}{[.51, .87]}} & $0.75$\,{\tiny\textcolor{black!42}{[.67, .82]}} & $0.61$\,{\tiny\textcolor{black!42}{[.48, .75]}} & $\mathbf{0.93}$\,{\tiny\textcolor{black!42}{[.89, .97]}} & $0.96$\,{\tiny\textcolor{black!42}{[.90, 1.00]}} & & & & \\
Pillar-0 & $0.75$\,{\tiny\textcolor{black!42}{[.58, .89]}} & $0.73$\,{\tiny\textcolor{black!42}{[.65, .81]}} & $0.56$\,{\tiny\textcolor{black!42}{[.46, .68]}} & $0.84$\,{\tiny\textcolor{black!42}{[.77, .90]}} & $0.74$\,{\tiny\textcolor{black!42}{[.52, .96]}} & & & & \\
\bottomrule
\end{tabular}
\end{subtable}

\vspace{6pt}

\begin{subtable}{\linewidth}
\centering
\caption{Lesion detection and characterization tasks.}
\begin{tabular}{lccccccccc}
\toprule
\textbf{Model} & \makecell{\textbf{Laterality}\\[1pt]{\tiny Duke}} & \makecell{\textbf{Laterality}\\[1pt]{\tiny BreastDivider}} & \makecell{\textbf{Lesion}\\\textbf{presence}\\[1pt]{\tiny BreastDivider}} & \makecell{\textbf{Lesion}\\\textbf{presence}\\[1pt]{\tiny NKI-Screening}} & \makecell{\textbf{Cancer}\\\textbf{detection}\\[1pt]{\tiny BreastDivider}} & \makecell{\textbf{Cancer}\\\textbf{detection}\\[1pt]{\tiny NKI-Screening}} & \makecell{\textbf{Lesion}\\\textbf{malignancy}\\[1pt]{\tiny BreastDivider}} & \makecell{\textbf{Lesion}\\\textbf{malignancy}\\[1pt]{\tiny NKI-Screening}} & \makecell{\textbf{Clinical}\\\textbf{T stage}\\[1pt]{\tiny Duke}} \\
\cmidrule(l){1-10}
Juno-2D-S & $0.50$\,{\tiny\textcolor{black!42}{[.41, .60]}} & $0.56$\,{\tiny\textcolor{black!42}{[.44, .67]}} & $0.80$\,{\tiny\textcolor{black!42}{[.71, .88]}} & $0.61$\,{\tiny\textcolor{black!42}{[.53, .69]}} & $0.75$\,{\tiny\textcolor{black!42}{[.66, .84]}} & $0.62$\,{\tiny\textcolor{black!42}{[.498, .74]}} & $0.77$\,{\tiny\textcolor{black!42}{[.66, .87]}} & $0.49$\,{\tiny\textcolor{black!42}{[.36, .62]}} & $0.55$\,{\tiny\textcolor{black!42}{[.47, .63]}} \\
Juno-2D-B & $0.56$\,{\tiny\textcolor{black!42}{[.45, .67]}} & $0.49$\,{\tiny\textcolor{black!42}{[.38, .61]}} & $0.80$\,{\tiny\textcolor{black!42}{[.70, .88]}} & $0.59$\,{\tiny\textcolor{black!42}{[.51, .68]}} & $0.74$\,{\tiny\textcolor{black!42}{[.65, .82]}} & $0.57$\,{\tiny\textcolor{black!42}{[.47, .68]}} & $0.75$\,{\tiny\textcolor{black!42}{[.63, .84]}} & $0.50$\,{\tiny\textcolor{black!42}{[.36, .65]}} & $0.51$\,{\tiny\textcolor{black!42}{[.43, .61]}} \\
Juno-2.5D-S & $0.46$\,{\tiny\textcolor{black!42}{[.36, .57]}} & $0.43$\,{\tiny\textcolor{black!42}{[.30, .56]}} & $0.81$\,{\tiny\textcolor{black!42}{[.72, .89]}} & $0.65$\,{\tiny\textcolor{black!42}{[.58, .73]}} & $0.77$\,{\tiny\textcolor{black!42}{[.68, .85]}} & $0.58$\,{\tiny\textcolor{black!42}{[.48, .68]}} & $0.78$\,{\tiny\textcolor{black!42}{[.66, .88]}} & $0.51$\,{\tiny\textcolor{black!42}{[.37, .65]}} & $0.59$\,{\tiny\textcolor{black!42}{[.52, .66]}} \\
Juno-2.5D-B & $0.52$\,{\tiny\textcolor{black!42}{[.42, .63]}} & $0.53$\,{\tiny\textcolor{black!42}{[.42, .64]}} & $0.82$\,{\tiny\textcolor{black!42}{[.72, .89]}} & $\mathbf{0.66}$\,{\tiny\textcolor{black!42}{[.59, .73]}} & $0.76$\,{\tiny\textcolor{black!42}{[.66, .84]}} & $0.56$\,{\tiny\textcolor{black!42}{[.42, .69]}} & $0.77$\,{\tiny\textcolor{black!42}{[.65, .86]}} & $0.51$\,{\tiny\textcolor{black!42}{[.36, .66]}} & $0.56$\,{\tiny\textcolor{black!42}{[.49, .63]}} \\
Juno-3D-S & $0.46$\,{\tiny\textcolor{black!42}{[.37, .54]}} & $0.38$\,{\tiny\textcolor{black!42}{[.24, .52]}} & $0.80$\,{\tiny\textcolor{black!42}{[.71, .88]}} & $0.62$\,{\tiny\textcolor{black!42}{[.54, .71]}} & $0.77$\,{\tiny\textcolor{black!42}{[.68, .85]}} & $0.57$\,{\tiny\textcolor{black!42}{[.45, .68]}} & $\mathbf{0.81}$\,{\tiny\textcolor{black!42}{[.70, .90]}} & $0.46$\,{\tiny\textcolor{black!42}{[.32, .62]}} & $0.61$\,{\tiny\textcolor{black!42}{[.54, .68]}} \\
Juno-3D-B & $0.42$\,{\tiny\textcolor{black!42}{[.30, .53]}} & $0.47$\,{\tiny\textcolor{black!42}{[.34, .60]}} & $0.79$\,{\tiny\textcolor{black!42}{[.70, .88]}} & $0.62$\,{\tiny\textcolor{black!42}{[.54, .70]}} & $0.78$\,{\tiny\textcolor{black!42}{[.69, .86]}} & $0.51$\,{\tiny\textcolor{black!42}{[.39, .62]}} & $0.75$\,{\tiny\textcolor{black!42}{[.64, .85]}} & $0.51$\,{\tiny\textcolor{black!42}{[.36, .65]}} & $0.59$\,{\tiny\textcolor{black!42}{[.53, .66]}} \\
\addlinespace[1pt]
DINOv2-S & $0.46$\,{\tiny\textcolor{black!42}{[.36, .57]}} & $0.51$\,{\tiny\textcolor{black!42}{[.40, .62]}} & $\mathbf{0.84}$\,{\tiny\textcolor{black!42}{[.76, .92]}} & $0.63$\,{\tiny\textcolor{black!42}{[.56, .71]}} & $0.76$\,{\tiny\textcolor{black!42}{[.66, .85]}} & $0.59$\,{\tiny\textcolor{black!42}{[.47, .70]}} & $0.79$\,{\tiny\textcolor{black!42}{[.69, .89]}} & $0.51$\,{\tiny\textcolor{black!42}{[.38, .65]}} & $0.59$\,{\tiny\textcolor{black!42}{[.52, .67]}} \\
DINOv2-B & $0.52$\,{\tiny\textcolor{black!42}{[.43, .61]}} & $0.40$\,{\tiny\textcolor{black!42}{[.27, .53]}} & $0.80$\,{\tiny\textcolor{black!42}{[.70, .88]}} & $0.62$\,{\tiny\textcolor{black!42}{[.54, .70]}} & $0.71$\,{\tiny\textcolor{black!42}{[.61, .81]}} & $0.61$\,{\tiny\textcolor{black!42}{[.497, .72]}} & $0.81$\,{\tiny\textcolor{black!42}{[.71, .90]}} & $0.53$\,{\tiny\textcolor{black!42}{[.39, .65]}} & $0.56$\,{\tiny\textcolor{black!42}{[.49, .64]}} \\
Curia-B & $0.49$\,{\tiny\textcolor{black!42}{[.38, .61]}} & $0.45$\,{\tiny\textcolor{black!42}{[.33, .57]}} & $0.80$\,{\tiny\textcolor{black!42}{[.70, .88]}} & $0.59$\,{\tiny\textcolor{black!42}{[.502, .68]}} & $\mathbf{0.79}$\,{\tiny\textcolor{black!42}{[.69, .87]}} & $\mathbf{0.65}$\,{\tiny\textcolor{black!42}{[.53, .76]}} & $0.75$\,{\tiny\textcolor{black!42}{[.64, .85]}} & $0.55$\,{\tiny\textcolor{black!42}{[.44, .65]}} & $0.55$\,{\tiny\textcolor{black!42}{[.48, .62]}} \\
Curia-2-B & $0.54$\,{\tiny\textcolor{black!42}{[.44, .63]}} & $0.59$\,{\tiny\textcolor{black!42}{[.45, .72]}} & $0.80$\,{\tiny\textcolor{black!42}{[.71, .89]}} & $0.54$\,{\tiny\textcolor{black!42}{[.44, .64]}} & $0.74$\,{\tiny\textcolor{black!42}{[.65, .83]}} & $0.62$\,{\tiny\textcolor{black!42}{[.49, .74]}} & $0.68$\,{\tiny\textcolor{black!42}{[.55, .79]}} & $0.47$\,{\tiny\textcolor{black!42}{[.34, .61]}} & $0.54$\,{\tiny\textcolor{black!42}{[.47, .62]}} \\
Pillar-0 & $\mathbf{0.86}$\,{\tiny\textcolor{black!42}{[.77, .93]}} & $\mathbf{0.78}$\,{\tiny\textcolor{black!42}{[.65, .89]}} & $0.74$\,{\tiny\textcolor{black!42}{[.63, .84]}} & $0.62$\,{\tiny\textcolor{black!42}{[.54, .69]}} & $0.67$\,{\tiny\textcolor{black!42}{[.57, .77]}} & $0.61$\,{\tiny\textcolor{black!42}{[.46, .76]}} & $0.59$\,{\tiny\textcolor{black!42}{[.45, .73]}} & $0.63$\,{\tiny\textcolor{black!42}{[.498, .75]}} & $\mathbf{0.63}$\,{\tiny\textcolor{black!42}{[.56, .70]}} \\
\bottomrule
\end{tabular}
\end{subtable}

\vspace{6pt}

\begin{subtable}{\linewidth}
\centering
\caption{Molecular and histopathological profile.}
\begin{tabular}{lccccccccc}
\toprule
\textbf{Model} & \makecell{\textbf{HER2}\\\textbf{status}\\[1pt]{\tiny MAMA-MIA}} & \makecell{\textbf{HER2}\\\textbf{status}\\[1pt]{\tiny Duke}} & \makecell{\textbf{HR}\\\textbf{status}\\[1pt]{\tiny MAMA-MIA}} & \makecell{\textbf{HR}\\\textbf{status}\\[1pt]{\tiny Duke}} & \makecell{\textbf{Triple-negative}\\\textbf{status}\\[1pt]{\tiny MAMA-MIA}} & \makecell{\textbf{Triple-negative}\\\textbf{status}\\[1pt]{\tiny Duke}} & \makecell{\textbf{Nottingham}\\\textbf{grade}\\[1pt]{\tiny Duke}} & & \\
\cmidrule(l){1-10}
Juno-2D-S & $0.50$\,{\tiny\textcolor{black!42}{[.43, .57]}} & $0.57$\,{\tiny\textcolor{black!42}{[.44, .69]}} & $0.53$\,{\tiny\textcolor{black!42}{[.46, .61]}} & $0.54$\,{\tiny\textcolor{black!42}{[.45, .62]}} & $0.53$\,{\tiny\textcolor{black!42}{[.45, .61]}} & $0.48$\,{\tiny\textcolor{black!42}{[.37, .60]}} & $0.53$\,{\tiny\textcolor{black!42}{[.39, .67]}} & & \\
Juno-2D-B & $0.52$\,{\tiny\textcolor{black!42}{[.44, .59]}} & $0.60$\,{\tiny\textcolor{black!42}{[.48, .71]}} & $0.52$\,{\tiny\textcolor{black!42}{[.44, .59]}} & $0.57$\,{\tiny\textcolor{black!42}{[.46, .67]}} & $\mathbf{0.59}$\,{\tiny\textcolor{black!42}{[.52, .66]}} & $0.50$\,{\tiny\textcolor{black!42}{[.37, .63]}} & $0.51$\,{\tiny\textcolor{black!42}{[.37, .65]}} & & \\
Juno-2.5D-S & $0.58$\,{\tiny\textcolor{black!42}{[.504, .66]}} & $0.59$\,{\tiny\textcolor{black!42}{[.46, .71]}} & $0.50$\,{\tiny\textcolor{black!42}{[.42, .57]}} & $0.54$\,{\tiny\textcolor{black!42}{[.44, .64]}} & $0.53$\,{\tiny\textcolor{black!42}{[.46, .60]}} & $0.47$\,{\tiny\textcolor{black!42}{[.35, .59]}} & $0.54$\,{\tiny\textcolor{black!42}{[.40, .68]}} & & \\
Juno-2.5D-B & $0.53$\,{\tiny\textcolor{black!42}{[.46, .61]}} & $0.57$\,{\tiny\textcolor{black!42}{[.45, .69]}} & $0.48$\,{\tiny\textcolor{black!42}{[.41, .55]}} & $0.55$\,{\tiny\textcolor{black!42}{[.44, .65]}} & $0.55$\,{\tiny\textcolor{black!42}{[.48, .63]}} & $0.57$\,{\tiny\textcolor{black!42}{[.43, .69]}} & $0.57$\,{\tiny\textcolor{black!42}{[.43, .71]}} & & \\
Juno-3D-S & $0.52$\,{\tiny\textcolor{black!42}{[.43, .60]}} & $0.62$\,{\tiny\textcolor{black!42}{[.49999, .74]}} & $0.50$\,{\tiny\textcolor{black!42}{[.43, .58]}} & $0.55$\,{\tiny\textcolor{black!42}{[.44, .65]}} & $0.51$\,{\tiny\textcolor{black!42}{[.43, .58]}} & $0.57$\,{\tiny\textcolor{black!42}{[.45, .69]}} & $0.62$\,{\tiny\textcolor{black!42}{[.46, .76]}} & & \\
Juno-3D-B & $0.50$\,{\tiny\textcolor{black!42}{[.43, .58]}} & $0.56$\,{\tiny\textcolor{black!42}{[.46, .67]}} & $0.53$\,{\tiny\textcolor{black!42}{[.46, .60]}} & $0.54$\,{\tiny\textcolor{black!42}{[.44, .65]}} & $0.52$\,{\tiny\textcolor{black!42}{[.45, .59]}} & $0.50$\,{\tiny\textcolor{black!42}{[.37, .63]}} & $0.59$\,{\tiny\textcolor{black!42}{[.44, .73]}} & & \\
\addlinespace[1pt]
DINOv2-S & $0.55$\,{\tiny\textcolor{black!42}{[.48, .63]}} & $0.57$\,{\tiny\textcolor{black!42}{[.45, .69]}} & $0.54$\,{\tiny\textcolor{black!42}{[.46, .61]}} & $0.52$\,{\tiny\textcolor{black!42}{[.41, .62]}} & $0.53$\,{\tiny\textcolor{black!42}{[.47, .59]}} & $0.58$\,{\tiny\textcolor{black!42}{[.46, .71]}} & $0.50$\,{\tiny\textcolor{black!42}{[.38, .60]}} & & \\
DINOv2-B & $0.54$\,{\tiny\textcolor{black!42}{[.46, .62]}} & $0.58$\,{\tiny\textcolor{black!42}{[.46, .70]}} & $0.55$\,{\tiny\textcolor{black!42}{[.47, .62]}} & $0.52$\,{\tiny\textcolor{black!42}{[.41, .63]}} & $0.55$\,{\tiny\textcolor{black!42}{[.47, .63]}} & $0.52$\,{\tiny\textcolor{black!42}{[.41, .63]}} & $0.57$\,{\tiny\textcolor{black!42}{[.42, .71]}} & & \\
Curia-B & $0.54$\,{\tiny\textcolor{black!42}{[.45, .62]}} & $0.59$\,{\tiny\textcolor{black!42}{[.47, .71]}} & $0.53$\,{\tiny\textcolor{black!42}{[.46, .60]}} & $0.52$\,{\tiny\textcolor{black!42}{[.41, .63]}} & $0.59$\,{\tiny\textcolor{black!42}{[.51, .66]}} & $0.49$\,{\tiny\textcolor{black!42}{[.37, .62]}} & $0.51$\,{\tiny\textcolor{black!42}{[.37, .65]}} & & \\
Curia-2-B & $0.54$\,{\tiny\textcolor{black!42}{[.46, .62]}} & $0.60$\,{\tiny\textcolor{black!42}{[.48, .71]}} & $0.50$\,{\tiny\textcolor{black!42}{[.43, .58]}} & $0.53$\,{\tiny\textcolor{black!42}{[.43, .63]}} & $0.51$\,{\tiny\textcolor{black!42}{[.44, .58]}} & $0.46$\,{\tiny\textcolor{black!42}{[.33, .60]}} & $0.51$\,{\tiny\textcolor{black!42}{[.37, .64]}} & & \\
Pillar-0 & $\mathbf{0.62}$\,{\tiny\textcolor{black!42}{[.54, .70]}} & $0.61$\,{\tiny\textcolor{black!42}{[.495, .72]}} & $0.53$\,{\tiny\textcolor{black!42}{[.46, .61]}} & $0.52$\,{\tiny\textcolor{black!42}{[.41, .62]}} & $0.58$\,{\tiny\textcolor{black!42}{[.51, .66]}} & $0.45$\,{\tiny\textcolor{black!42}{[.33, .58]}} & $0.56$\,{\tiny\textcolor{black!42}{[.41, .71]}} & & \\
\bottomrule
\end{tabular}
\end{subtable}
\end{table}
}

{\def\junoforcedplacement{!htbp}\begin{table}[!htbp]
\centering
\caption{\textbf{Classification with the Attn+MLP decoder.} AUROC as mean over three seeds with the 95\% patient-level bootstrap interval in brackets. Bold: best per column when its interval excludes 0.50. Includes the supplementary BreastDivider lesion tasks, whose source baseline is reported in Table~\ref{tab:cls_bd_lesion_baseline}.}
\label{tab:cls_abmil_deep}
\scriptsize
\setlength{\tabcolsep}{3pt}
\renewcommand{\arraystretch}{1.0}
\begin{subtable}{\linewidth}
\centering
\caption{Global anatomy and acquisition attributes.}
\begin{tabular}{lccccccccc}
\toprule
\textbf{Model} & \makecell{\textbf{Breast}\\\textbf{density}\\[1pt]{\tiny Duke}} & \makecell{\textbf{Breast}\\\textbf{density}\\[1pt]{\tiny NKI-Screening}} & \makecell{\textbf{BPE}\\[1pt]{\tiny NKI-Screening}} & \makecell{\textbf{BMI}\\\textbf{group}\\[1pt]{\tiny MAMA-MIA}} & \makecell{\textbf{Breast}\\\textbf{implant}\\[1pt]{\tiny MAMA-MIA}} & & & & \\
\cmidrule(l){1-10}
Juno-2D-S & $0.70$\,{\tiny\textcolor{black!42}{[.51, .87]}} & $0.80$\,{\tiny\textcolor{black!42}{[.72, .86]}} & $0.66$\,{\tiny\textcolor{black!42}{[.54, .76]}} & $0.90$\,{\tiny\textcolor{black!42}{[.84, .95]}} & $0.97$\,{\tiny\textcolor{black!42}{[.94, 1.00]}} & & & & \\
Juno-2D-B & $\mathbf{0.80}$\,{\tiny\textcolor{black!42}{[.63, .94]}} & $0.79$\,{\tiny\textcolor{black!42}{[.72, .85]}} & $0.65$\,{\tiny\textcolor{black!42}{[.57, .73]}} & $0.91$\,{\tiny\textcolor{black!42}{[.86, .96]}} & $0.96$\,{\tiny\textcolor{black!42}{[.87, 1.00]}} & & & & \\
Juno-2.5D-S & $0.77$\,{\tiny\textcolor{black!42}{[.58, .93]}} & $0.79$\,{\tiny\textcolor{black!42}{[.71, .85]}} & $\mathbf{0.69}$\,{\tiny\textcolor{black!42}{[.56, .81]}} & $0.90$\,{\tiny\textcolor{black!42}{[.85, .95]}} & $0.99$\,{\tiny\textcolor{black!42}{[.96, 1.00]}} & & & & \\
Juno-2.5D-B & $0.75$\,{\tiny\textcolor{black!42}{[.56, .92]}} & $0.78$\,{\tiny\textcolor{black!42}{[.70, .84]}} & $0.66$\,{\tiny\textcolor{black!42}{[.52, .80]}} & $0.90$\,{\tiny\textcolor{black!42}{[.84, .95]}} & $0.99$\,{\tiny\textcolor{black!42}{[.97, 1.00]}} & & & & \\
Juno-3D-S & $0.73$\,{\tiny\textcolor{black!42}{[.53, .89]}} & $0.76$\,{\tiny\textcolor{black!42}{[.67, .83]}} & $0.65$\,{\tiny\textcolor{black!42}{[.54, .76]}} & $0.90$\,{\tiny\textcolor{black!42}{[.84, .95]}} & $0.98$\,{\tiny\textcolor{black!42}{[.95, 1.00]}} & & & & \\
Juno-3D-B & $0.78$\,{\tiny\textcolor{black!42}{[.61, .93]}} & $0.78$\,{\tiny\textcolor{black!42}{[.70, .85]}} & $0.68$\,{\tiny\textcolor{black!42}{[.56, .77]}} & $0.91$\,{\tiny\textcolor{black!42}{[.86, .96]}} & $0.96$\,{\tiny\textcolor{black!42}{[.88, 1.00]}} & & & & \\
\addlinespace[1pt]
DINOv2-S & $0.68$\,{\tiny\textcolor{black!42}{[.48, .87]}} & $0.75$\,{\tiny\textcolor{black!42}{[.67, .83]}} & $0.61$\,{\tiny\textcolor{black!42}{[.504, .70]}} & $0.91$\,{\tiny\textcolor{black!42}{[.86, .95]}} & $1.00$\,{\tiny\textcolor{black!42}{[.99, 1.00]}} & & & & \\
DINOv2-B & $0.68$\,{\tiny\textcolor{black!42}{[.47, .87]}} & $0.77$\,{\tiny\textcolor{black!42}{[.69, .84]}} & $0.57$\,{\tiny\textcolor{black!42}{[.46, .69]}} & $0.89$\,{\tiny\textcolor{black!42}{[.84, .93]}} & $0.99$\,{\tiny\textcolor{black!42}{[.97, 1.00]}} & & & & \\
Curia-B & $0.78$\,{\tiny\textcolor{black!42}{[.62, .93]}} & $\mathbf{0.81}$\,{\tiny\textcolor{black!42}{[.73, .87]}} & $0.67$\,{\tiny\textcolor{black!42}{[.56, .76]}} & $0.93$\,{\tiny\textcolor{black!42}{[.88, .97]}} & $\mathbf{1.00}$\,{\tiny\textcolor{black!42}{[1.00, 1.00]}} & & & & \\
Curia-2-B & $0.67$\,{\tiny\textcolor{black!42}{[.46, .85]}} & $0.75$\,{\tiny\textcolor{black!42}{[.68, .82]}} & $0.60$\,{\tiny\textcolor{black!42}{[.47, .74]}} & $\mathbf{0.93}$\,{\tiny\textcolor{black!42}{[.89, .97]}} & $0.93$\,{\tiny\textcolor{black!42}{[.87, .99]}} & & & & \\
Pillar-0 & $0.73$\,{\tiny\textcolor{black!42}{[.55, .88]}} & $0.73$\,{\tiny\textcolor{black!42}{[.65, .81]}} & $0.59$\,{\tiny\textcolor{black!42}{[.49, .71]}} & $0.86$\,{\tiny\textcolor{black!42}{[.79, .92]}} & $0.73$\,{\tiny\textcolor{black!42}{[.4998, .95]}} & & & & \\
\bottomrule
\end{tabular}
\end{subtable}

\vspace{6pt}

\begin{subtable}{\linewidth}
\centering
\caption{Lesion detection and characterization tasks.}
\begin{tabular}{lccccccccc}
\toprule
\textbf{Model} & \makecell{\textbf{Laterality}\\[1pt]{\tiny Duke}} & \makecell{\textbf{Laterality}\\[1pt]{\tiny BreastDivider}} & \makecell{\textbf{Lesion}\\\textbf{presence}\\[1pt]{\tiny BreastDivider}} & \makecell{\textbf{Lesion}\\\textbf{presence}\\[1pt]{\tiny NKI-Screening}} & \makecell{\textbf{Cancer}\\\textbf{detection}\\[1pt]{\tiny BreastDivider}} & \makecell{\textbf{Cancer}\\\textbf{detection}\\[1pt]{\tiny NKI-Screening}} & \makecell{\textbf{Lesion}\\\textbf{malignancy}\\[1pt]{\tiny BreastDivider}} & \makecell{\textbf{Lesion}\\\textbf{malignancy}\\[1pt]{\tiny NKI-Screening}} & \makecell{\textbf{Clinical}\\\textbf{T stage}\\[1pt]{\tiny Duke}} \\
\cmidrule(l){1-10}
Juno-2D-S & $0.49$\,{\tiny\textcolor{black!42}{[.39, .60]}} & $0.45$\,{\tiny\textcolor{black!42}{[.32, .59]}} & $0.82$\,{\tiny\textcolor{black!42}{[.72, .89]}} & $0.63$\,{\tiny\textcolor{black!42}{[.56, .71]}} & $0.76$\,{\tiny\textcolor{black!42}{[.66, .84]}} & $0.60$\,{\tiny\textcolor{black!42}{[.49, .71]}} & $0.70$\,{\tiny\textcolor{black!42}{[.59, .80]}} & $0.47$\,{\tiny\textcolor{black!42}{[.33, .61]}} & $0.57$\,{\tiny\textcolor{black!42}{[.504, .64]}} \\
Juno-2D-B & $0.49$\,{\tiny\textcolor{black!42}{[.40, .58]}} & $0.52$\,{\tiny\textcolor{black!42}{[.38, .67]}} & $0.79$\,{\tiny\textcolor{black!42}{[.70, .87]}} & $0.59$\,{\tiny\textcolor{black!42}{[.51, .66]}} & $0.75$\,{\tiny\textcolor{black!42}{[.65, .83]}} & $0.58$\,{\tiny\textcolor{black!42}{[.46, .69]}} & $0.72$\,{\tiny\textcolor{black!42}{[.61, .83]}} & $0.45$\,{\tiny\textcolor{black!42}{[.32, .57]}} & $0.54$\,{\tiny\textcolor{black!42}{[.47, .62]}} \\
Juno-2.5D-S & $0.49$\,{\tiny\textcolor{black!42}{[.38, .61]}} & $0.47$\,{\tiny\textcolor{black!42}{[.34, .60]}} & $0.81$\,{\tiny\textcolor{black!42}{[.71, .89]}} & $0.64$\,{\tiny\textcolor{black!42}{[.57, .71]}} & $0.76$\,{\tiny\textcolor{black!42}{[.66, .84]}} & $0.58$\,{\tiny\textcolor{black!42}{[.45, .70]}} & $0.78$\,{\tiny\textcolor{black!42}{[.67, .88]}} & $0.50$\,{\tiny\textcolor{black!42}{[.35, .65]}} & $0.58$\,{\tiny\textcolor{black!42}{[.51, .65]}} \\
Juno-2.5D-B & $0.46$\,{\tiny\textcolor{black!42}{[.36, .58]}} & $0.48$\,{\tiny\textcolor{black!42}{[.34, .62]}} & $0.82$\,{\tiny\textcolor{black!42}{[.73, .90]}} & $\mathbf{0.66}$\,{\tiny\textcolor{black!42}{[.59, .74]}} & $0.76$\,{\tiny\textcolor{black!42}{[.67, .84]}} & $0.56$\,{\tiny\textcolor{black!42}{[.46, .67]}} & $0.75$\,{\tiny\textcolor{black!42}{[.64, .85]}} & $0.51$\,{\tiny\textcolor{black!42}{[.37, .64]}} & $0.60$\,{\tiny\textcolor{black!42}{[.52, .67]}} \\
Juno-3D-S & $0.46$\,{\tiny\textcolor{black!42}{[.37, .56]}} & $0.43$\,{\tiny\textcolor{black!42}{[.29, .58]}} & $0.80$\,{\tiny\textcolor{black!42}{[.70, .89]}} & $0.62$\,{\tiny\textcolor{black!42}{[.54, .71]}} & $0.76$\,{\tiny\textcolor{black!42}{[.66, .85]}} & $0.55$\,{\tiny\textcolor{black!42}{[.42, .67]}} & $0.80$\,{\tiny\textcolor{black!42}{[.69, .89]}} & $0.48$\,{\tiny\textcolor{black!42}{[.33, .63]}} & $0.62$\,{\tiny\textcolor{black!42}{[.55, .70]}} \\
Juno-3D-B & $0.43$\,{\tiny\textcolor{black!42}{[.32, .54]}} & $0.52$\,{\tiny\textcolor{black!42}{[.38, .66]}} & $0.81$\,{\tiny\textcolor{black!42}{[.72, .89]}} & $0.61$\,{\tiny\textcolor{black!42}{[.53, .69]}} & $0.76$\,{\tiny\textcolor{black!42}{[.68, .83]}} & $0.55$\,{\tiny\textcolor{black!42}{[.43, .67]}} & $0.76$\,{\tiny\textcolor{black!42}{[.64, .86]}} & $0.50$\,{\tiny\textcolor{black!42}{[.35, .64]}} & $\mathbf{0.63}$\,{\tiny\textcolor{black!42}{[.56, .70]}} \\
\addlinespace[1pt]
DINOv2-S & $0.45$\,{\tiny\textcolor{black!42}{[.39, .51]}} & $0.51$\,{\tiny\textcolor{black!42}{[.39, .63]}} & $\mathbf{0.84}$\,{\tiny\textcolor{black!42}{[.76, .91]}} & $0.62$\,{\tiny\textcolor{black!42}{[.54, .70]}} & $0.76$\,{\tiny\textcolor{black!42}{[.67, .85]}} & $0.62$\,{\tiny\textcolor{black!42}{[.51, .73]}} & $0.76$\,{\tiny\textcolor{black!42}{[.64, .86]}} & $0.50$\,{\tiny\textcolor{black!42}{[.36, .64]}} & $0.60$\,{\tiny\textcolor{black!42}{[.52, .67]}} \\
DINOv2-B & $0.44$\,{\tiny\textcolor{black!42}{[.34, .54]}} & $0.44$\,{\tiny\textcolor{black!42}{[.30, .58]}} & $0.79$\,{\tiny\textcolor{black!42}{[.70, .88]}} & $0.64$\,{\tiny\textcolor{black!42}{[.56, .72]}} & $0.71$\,{\tiny\textcolor{black!42}{[.61, .81]}} & $0.58$\,{\tiny\textcolor{black!42}{[.46, .70]}} & $\mathbf{0.82}$\,{\tiny\textcolor{black!42}{[.71, .91]}} & $0.50$\,{\tiny\textcolor{black!42}{[.37, .63]}} & $0.55$\,{\tiny\textcolor{black!42}{[.47, .63]}} \\
Curia-B & $0.46$\,{\tiny\textcolor{black!42}{[.36, .57]}} & $0.53$\,{\tiny\textcolor{black!42}{[.40, .67]}} & $0.81$\,{\tiny\textcolor{black!42}{[.72, .89]}} & $0.60$\,{\tiny\textcolor{black!42}{[.52, .69]}} & $\mathbf{0.77}$\,{\tiny\textcolor{black!42}{[.67, .85]}} & $\mathbf{0.64}$\,{\tiny\textcolor{black!42}{[.502, .77]}} & $0.80$\,{\tiny\textcolor{black!42}{[.69, .90]}} & $0.51$\,{\tiny\textcolor{black!42}{[.39, .62]}} & $0.57$\,{\tiny\textcolor{black!42}{[.497, .64]}} \\
Curia-2-B & $0.54$\,{\tiny\textcolor{black!42}{[.44, .64]}} & $0.68$\,{\tiny\textcolor{black!42}{[.54, .81]}} & $0.82$\,{\tiny\textcolor{black!42}{[.74, .90]}} & $0.55$\,{\tiny\textcolor{black!42}{[.46, .65]}} & $0.75$\,{\tiny\textcolor{black!42}{[.66, .83]}} & $0.56$\,{\tiny\textcolor{black!42}{[.43, .70]}} & $0.71$\,{\tiny\textcolor{black!42}{[.57, .82]}} & $0.46$\,{\tiny\textcolor{black!42}{[.34, .60]}} & $0.55$\,{\tiny\textcolor{black!42}{[.48, .63]}} \\
Pillar-0 & $\mathbf{0.87}$\,{\tiny\textcolor{black!42}{[.78, .93]}} & $\mathbf{0.77}$\,{\tiny\textcolor{black!42}{[.63, .88]}} & $0.78$\,{\tiny\textcolor{black!42}{[.68, .88]}} & $0.62$\,{\tiny\textcolor{black!42}{[.55, .69]}} & $0.72$\,{\tiny\textcolor{black!42}{[.62, .81]}} & $0.63$\,{\tiny\textcolor{black!42}{[.47, .77]}} & $0.68$\,{\tiny\textcolor{black!42}{[.55, .80]}} & $\mathbf{0.63}$\,{\tiny\textcolor{black!42}{[.502, .75]}} & $0.61$\,{\tiny\textcolor{black!42}{[.53, .67]}} \\
\bottomrule
\end{tabular}
\end{subtable}

\vspace{6pt}

\begin{subtable}{\linewidth}
\centering
\caption{Molecular and histopathological profile.}
\begin{tabular}{lccccccccc}
\toprule
\textbf{Model} & \makecell{\textbf{HER2}\\\textbf{status}\\[1pt]{\tiny MAMA-MIA}} & \makecell{\textbf{HER2}\\\textbf{status}\\[1pt]{\tiny Duke}} & \makecell{\textbf{HR}\\\textbf{status}\\[1pt]{\tiny MAMA-MIA}} & \makecell{\textbf{HR}\\\textbf{status}\\[1pt]{\tiny Duke}} & \makecell{\textbf{Triple-negative}\\\textbf{status}\\[1pt]{\tiny MAMA-MIA}} & \makecell{\textbf{Triple-negative}\\\textbf{status}\\[1pt]{\tiny Duke}} & \makecell{\textbf{Nottingham}\\\textbf{grade}\\[1pt]{\tiny Duke}} & & \\
\cmidrule(l){1-10}
Juno-2D-S & $0.51$\,{\tiny\textcolor{black!42}{[.43, .58]}} & $0.60$\,{\tiny\textcolor{black!42}{[.48, .72]}} & $0.50$\,{\tiny\textcolor{black!42}{[.43, .57]}} & $0.55$\,{\tiny\textcolor{black!42}{[.44, .65]}} & $0.52$\,{\tiny\textcolor{black!42}{[.45, .59]}} & $0.51$\,{\tiny\textcolor{black!42}{[.37, .64]}} & $0.57$\,{\tiny\textcolor{black!42}{[.42, .71]}} & & \\
Juno-2D-B & $0.52$\,{\tiny\textcolor{black!42}{[.45, .60]}} & $0.59$\,{\tiny\textcolor{black!42}{[.47, .71]}} & $0.51$\,{\tiny\textcolor{black!42}{[.44, .58]}} & $0.58$\,{\tiny\textcolor{black!42}{[.47, .68]}} & $0.55$\,{\tiny\textcolor{black!42}{[.48, .62]}} & $0.52$\,{\tiny\textcolor{black!42}{[.39, .65]}} & $0.55$\,{\tiny\textcolor{black!42}{[.39, .70]}} & & \\
Juno-2.5D-S & $0.59$\,{\tiny\textcolor{black!42}{[.51, .67]}} & $0.62$\,{\tiny\textcolor{black!42}{[.49, .74]}} & $0.51$\,{\tiny\textcolor{black!42}{[.44, .59]}} & $0.54$\,{\tiny\textcolor{black!42}{[.43, .64]}} & $0.50$\,{\tiny\textcolor{black!42}{[.43, .58]}} & $0.48$\,{\tiny\textcolor{black!42}{[.36, .61]}} & $0.55$\,{\tiny\textcolor{black!42}{[.45, .65]}} & & \\
Juno-2.5D-B & $0.54$\,{\tiny\textcolor{black!42}{[.46, .62]}} & $0.60$\,{\tiny\textcolor{black!42}{[.47, .72]}} & $0.48$\,{\tiny\textcolor{black!42}{[.41, .55]}} & $0.54$\,{\tiny\textcolor{black!42}{[.43, .64]}} & $0.53$\,{\tiny\textcolor{black!42}{[.46, .60]}} & $0.52$\,{\tiny\textcolor{black!42}{[.40, .64]}} & $0.59$\,{\tiny\textcolor{black!42}{[.44, .74]}} & & \\
Juno-3D-S & $0.52$\,{\tiny\textcolor{black!42}{[.43, .60]}} & $0.61$\,{\tiny\textcolor{black!42}{[.49, .74]}} & $0.50$\,{\tiny\textcolor{black!42}{[.42, .57]}} & $0.55$\,{\tiny\textcolor{black!42}{[.44, .65]}} & $0.51$\,{\tiny\textcolor{black!42}{[.44, .58]}} & $0.56$\,{\tiny\textcolor{black!42}{[.44, .69]}} & $0.64$\,{\tiny\textcolor{black!42}{[.49, .77]}} & & \\
Juno-3D-B & $0.50$\,{\tiny\textcolor{black!42}{[.43, .58]}} & $0.59$\,{\tiny\textcolor{black!42}{[.46, .71]}} & $0.53$\,{\tiny\textcolor{black!42}{[.46, .61]}} & $0.55$\,{\tiny\textcolor{black!42}{[.44, .65]}} & $0.51$\,{\tiny\textcolor{black!42}{[.44, .58]}} & $0.49$\,{\tiny\textcolor{black!42}{[.37, .61]}} & $0.54$\,{\tiny\textcolor{black!42}{[.39, .68]}} & & \\
\addlinespace[1pt]
DINOv2-S & $0.55$\,{\tiny\textcolor{black!42}{[.47, .62]}} & $0.57$\,{\tiny\textcolor{black!42}{[.44, .69]}} & $0.51$\,{\tiny\textcolor{black!42}{[.44, .58]}} & $0.50$\,{\tiny\textcolor{black!42}{[.40, .60]}} & $0.53$\,{\tiny\textcolor{black!42}{[.46, .60]}} & $0.58$\,{\tiny\textcolor{black!42}{[.46, .70]}} & $0.52$\,{\tiny\textcolor{black!42}{[.42, .62]}} & & \\
DINOv2-B & $0.52$\,{\tiny\textcolor{black!42}{[.45, .60]}} & $0.60$\,{\tiny\textcolor{black!42}{[.47, .72]}} & $0.56$\,{\tiny\textcolor{black!42}{[.49, .63]}} & $0.53$\,{\tiny\textcolor{black!42}{[.42, .64]}} & $0.55$\,{\tiny\textcolor{black!42}{[.48, .61]}} & $0.53$\,{\tiny\textcolor{black!42}{[.41, .66]}} & $0.56$\,{\tiny\textcolor{black!42}{[.41, .70]}} & & \\
Curia-B & $0.55$\,{\tiny\textcolor{black!42}{[.47, .63]}} & $0.62$\,{\tiny\textcolor{black!42}{[.49, .75]}} & $0.54$\,{\tiny\textcolor{black!42}{[.46, .61]}} & $0.54$\,{\tiny\textcolor{black!42}{[.44, .63]}} & $0.54$\,{\tiny\textcolor{black!42}{[.46, .62]}} & $0.50$\,{\tiny\textcolor{black!42}{[.37, .63]}} & $0.51$\,{\tiny\textcolor{black!42}{[.38, .63]}} & & \\
Curia-2-B & $0.59$\,{\tiny\textcolor{black!42}{[.51, .66]}} & $0.61$\,{\tiny\textcolor{black!42}{[.49, .74]}} & $0.51$\,{\tiny\textcolor{black!42}{[.44, .58]}} & $0.55$\,{\tiny\textcolor{black!42}{[.46, .65]}} & $0.54$\,{\tiny\textcolor{black!42}{[.47, .61]}} & $0.45$\,{\tiny\textcolor{black!42}{[.32, .58]}} & $0.54$\,{\tiny\textcolor{black!42}{[.39, .67]}} & & \\
Pillar-0 & $\mathbf{0.62}$\,{\tiny\textcolor{black!42}{[.54, .70]}} & $0.60$\,{\tiny\textcolor{black!42}{[.49, .71]}} & $0.53$\,{\tiny\textcolor{black!42}{[.46, .61]}} & $0.50$\,{\tiny\textcolor{black!42}{[.40, .60]}} & $0.55$\,{\tiny\textcolor{black!42}{[.47, .63]}} & $0.44$\,{\tiny\textcolor{black!42}{[.32, .57]}} & $0.55$\,{\tiny\textcolor{black!42}{[.40, .70]}} & & \\
\bottomrule
\end{tabular}
\end{subtable}
\end{table}

}

\FloatBarrier
\subsubsection{Classification across sequence type}
\label{sec:appendix_cls_sequencetype}

\begin{figure}[!htbp]
    \centering
    \edef\heatmapH{\the\dimexpr0.385\textwidth\relax}%
    \begin{minipage}[t]{0.60\linewidth}
        \centering
        \includegraphics[height=\heatmapH]{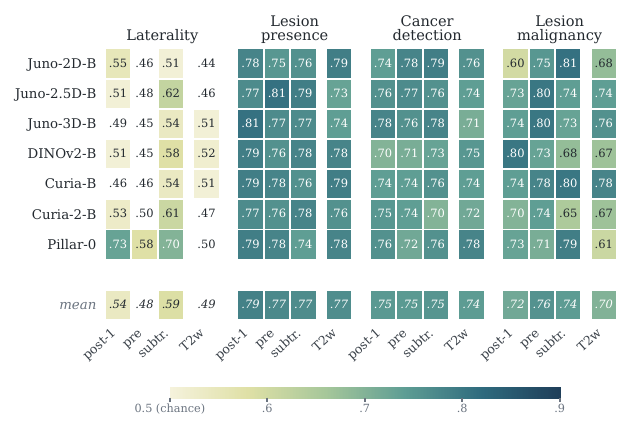}
        \caption{\textbf{BreastDivider classification across sequence types.} AUROC with one Attn+Linear decoder per input sequence, mean over three seeds, on the six-center subset ($684$ patients). Color runs from white at or below chance (0.50) to dark at 0.90; the italic bottom row is the mean over models. The three lesion tasks are supplementary analyses; their post-contrast source-baseline comparison is reported in Supplementary Section~\ref{sec:appendix_cls_bd_source}.}
        \label{fig:cls_bd_seq_heatmap}
    \end{minipage}\hfill
    \begin{minipage}[t]{0.37\linewidth}
        \centering
        \includegraphics[height=\heatmapH]{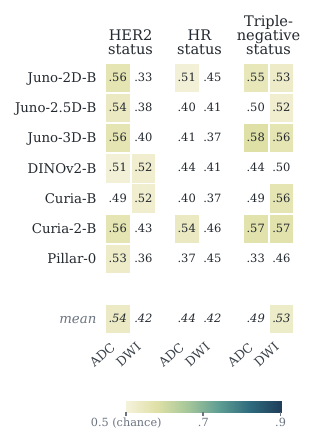}
        \caption{\textbf{ACRIN-6698 molecular classification across diffusion sequences.} AUROC with one Attn+Linear decoder per sequence, mean over three seeds. Color runs from white at or below chance (0.50) to dark at 0.90; the italic bottom row is the mean over models.}
        \label{fig:cls_acrin_seq_heatmap}
    \end{minipage}
\end{figure}

These secondary analyses assess sequence-specific classification under the primary Attn+Linear protocol. BreastDivider compares T1w post-contrast~1, pre-contrast, subtraction, and T2w inputs across four tasks, on the selected six-center subset ($684$ patients). Averaged over the seven encoders shown, no lesion task changes by more than $0.04$ AUROC from post-contrast~1, and laterality, which is near chance for most models, by at most $0.06$. The highest-performing sequence varies across encoders and targets; subtraction increases laterality AUROC for five of seven encoders (Figure~\ref{fig:cls_bd_seq_heatmap}).

ACRIN-6698 provides ADC and DWI $b{=}800$ but no contrast-enhanced T1-weighted series. We evaluated HER2 status, hormone-receptor (HR) status, and triple-negative (TNBC) status as part of the secondary Group~C analysis. No bootstrap interval lay above chance. The test sets contain only 31--32 patients, with eight to thirteen patients in the minority class; ADC and DWI share the same patient split. Molecular prediction remains inconclusive with either diffusion input (Figure~\ref{fig:cls_acrin_seq_heatmap}).

Table~\ref{tab:cls_nki_seq_paired_differences} gives the paired differences underlying the NKI-Screening comparison in Section~\ref{sec:cls_sequencetype}.

{\def\junoforcedplacement{!htbp}\begin{table}[!htbp]
\centering
\caption{\textbf{Paired AUROC differences from first post-contrast T1 (post-1) on NKI-Screening, per-sequence training.} One Attn+Linear decoder per NKI-Screening input sequence; each cell is a sequence minus post-1 for one Base-size model. All sequences are scored on the same test exams, those available under all five sequences (lesion presence 132; cancer detection 137; lesion malignancy 98; breast density 125; BPE 140 exams). The point estimate is the difference in three-seed mean AUROC; below it is the 95\% paired percentile bootstrap interval, from 2{,}000 class-stratified patient-level resamples applied to every seed of both sequences. Positive values favour the sequence over post-1. Bold: largest model difference per column when its interval excludes 0. The Mean row averages the models within each resample.}
\label{tab:cls_nki_seq_paired_differences}
\small
\setlength{\tabcolsep}{2pt}
\renewcommand{\arraystretch}{1.0}
\begin{subtable}{\linewidth}
\centering
\caption{Global attributes.}
\begin{tabular}{lcccccccc}
\toprule
& \multicolumn{4}{c}{\textbf{Breast density}} & \multicolumn{4}{c}{\textbf{BPE}} \\
\cmidrule(lr){2-5}\cmidrule(lr){6-9}
\textbf{Model} & \textbf{pre} & \textbf{subtr.} & \textbf{DWI} & \textbf{ADC} & \textbf{pre} & \textbf{subtr.} & \textbf{DWI} & \textbf{ADC} \\
\midrule
Juno-2D-B & \makecell[tc]{$-0.02$\\[-1pt]{\tiny\textcolor{black!42}{[-0.06, +0.02]}}} & \makecell[tc]{$-0.01$\\[-1pt]{\tiny\textcolor{black!42}{[-0.06, +0.04]}}} & \makecell[tc]{$-0.05$\\[-1pt]{\tiny\textcolor{black!42}{[-0.10, +0.01]}}} & \makecell[tc]{$+0.05$\\[-1pt]{\tiny\textcolor{black!42}{[-0.004, +0.11]}}} & \makecell[tc]{$-0.03$\\[-1pt]{\tiny\textcolor{black!42}{[-0.11, +0.06]}}} & \makecell[tc]{$+0.03$\\[-1pt]{\tiny\textcolor{black!42}{[-0.10, +0.14]}}} & \makecell[tc]{$+0.02$\\[-1pt]{\tiny\textcolor{black!42}{[-0.09, +0.14]}}} & \makecell[tc]{$-0.02$\\[-1pt]{\tiny\textcolor{black!42}{[-0.13, +0.09]}}} \\
Juno-2.5D-B & \makecell[tc]{$-0.03$\\[-1pt]{\tiny\textcolor{black!42}{[-0.05, +0.0004]}}} & \makecell[tc]{$-0.02$\\[-1pt]{\tiny\textcolor{black!42}{[-0.07, +0.03]}}} & \makecell[tc]{$0.00$\\[-1pt]{\tiny\textcolor{black!42}{[-0.06, +0.06]}}} & \makecell[tc]{$+0.06$\\[-1pt]{\tiny\textcolor{black!42}{[+0.01, +0.13]}}} & \makecell[tc]{$+0.03$\\[-1pt]{\tiny\textcolor{black!42}{[-0.06, +0.12]}}} & \makecell[tc]{$+0.11$\\[-1pt]{\tiny\textcolor{black!42}{[-0.02, +0.24]}}} & \makecell[tc]{$+0.03$\\[-1pt]{\tiny\textcolor{black!42}{[-0.10, +0.15]}}} & \makecell[tc]{$+0.03$\\[-1pt]{\tiny\textcolor{black!42}{[-0.06, +0.13]}}} \\
Juno-3D-B & \makecell[tc]{$+0.03$\\[-1pt]{\tiny\textcolor{black!42}{[-0.01, +0.08]}}} & \makecell[tc]{$-0.01$\\[-1pt]{\tiny\textcolor{black!42}{[-0.07, +0.06]}}} & \makecell[tc]{$+0.02$\\[-1pt]{\tiny\textcolor{black!42}{[-0.05, +0.09]}}} & \makecell[tc]{$\mathbf{+0.10}$\\[-1pt]{\tiny\textcolor{black!42}{[+0.04, +0.17]}}} & \makecell[tc]{$-0.04$\\[-1pt]{\tiny\textcolor{black!42}{[-0.10, +0.02]}}} & \makecell[tc]{$+0.02$\\[-1pt]{\tiny\textcolor{black!42}{[-0.12, +0.15]}}} & \makecell[tc]{$-0.02$\\[-1pt]{\tiny\textcolor{black!42}{[-0.15, +0.11]}}} & \makecell[tc]{$0.00$\\[-1pt]{\tiny\textcolor{black!42}{[-0.08, +0.09]}}} \\
\addlinespace[1pt]
DINOv2-B & \makecell[tc]{$+0.02$\\[-1pt]{\tiny\textcolor{black!42}{[-0.03, +0.07]}}} & \makecell[tc]{$-0.06$\\[-1pt]{\tiny\textcolor{black!42}{[-0.11, -0.005]}}} & \makecell[tc]{$-0.04$\\[-1pt]{\tiny\textcolor{black!42}{[-0.11, +0.03]}}} & \makecell[tc]{$+0.04$\\[-1pt]{\tiny\textcolor{black!42}{[-0.04, +0.11]}}} & \makecell[tc]{$+0.06$\\[-1pt]{\tiny\textcolor{black!42}{[-0.03, +0.15]}}} & \makecell[tc]{$+0.04$\\[-1pt]{\tiny\textcolor{black!42}{[-0.06, +0.16]}}} & \makecell[tc]{$+0.12$\\[-1pt]{\tiny\textcolor{black!42}{[-0.03, +0.26]}}} & \makecell[tc]{$+0.17$\\[-1pt]{\tiny\textcolor{black!42}{[+0.02, +0.29]}}} \\
Curia-B & \makecell[tc]{$0.00$\\[-1pt]{\tiny\textcolor{black!42}{[-0.02, +0.03]}}} & \makecell[tc]{$-0.07$\\[-1pt]{\tiny\textcolor{black!42}{[-0.13, -0.02]}}} & \makecell[tc]{$-0.02$\\[-1pt]{\tiny\textcolor{black!42}{[-0.07, +0.04]}}} & \makecell[tc]{$+0.04$\\[-1pt]{\tiny\textcolor{black!42}{[-0.003, +0.08]}}} & \makecell[tc]{$-0.04$\\[-1pt]{\tiny\textcolor{black!42}{[-0.12, +0.02]}}} & \makecell[tc]{$+0.06$\\[-1pt]{\tiny\textcolor{black!42}{[-0.05, +0.15]}}} & \makecell[tc]{$+0.03$\\[-1pt]{\tiny\textcolor{black!42}{[-0.05, +0.11]}}} & \makecell[tc]{$+0.03$\\[-1pt]{\tiny\textcolor{black!42}{[-0.08, +0.15]}}} \\
Curia-2-B & \makecell[tc]{$-0.03$\\[-1pt]{\tiny\textcolor{black!42}{[-0.08, +0.02]}}} & \makecell[tc]{$-0.01$\\[-1pt]{\tiny\textcolor{black!42}{[-0.05, +0.04]}}} & \makecell[tc]{$+0.01$\\[-1pt]{\tiny\textcolor{black!42}{[-0.05, +0.07]}}} & \makecell[tc]{$+0.08$\\[-1pt]{\tiny\textcolor{black!42}{[+0.01, +0.16]}}} & \makecell[tc]{$+0.05$\\[-1pt]{\tiny\textcolor{black!42}{[-0.06, +0.15]}}} & \makecell[tc]{$0.00$\\[-1pt]{\tiny\textcolor{black!42}{[-0.11, +0.10]}}} & \makecell[tc]{$+0.15$\\[-1pt]{\tiny\textcolor{black!42}{[+0.02, +0.28]}}} & \makecell[tc]{$\mathbf{+0.18}$\\[-1pt]{\tiny\textcolor{black!42}{[+0.001, +0.36]}}} \\
Pillar-0 & \makecell[tc]{$+0.06$\\[-1pt]{\tiny\textcolor{black!42}{[-0.05, +0.18]}}} & \makecell[tc]{$-0.03$\\[-1pt]{\tiny\textcolor{black!42}{[-0.12, +0.06]}}} & \makecell[tc]{$+0.02$\\[-1pt]{\tiny\textcolor{black!42}{[-0.06, +0.11]}}} & \makecell[tc]{$+0.09$\\[-1pt]{\tiny\textcolor{black!42}{[-0.03, +0.21]}}} & \makecell[tc]{$+0.02$\\[-1pt]{\tiny\textcolor{black!42}{[-0.06, +0.09]}}} & \makecell[tc]{$+0.04$\\[-1pt]{\tiny\textcolor{black!42}{[-0.17, +0.21]}}} & \makecell[tc]{$+0.15$\\[-1pt]{\tiny\textcolor{black!42}{[-0.01, +0.28]}}} & \makecell[tc]{$+0.14$\\[-1pt]{\tiny\textcolor{black!42}{[-0.005, +0.28]}}} \\
\midrule
\textit{Mean} & \makecell[tc]{$0.00$\\[-1pt]{\tiny\textcolor{black!42}{[-0.02, +0.03]}}} & \makecell[tc]{$-0.03$\\[-1pt]{\tiny\textcolor{black!42}{[-0.06, +0.001]}}} & \makecell[tc]{$-0.01$\\[-1pt]{\tiny\textcolor{black!42}{[-0.04, +0.03]}}} & \makecell[tc]{$+0.07$\\[-1pt]{\tiny\textcolor{black!42}{[+0.02, +0.12]}}} & \makecell[tc]{$+0.01$\\[-1pt]{\tiny\textcolor{black!42}{[-0.03, +0.04]}}} & \makecell[tc]{$+0.04$\\[-1pt]{\tiny\textcolor{black!42}{[-0.02, +0.10]}}} & \makecell[tc]{$+0.07$\\[-1pt]{\tiny\textcolor{black!42}{[+0.01, +0.12]}}} & \makecell[tc]{$+0.08$\\[-1pt]{\tiny\textcolor{black!42}{[+0.01, +0.14]}}} \\
\bottomrule
\end{tabular}
\end{subtable}

\vspace{6pt}

\begin{subtable}{\linewidth}
\centering
\caption{Lesion detection.}
\begin{tabular}{lcccccccc}
\toprule
& \multicolumn{4}{c}{\textbf{Lesion presence}} & \multicolumn{4}{c}{\textbf{Cancer detection}} \\
\cmidrule(lr){2-5}\cmidrule(lr){6-9}
\textbf{Model} & \textbf{pre} & \textbf{subtr.} & \textbf{DWI} & \textbf{ADC} & \textbf{pre} & \textbf{subtr.} & \textbf{DWI} & \textbf{ADC} \\
\midrule
Juno-2D-B & \makecell[tc]{$-0.11$\\[-1pt]{\tiny\textcolor{black!42}{[-0.22, -0.02]}}} & \makecell[tc]{$-0.04$\\[-1pt]{\tiny\textcolor{black!42}{[-0.15, +0.05]}}} & \makecell[tc]{$-0.02$\\[-1pt]{\tiny\textcolor{black!42}{[-0.13, +0.07]}}} & \makecell[tc]{$-0.02$\\[-1pt]{\tiny\textcolor{black!42}{[-0.15, +0.11]}}} & \makecell[tc]{$-0.06$\\[-1pt]{\tiny\textcolor{black!42}{[-0.17, +0.06]}}} & \makecell[tc]{$-0.04$\\[-1pt]{\tiny\textcolor{black!42}{[-0.16, +0.10]}}} & \makecell[tc]{$0.00$\\[-1pt]{\tiny\textcolor{black!42}{[-0.12, +0.11]}}} & \makecell[tc]{$+0.08$\\[-1pt]{\tiny\textcolor{black!42}{[-0.06, +0.22]}}} \\
Juno-2.5D-B & \makecell[tc]{$-0.09$\\[-1pt]{\tiny\textcolor{black!42}{[-0.16, -0.02]}}} & \makecell[tc]{$-0.04$\\[-1pt]{\tiny\textcolor{black!42}{[-0.14, +0.05]}}} & \makecell[tc]{$-0.08$\\[-1pt]{\tiny\textcolor{black!42}{[-0.18, +0.03]}}} & \makecell[tc]{$+0.01$\\[-1pt]{\tiny\textcolor{black!42}{[-0.11, +0.11]}}} & \makecell[tc]{$-0.02$\\[-1pt]{\tiny\textcolor{black!42}{[-0.10, +0.06]}}} & \makecell[tc]{$-0.01$\\[-1pt]{\tiny\textcolor{black!42}{[-0.17, +0.15]}}} & \makecell[tc]{$-0.05$\\[-1pt]{\tiny\textcolor{black!42}{[-0.17, +0.07]}}} & \makecell[tc]{$+0.01$\\[-1pt]{\tiny\textcolor{black!42}{[-0.11, +0.13]}}} \\
Juno-3D-B & \makecell[tc]{$+0.07$\\[-1pt]{\tiny\textcolor{black!42}{[-0.03, +0.16]}}} & \makecell[tc]{$+0.05$\\[-1pt]{\tiny\textcolor{black!42}{[-0.03, +0.13]}}} & \makecell[tc]{$+0.01$\\[-1pt]{\tiny\textcolor{black!42}{[-0.08, +0.11]}}} & \makecell[tc]{$+0.10$\\[-1pt]{\tiny\textcolor{black!42}{[-0.02, +0.22]}}} & \makecell[tc]{$+0.03$\\[-1pt]{\tiny\textcolor{black!42}{[-0.07, +0.13]}}} & \makecell[tc]{$0.00$\\[-1pt]{\tiny\textcolor{black!42}{[-0.13, +0.14]}}} & \makecell[tc]{$-0.08$\\[-1pt]{\tiny\textcolor{black!42}{[-0.20, +0.04]}}} & \makecell[tc]{$+0.04$\\[-1pt]{\tiny\textcolor{black!42}{[-0.14, +0.21]}}} \\
\addlinespace[1pt]
DINOv2-B & \makecell[tc]{$+0.02$\\[-1pt]{\tiny\textcolor{black!42}{[-0.04, +0.07]}}} & \makecell[tc]{$-0.02$\\[-1pt]{\tiny\textcolor{black!42}{[-0.09, +0.04]}}} & \makecell[tc]{$-0.03$\\[-1pt]{\tiny\textcolor{black!42}{[-0.11, +0.04]}}} & \makecell[tc]{$-0.03$\\[-1pt]{\tiny\textcolor{black!42}{[-0.11, +0.06]}}} & \makecell[tc]{$+0.07$\\[-1pt]{\tiny\textcolor{black!42}{[-0.02, +0.15]}}} & \makecell[tc]{$+0.03$\\[-1pt]{\tiny\textcolor{black!42}{[-0.11, +0.17]}}} & \makecell[tc]{$+0.06$\\[-1pt]{\tiny\textcolor{black!42}{[-0.11, +0.23]}}} & \makecell[tc]{$\mathbf{+0.14}$\\[-1pt]{\tiny\textcolor{black!42}{[+0.01, +0.28]}}} \\
Curia-B & \makecell[tc]{$+0.01$\\[-1pt]{\tiny\textcolor{black!42}{[-0.04, +0.07]}}} & \makecell[tc]{$0.00$\\[-1pt]{\tiny\textcolor{black!42}{[-0.08, +0.09]}}} & \makecell[tc]{$+0.06$\\[-1pt]{\tiny\textcolor{black!42}{[-0.02, +0.15]}}} & \makecell[tc]{$-0.07$\\[-1pt]{\tiny\textcolor{black!42}{[-0.17, +0.04]}}} & \makecell[tc]{$+0.01$\\[-1pt]{\tiny\textcolor{black!42}{[-0.09, +0.12]}}} & \makecell[tc]{$-0.14$\\[-1pt]{\tiny\textcolor{black!42}{[-0.31, +0.05]}}} & \makecell[tc]{$-0.16$\\[-1pt]{\tiny\textcolor{black!42}{[-0.33, +0.01]}}} & \makecell[tc]{$-0.06$\\[-1pt]{\tiny\textcolor{black!42}{[-0.20, +0.08]}}} \\
Curia-2-B & \makecell[tc]{$-0.04$\\[-1pt]{\tiny\textcolor{black!42}{[-0.14, +0.05]}}} & \makecell[tc]{$-0.02$\\[-1pt]{\tiny\textcolor{black!42}{[-0.12, +0.07]}}} & \makecell[tc]{$+0.01$\\[-1pt]{\tiny\textcolor{black!42}{[-0.11, +0.11]}}} & \makecell[tc]{$\mathbf{+0.21}$\\[-1pt]{\tiny\textcolor{black!42}{[+0.06, +0.34]}}} & \makecell[tc]{$0.00$\\[-1pt]{\tiny\textcolor{black!42}{[-0.08, +0.08]}}} & \makecell[tc]{$-0.06$\\[-1pt]{\tiny\textcolor{black!42}{[-0.18, +0.08]}}} & \makecell[tc]{$-0.15$\\[-1pt]{\tiny\textcolor{black!42}{[-0.29, +0.01]}}} & \makecell[tc]{$-0.05$\\[-1pt]{\tiny\textcolor{black!42}{[-0.20, +0.12]}}} \\
Pillar-0 & \makecell[tc]{$+0.04$\\[-1pt]{\tiny\textcolor{black!42}{[-0.11, +0.19]}}} & \makecell[tc]{$-0.08$\\[-1pt]{\tiny\textcolor{black!42}{[-0.20, +0.04]}}} & \makecell[tc]{$+0.06$\\[-1pt]{\tiny\textcolor{black!42}{[-0.08, +0.19]}}} & \makecell[tc]{$+0.06$\\[-1pt]{\tiny\textcolor{black!42}{[-0.04, +0.17]}}} & \makecell[tc]{$-0.23$\\[-1pt]{\tiny\textcolor{black!42}{[-0.40, -0.06]}}} & \makecell[tc]{$+0.09$\\[-1pt]{\tiny\textcolor{black!42}{[-0.04, +0.21]}}} & \makecell[tc]{$-0.11$\\[-1pt]{\tiny\textcolor{black!42}{[-0.28, +0.06]}}} & \makecell[tc]{$-0.14$\\[-1pt]{\tiny\textcolor{black!42}{[-0.33, +0.04]}}} \\
\midrule
\textit{Mean} & \makecell[tc]{$-0.02$\\[-1pt]{\tiny\textcolor{black!42}{[-0.05, +0.02]}}} & \makecell[tc]{$-0.02$\\[-1pt]{\tiny\textcolor{black!42}{[-0.07, +0.02]}}} & \makecell[tc]{$0.00$\\[-1pt]{\tiny\textcolor{black!42}{[-0.06, +0.06]}}} & \makecell[tc]{$+0.04$\\[-1pt]{\tiny\textcolor{black!42}{[-0.03, +0.11]}}} & \makecell[tc]{$-0.03$\\[-1pt]{\tiny\textcolor{black!42}{[-0.08, +0.03]}}} & \makecell[tc]{$-0.02$\\[-1pt]{\tiny\textcolor{black!42}{[-0.09, +0.06]}}} & \makecell[tc]{$-0.07$\\[-1pt]{\tiny\textcolor{black!42}{[-0.14, +0.001]}}} & \makecell[tc]{$0.00$\\[-1pt]{\tiny\textcolor{black!42}{[-0.09, +0.09]}}} \\
\bottomrule
\end{tabular}
\end{subtable}
\end{table}

\begin{table}[!htbp]
\centering
\caption{\textbf{Paired AUROC differences from the reference sequence (continued): lesion characterization.} Same analysis as Table~\ref{tab:cls_nki_seq_paired_differences}.}
\label{tab:cls_nki_seq_paired_differences_cont}
\small
\setlength{\tabcolsep}{2pt}
\renewcommand{\arraystretch}{1.0}
\begin{subtable}{\linewidth}
\centering
\caption{Lesion characterization.}
\begin{tabular}{lcccc}
\toprule
& \multicolumn{4}{c}{\textbf{Lesion malignancy}} \\
\cmidrule(lr){2-5}
\textbf{Model} & \textbf{pre} & \textbf{subtr.} & \textbf{DWI} & \textbf{ADC} \\
\midrule
Juno-2D-B & \makecell[tc]{$-0.08$\\[-1pt]{\tiny\textcolor{black!42}{[-0.17, -0.001]}}} & \makecell[tc]{$-0.06$\\[-1pt]{\tiny\textcolor{black!42}{[-0.17, +0.07]}}} & \makecell[tc]{$-0.04$\\[-1pt]{\tiny\textcolor{black!42}{[-0.15, +0.08]}}} & \makecell[tc]{$+0.03$\\[-1pt]{\tiny\textcolor{black!42}{[-0.08, +0.15]}}} \\
Juno-2.5D-B & \makecell[tc]{$-0.02$\\[-1pt]{\tiny\textcolor{black!42}{[-0.10, +0.05]}}} & \makecell[tc]{$+0.04$\\[-1pt]{\tiny\textcolor{black!42}{[-0.07, +0.15]}}} & \makecell[tc]{$+0.04$\\[-1pt]{\tiny\textcolor{black!42}{[-0.11, +0.17]}}} & \makecell[tc]{$-0.04$\\[-1pt]{\tiny\textcolor{black!42}{[-0.15, +0.06]}}} \\
Juno-3D-B & \makecell[tc]{$+0.03$\\[-1pt]{\tiny\textcolor{black!42}{[-0.04, +0.11]}}} & \makecell[tc]{$0.00$\\[-1pt]{\tiny\textcolor{black!42}{[-0.12, +0.12]}}} & \makecell[tc]{$+0.12$\\[-1pt]{\tiny\textcolor{black!42}{[-0.03, +0.26]}}} & \makecell[tc]{$+0.01$\\[-1pt]{\tiny\textcolor{black!42}{[-0.12, +0.14]}}} \\
\addlinespace[1pt]
DINOv2-B & \makecell[tc]{$+0.03$\\[-1pt]{\tiny\textcolor{black!42}{[-0.04, +0.11]}}} & \makecell[tc]{$+0.03$\\[-1pt]{\tiny\textcolor{black!42}{[-0.12, +0.16]}}} & \makecell[tc]{$+0.06$\\[-1pt]{\tiny\textcolor{black!42}{[-0.10, +0.23]}}} & \makecell[tc]{$\mathbf{+0.15}$\\[-1pt]{\tiny\textcolor{black!42}{[+0.03, +0.26]}}} \\
Curia-B & \makecell[tc]{$-0.01$\\[-1pt]{\tiny\textcolor{black!42}{[-0.08, +0.06]}}} & \makecell[tc]{$+0.03$\\[-1pt]{\tiny\textcolor{black!42}{[-0.08, +0.13]}}} & \makecell[tc]{$-0.08$\\[-1pt]{\tiny\textcolor{black!42}{[-0.22, +0.05]}}} & \makecell[tc]{$-0.01$\\[-1pt]{\tiny\textcolor{black!42}{[-0.16, +0.12]}}} \\
Curia-2-B & \makecell[tc]{$+0.12$\\[-1pt]{\tiny\textcolor{black!42}{[-0.01, +0.25]}}} & \makecell[tc]{$+0.10$\\[-1pt]{\tiny\textcolor{black!42}{[-0.02, +0.23]}}} & \makecell[tc]{$+0.03$\\[-1pt]{\tiny\textcolor{black!42}{[-0.13, +0.19]}}} & \makecell[tc]{$+0.07$\\[-1pt]{\tiny\textcolor{black!42}{[-0.08, +0.21]}}} \\
Pillar-0 & \makecell[tc]{$-0.24$\\[-1pt]{\tiny\textcolor{black!42}{[-0.40, -0.07]}}} & \makecell[tc]{$+0.07$\\[-1pt]{\tiny\textcolor{black!42}{[-0.11, +0.24]}}} & \makecell[tc]{$-0.09$\\[-1pt]{\tiny\textcolor{black!42}{[-0.26, +0.07]}}} & \makecell[tc]{$-0.17$\\[-1pt]{\tiny\textcolor{black!42}{[-0.34, -0.01]}}} \\
\midrule
\textit{Mean} & \makecell[tc]{$-0.03$\\[-1pt]{\tiny\textcolor{black!42}{[-0.07, +0.01]}}} & \makecell[tc]{$+0.03$\\[-1pt]{\tiny\textcolor{black!42}{[-0.02, +0.08]}}} & \makecell[tc]{$+0.01$\\[-1pt]{\tiny\textcolor{black!42}{[-0.07, +0.08]}}} & \makecell[tc]{$0.00$\\[-1pt]{\tiny\textcolor{black!42}{[-0.07, +0.08]}}} \\
\bottomrule
\end{tabular}
\end{subtable}
\end{table}

}

\FloatBarrier
\subsubsection{Mixed sequence-type training}
\label{sec:appendix_nki_pooled}
\begin{figure}[!htbp]
    \centering
    \includegraphics[width=0.96\linewidth]{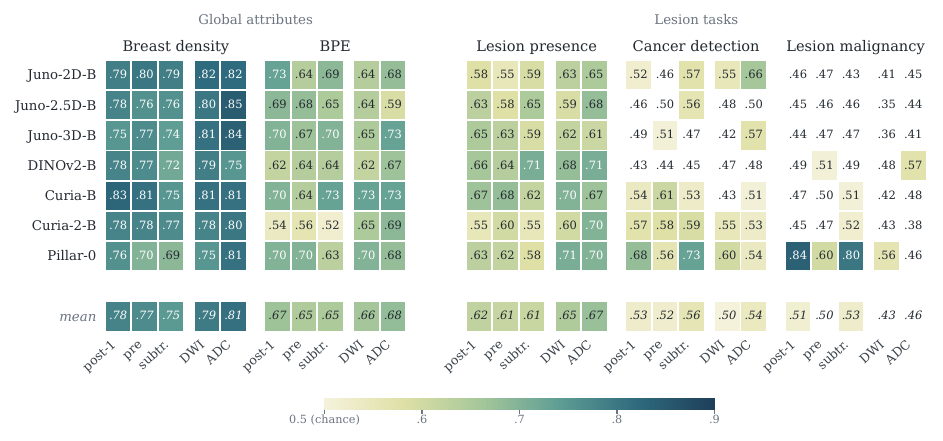}
    \caption{\textbf{NKI-Screening classification with mixed-sequence training.} One Attn+Linear decoder trained on all five sequences pooled, evaluated per sequence on the shared paired test cohort; AUROC, mean over three seeds. Color runs from white at or below chance (0.50) to dark at 0.90; the italic bottom row is the mean over models.}
    \label{fig:cls_nki_heap_mixed_heatmap}
\end{figure}

Section~\ref{sec:cls_sequencetype} trains one decoder per NKI-Screening sequence type, each evaluated on the same fixed test cohort. Here we instead train a single decoder on all five sequences pooled together and evaluate it per sequence on that same test cohort (Figure~\ref{fig:cls_nki_heap_mixed_heatmap}).

Mixed-sequence training yields no consistent advantage over sequence-specific training. Across the seven encoders shown, changes in mean AUROC range from $-0.07$ to $0.03$ across task--sequence combinations, with gains and losses depending on the target and evaluation sequence.

\FloatBarrier
\subsubsection{Patch-token classification (patch-cls)}
\label{sec:appendix_patch_cls}
As a supplementary check, we evaluated classification from the backbone's patch-token grid instead of its CLS token, mirroring the aggregation strategies reported for Curia. Patch tokens were reassembled into one volume-level grid using the same extraction protocol as for segmentation; for 2.5D and 3D encoders, this includes Gaussian-weighted recombination across overlapping windows. We used mean pooling and single-query cross-attention over the patch tokens. Mask-conditioned variants restrict either aggregation operation to tokens intersecting a known lesion. None of these heads uses a multiple-instance-learning wrapper.

This comparison contains four models: Juno-2D-B, Juno-3D-B, Curia, and MRI-CORE. MRI-CORE has no CLS token and therefore appears here only through its patch embeddings; it has no corresponding CLS-token baseline elsewhere in the paper. Mask-conditioned heads are reported only where lesion localization is available without being confounded with the label: full segmentations for MAMA-MIA and rasterized bounding boxes for Duke. They are not applied to the whole-image attributes in Group~A, for which a lesion mask would remove the tissue relevant to the target, or to the whole-examination screening tasks from BreastDivider and NKI-Screening.

{\def\junoforcedplacement{!htbp}\begin{table}[!htbp]
\centering
\caption{\textbf{Patch-token classification, Group A: global anatomy and acquisition.} Mean: mean pooling; Cross-attn: single-query cross-attention over the patch tokens. AUROC as mean over three seeds with the 95\% patient-level bootstrap interval in brackets. Bold: best across models per row and head when its interval excludes 0.50.}
\label{tab:patch_cls_a}
\scriptsize
\setlength{\tabcolsep}{2.5pt}
\renewcommand{\arraystretch}{1.05}
\begin{tabular}{lcccccccc}
\toprule
\multirow{2}{*}{\textbf{Task}} & \multicolumn{2}{c}{\textbf{Juno-2D-B}} & \multicolumn{2}{c}{\textbf{Juno-3D-B}} & \multicolumn{2}{c}{\textbf{Curia-B}} & \multicolumn{2}{c}{\textbf{MRI-CORE}} \\
\cmidrule(lr){2-3}\cmidrule(lr){4-5}\cmidrule(lr){6-7}\cmidrule(lr){8-9}
 & Mean & Cross-attn & Mean & Cross-attn & Mean & Cross-attn & Mean & Cross-attn \\
\midrule
\makecell[tl]{\textbf{Breast density}\\[1pt]{\tiny Duke}} & $0.78$\,{\tiny\textcolor{black!42}{[.61, .93]}} & $0.83$\,{\tiny\textcolor{black!42}{[.68, .96]}} & $0.73$\,{\tiny\textcolor{black!42}{[.54, .89]}} & $0.77$\,{\tiny\textcolor{black!42}{[.61, .91]}} & $\mathbf{0.82}$\,{\tiny\textcolor{black!42}{[.66, .94]}} & $\mathbf{0.85}$\,{\tiny\textcolor{black!42}{[.70, .95]}} & $0.76$\,{\tiny\textcolor{black!42}{[.60, .90]}} & $0.75$\,{\tiny\textcolor{black!42}{[.59, .88]}} \\
\addlinespace[2pt]
\makecell[tl]{\textbf{Breast density}\\[1pt]{\tiny NKI-Screening}} & $\mathbf{0.78}$\,{\tiny\textcolor{black!42}{[.71, .85]}} & $\mathbf{0.81}$\,{\tiny\textcolor{black!42}{[.75, .86]}} & $0.78$\,{\tiny\textcolor{black!42}{[.71, .85]}} & $0.77$\,{\tiny\textcolor{black!42}{[.70, .84]}} & $0.78$\,{\tiny\textcolor{black!42}{[.70, .85]}} & $0.74$\,{\tiny\textcolor{black!42}{[.65, .82]}} & $0.71$\,{\tiny\textcolor{black!42}{[.63, .79]}} & $0.74$\,{\tiny\textcolor{black!42}{[.65, .81]}} \\
\addlinespace[2pt]
\makecell[tl]{\textbf{BPE}\\[1pt]{\tiny NKI-Screening}} & $0.64$\,{\tiny\textcolor{black!42}{[.499, .76]}} & $0.57$\,{\tiny\textcolor{black!42}{[.46, .66]}} & $0.64$\,{\tiny\textcolor{black!42}{[.54, .74]}} & $0.66$\,{\tiny\textcolor{black!42}{[.57, .73]}} & $\mathbf{0.67}$\,{\tiny\textcolor{black!42}{[.54, .77]}} & $0.55$\,{\tiny\textcolor{black!42}{[.48, .61]}} & $0.65$\,{\tiny\textcolor{black!42}{[.54, .74]}} & $\mathbf{0.68}$\,{\tiny\textcolor{black!42}{[.55, .77]}} \\
\addlinespace[2pt]
\makecell[tl]{\textbf{BMI group}\\[1pt]{\tiny MAMA-MIA}} & $\mathbf{0.92}$\,{\tiny\textcolor{black!42}{[.87, .96]}} & $0.90$\,{\tiny\textcolor{black!42}{[.85, .94]}} & $0.87$\,{\tiny\textcolor{black!42}{[.82, .92]}} & $\mathbf{0.92}$\,{\tiny\textcolor{black!42}{[.88, .96]}} & $0.92$\,{\tiny\textcolor{black!42}{[.86, .96]}} & $0.91$\,{\tiny\textcolor{black!42}{[.86, .95]}} & $0.89$\,{\tiny\textcolor{black!42}{[.84, .94]}} & $0.90$\,{\tiny\textcolor{black!42}{[.85, .95]}} \\
\addlinespace[2pt]
\makecell[tl]{\textbf{Breast implant}\\[1pt]{\tiny MAMA-MIA}} & $\mathbf{0.99}$\,{\tiny\textcolor{black!42}{[.97, 1.00]}} & $0.93$\,{\tiny\textcolor{black!42}{[.80, 1.00]}} & $0.77$\,{\tiny\textcolor{black!42}{[.59, .92]}} & $\mathbf{1.00}$\,{\tiny\textcolor{black!42}{[1.00, 1.00]}} & $0.99$\,{\tiny\textcolor{black!42}{[.97, 1.00]}} & $0.80$\,{\tiny\textcolor{black!42}{[.68, .92]}} & $0.95$\,{\tiny\textcolor{black!42}{[.90, .99]}} & $0.99$\,{\tiny\textcolor{black!42}{[.98, 1.00]}} \\
\addlinespace[2pt]
\bottomrule
\end{tabular}
\end{table}

\begin{table}[!htbp]
\centering
\caption{\textbf{Patch-token classification, Group B: lesion detection, localization and sizing.} Mean: mean pooling; Cross-attn: single-query cross-attention over the patch tokens. Volume: aggregation over the whole volume; Lesion: within the annotated lesion. AUROC as mean over three seeds with the 95\% patient-level bootstrap interval in brackets. Bold: best across models per row and head when its interval excludes 0.50. Includes the supplementary BreastDivider lesion tasks, whose source baseline is reported in Table~\ref{tab:cls_bd_lesion_baseline}.}
\label{tab:patch_cls_b}
\scriptsize
\setlength{\tabcolsep}{2.5pt}
\renewcommand{\arraystretch}{1.05}
\begin{tabular}{llcccccccc}
\toprule
\multirow{2}{*}{\textbf{Task}} & \multirow{2}{*}{\textbf{Pooling}} & \multicolumn{2}{c}{\textbf{Juno-2D-B}} & \multicolumn{2}{c}{\textbf{Juno-3D-B}} & \multicolumn{2}{c}{\textbf{Curia-B}} & \multicolumn{2}{c}{\textbf{MRI-CORE}} \\
\cmidrule(lr){3-4}\cmidrule(lr){5-6}\cmidrule(lr){7-8}\cmidrule(lr){9-10}
 &  & Mean & Cross-attn & Mean & Cross-attn & Mean & Cross-attn & Mean & Cross-attn \\
\midrule
\makecell[tl]{\textbf{Laterality}\\[1pt]{\tiny Duke}} & Volume & $0.44$\,{\tiny\textcolor{black!42}{[.36, .54]}} & $0.45$\,{\tiny\textcolor{black!42}{[.36, .55]}} & $0.43$\,{\tiny\textcolor{black!42}{[.34, .52]}} & $0.51$\,{\tiny\textcolor{black!42}{[.42, .59]}} & $0.47$\,{\tiny\textcolor{black!42}{[.36, .57]}} & $0.45$\,{\tiny\textcolor{black!42}{[.39, .52]}} & $0.49$\,{\tiny\textcolor{black!42}{[.41, .57]}} & $0.48$\,{\tiny\textcolor{black!42}{[.40, .56]}} \\
\addlinespace[2pt]
\makecell[tl]{\textbf{Laterality}\\[1pt]{\tiny BreastDivider}} & Volume & $0.51$\,{\tiny\textcolor{black!42}{[.38, .63]}} & $0.53$\,{\tiny\textcolor{black!42}{[.47, .59]}} & $0.50$\,{\tiny\textcolor{black!42}{[.36, .63]}} & $\mathbf{0.61}$\,{\tiny\textcolor{black!42}{[.51, .71]}} & $0.47$\,{\tiny\textcolor{black!42}{[.35, .59]}} & $0.56$\,{\tiny\textcolor{black!42}{[.46, .65]}} & $0.51$\,{\tiny\textcolor{black!42}{[.41, .60]}} & $0.51$\,{\tiny\textcolor{black!42}{[.41, .61]}} \\
\addlinespace[2pt]
\makecell[tl]{\textbf{Lesion presence}\\[1pt]{\tiny BreastDivider}} & Volume & $0.80$\,{\tiny\textcolor{black!42}{[.72, .88]}} & $\mathbf{0.82}$\,{\tiny\textcolor{black!42}{[.74, .89]}} & $\mathbf{0.81}$\,{\tiny\textcolor{black!42}{[.72, .89]}} & $0.76$\,{\tiny\textcolor{black!42}{[.68, .83]}} & $0.80$\,{\tiny\textcolor{black!42}{[.71, .88]}} & $0.77$\,{\tiny\textcolor{black!42}{[.67, .85]}} & $0.77$\,{\tiny\textcolor{black!42}{[.68, .86]}} & $0.79$\,{\tiny\textcolor{black!42}{[.69, .86]}} \\
\addlinespace[2pt]
\makecell[tl]{\textbf{Lesion presence}\\[1pt]{\tiny NKI-Screening}} & Volume & $0.61$\,{\tiny\textcolor{black!42}{[.54, .69]}} & $0.54$\,{\tiny\textcolor{black!42}{[.49, .59]}} & $0.61$\,{\tiny\textcolor{black!42}{[.53, .69]}} & $0.57$\,{\tiny\textcolor{black!42}{[.51, .64]}} & $\mathbf{0.67}$\,{\tiny\textcolor{black!42}{[.60, .75]}} & $\mathbf{0.60}$\,{\tiny\textcolor{black!42}{[.53, .66]}} & $0.53$\,{\tiny\textcolor{black!42}{[.45, .60]}} & $0.56$\,{\tiny\textcolor{black!42}{[.51, .63]}} \\
\addlinespace[2pt]
\makecell[tl]{\textbf{Cancer detection}\\[1pt]{\tiny BreastDivider}} & Volume & $0.73$\,{\tiny\textcolor{black!42}{[.63, .81]}} & $0.74$\,{\tiny\textcolor{black!42}{[.65, .82]}} & $\mathbf{0.75}$\,{\tiny\textcolor{black!42}{[.65, .84]}} & $0.72$\,{\tiny\textcolor{black!42}{[.63, .80]}} & $0.74$\,{\tiny\textcolor{black!42}{[.63, .83]}} & $\mathbf{0.74}$\,{\tiny\textcolor{black!42}{[.64, .83]}} & $0.74$\,{\tiny\textcolor{black!42}{[.64, .83]}} & $0.74$\,{\tiny\textcolor{black!42}{[.64, .83]}} \\
\addlinespace[2pt]
\makecell[tl]{\textbf{Cancer detection}\\[1pt]{\tiny NKI-Screening}} & Volume & $0.63$\,{\tiny\textcolor{black!42}{[.53, .73]}} & $0.49$\,{\tiny\textcolor{black!42}{[.42, .56]}} & $0.63$\,{\tiny\textcolor{black!42}{[.54, .72]}} & $0.61$\,{\tiny\textcolor{black!42}{[.51, .69]}} & $0.64$\,{\tiny\textcolor{black!42}{[.52, .74]}} & $0.58$\,{\tiny\textcolor{black!42}{[.51, .65]}} & $\mathbf{0.69}$\,{\tiny\textcolor{black!42}{[.58, .79]}} & $\mathbf{0.69}$\,{\tiny\textcolor{black!42}{[.59, .78]}} \\
\addlinespace[2pt]
\makecell[tl]{\textbf{Lesion malignancy}\\[1pt]{\tiny BreastDivider}} & Volume & $\mathbf{0.82}$\,{\tiny\textcolor{black!42}{[.72, .90]}} & $0.68$\,{\tiny\textcolor{black!42}{[.60, .76]}} & $0.80$\,{\tiny\textcolor{black!42}{[.70, .89]}} & $\mathbf{0.80}$\,{\tiny\textcolor{black!42}{[.70, .88]}} & $0.73$\,{\tiny\textcolor{black!42}{[.60, .84]}} & $0.75$\,{\tiny\textcolor{black!42}{[.66, .83]}} & $0.72$\,{\tiny\textcolor{black!42}{[.59, .83]}} & $0.77$\,{\tiny\textcolor{black!42}{[.65, .87]}} \\
\addlinespace[2pt]
\makecell[tl]{\textbf{Lesion malignancy}\\[1pt]{\tiny NKI-Screening}} & Volume & $0.56$\,{\tiny\textcolor{black!42}{[.45, .67]}} & $0.59$\,{\tiny\textcolor{black!42}{[.47, .70]}} & $0.48$\,{\tiny\textcolor{black!42}{[.33, .62]}} & $0.54$\,{\tiny\textcolor{black!42}{[.42, .66]}} & $0.61$\,{\tiny\textcolor{black!42}{[.49, .73]}} & $0.59$\,{\tiny\textcolor{black!42}{[.49, .69]}} & $0.55$\,{\tiny\textcolor{black!42}{[.43, .67]}} & $0.56$\,{\tiny\textcolor{black!42}{[.47, .66]}} \\
\addlinespace[2pt]
\multirow[t]{2}{*}{\makecell[tl]{\textbf{Clinical T stage}\\[1pt]{\tiny Duke}}} & Volume & $0.59$\,{\tiny\textcolor{black!42}{[.51, .66]}} & $0.54$\,{\tiny\textcolor{black!42}{[.48, .60]}} & $0.58$\,{\tiny\textcolor{black!42}{[.51, .66]}} & $0.54$\,{\tiny\textcolor{black!42}{[.47, .62]}} & $\mathbf{0.60}$\,{\tiny\textcolor{black!42}{[.53, .67]}} & $0.54$\,{\tiny\textcolor{black!42}{[.48, .60]}} & $0.53$\,{\tiny\textcolor{black!42}{[.46, .61]}} & $0.51$\,{\tiny\textcolor{black!42}{[.45, .58]}} \\
 & Lesion & $0.59$\,{\tiny\textcolor{black!42}{[.51, .66]}} & $0.56$\,{\tiny\textcolor{black!42}{[.49, .62]}} & $\mathbf{0.62}$\,{\tiny\textcolor{black!42}{[.55, .70]}} & $0.58$\,{\tiny\textcolor{black!42}{[.52, .65]}} & $0.62$\,{\tiny\textcolor{black!42}{[.55, .70]}} & $\mathbf{0.60}$\,{\tiny\textcolor{black!42}{[.53, .67]}} & $0.60$\,{\tiny\textcolor{black!42}{[.54, .67]}} & $0.55$\,{\tiny\textcolor{black!42}{[.48, .62]}} \\
\addlinespace[2pt]
\bottomrule
\end{tabular}
\end{table}

\begin{table}[!htbp]
\centering
\caption{\textbf{Patch-token classification, Group C: lesion characterization.} Mean: mean pooling; Cross-attn: single-query cross-attention over the patch tokens. Volume: aggregation over the whole volume; Lesion: within the annotated lesion. AUROC as mean over three seeds with the 95\% patient-level bootstrap interval in brackets. Bold: best across models per row and head when its interval excludes 0.50.}
\label{tab:patch_cls_c}
\scriptsize
\setlength{\tabcolsep}{2.5pt}
\renewcommand{\arraystretch}{1.05}
\begin{tabular}{llcccccccc}
\toprule
\multirow{2}{*}{\textbf{Task}} & \multirow{2}{*}{\textbf{Pooling}} & \multicolumn{2}{c}{\textbf{Juno-2D-B}} & \multicolumn{2}{c}{\textbf{Juno-3D-B}} & \multicolumn{2}{c}{\textbf{Curia-B}} & \multicolumn{2}{c}{\textbf{MRI-CORE}} \\
\cmidrule(lr){3-4}\cmidrule(lr){5-6}\cmidrule(lr){7-8}\cmidrule(lr){9-10}
 &  & Mean & Cross-attn & Mean & Cross-attn & Mean & Cross-attn & Mean & Cross-attn \\
\midrule
\multirow[t]{2}{*}{\makecell[tl]{\textbf{HER2 status}\\[1pt]{\tiny MAMA-MIA}}} & Volume & $0.54$\,{\tiny\textcolor{black!42}{[.46, .61]}} & $0.50$\,{\tiny\textcolor{black!42}{[.44, .55]}} & $\mathbf{0.57}$\,{\tiny\textcolor{black!42}{[.505, .64]}} & $0.50$\,{\tiny\textcolor{black!42}{[.43, .57]}} & $0.51$\,{\tiny\textcolor{black!42}{[.44, .59]}} & $0.48$\,{\tiny\textcolor{black!42}{[.44, .51]}} & $0.55$\,{\tiny\textcolor{black!42}{[.47, .64]}} & $0.55$\,{\tiny\textcolor{black!42}{[.47, .63]}} \\
 & Lesion & $\mathbf{0.60}$\,{\tiny\textcolor{black!42}{[.52, .67]}} & $\mathbf{0.60}$\,{\tiny\textcolor{black!42}{[.52, .68]}} & $0.56$\,{\tiny\textcolor{black!42}{[.497, .61]}} & $0.53$\,{\tiny\textcolor{black!42}{[.46, .60]}} & $0.56$\,{\tiny\textcolor{black!42}{[.48, .64]}} & $0.58$\,{\tiny\textcolor{black!42}{[.51, .65]}} & $0.57$\,{\tiny\textcolor{black!42}{[.48, .64]}} & $0.56$\,{\tiny\textcolor{black!42}{[.48, .64]}} \\
\addlinespace[2pt]
\multirow[t]{2}{*}{\makecell[tl]{\textbf{HER2 status}\\[1pt]{\tiny Duke}}} & Volume & $0.43$\,{\tiny\textcolor{black!42}{[.32, .54]}} & $0.47$\,{\tiny\textcolor{black!42}{[.40, .53]}} & $0.55$\,{\tiny\textcolor{black!42}{[.44, .66]}} & $0.54$\,{\tiny\textcolor{black!42}{[.49, .59]}} & $0.49$\,{\tiny\textcolor{black!42}{[.37, .60]}} & $0.55$\,{\tiny\textcolor{black!42}{[.47, .61]}} & $\mathbf{0.63}$\,{\tiny\textcolor{black!42}{[.53, .73]}} & $0.49$\,{\tiny\textcolor{black!42}{[.41, .57]}} \\
 & Lesion & $0.54$\,{\tiny\textcolor{black!42}{[.45, .64]}} & $0.50$\,{\tiny\textcolor{black!42}{[.40, .60]}} & $0.57$\,{\tiny\textcolor{black!42}{[.47, .66]}} & $0.51$\,{\tiny\textcolor{black!42}{[.42, .60]}} & $0.55$\,{\tiny\textcolor{black!42}{[.44, .66]}} & $0.48$\,{\tiny\textcolor{black!42}{[.37, .60]}} & $0.52$\,{\tiny\textcolor{black!42}{[.42, .62]}} & $0.50$\,{\tiny\textcolor{black!42}{[.40, .60]}} \\
\addlinespace[2pt]
\multirow[t]{2}{*}{\makecell[tl]{\textbf{HR status}\\[1pt]{\tiny MAMA-MIA}}} & Volume & $0.52$\,{\tiny\textcolor{black!42}{[.45, .59]}} & $0.50$\,{\tiny\textcolor{black!42}{[.44, .56]}} & $0.52$\,{\tiny\textcolor{black!42}{[.46, .59]}} & $0.50$\,{\tiny\textcolor{black!42}{[.46, .54]}} & $0.51$\,{\tiny\textcolor{black!42}{[.44, .58]}} & $0.51$\,{\tiny\textcolor{black!42}{[.46, .55]}} & $0.53$\,{\tiny\textcolor{black!42}{[.46, .60]}} & $0.51$\,{\tiny\textcolor{black!42}{[.44, .56]}} \\
 & Lesion & $0.54$\,{\tiny\textcolor{black!42}{[.48, .61]}} & $0.54$\,{\tiny\textcolor{black!42}{[.47, .60]}} & $0.57$\,{\tiny\textcolor{black!42}{[.51, .64]}} & $0.57$\,{\tiny\textcolor{black!42}{[.51, .62]}} & $\mathbf{0.59}$\,{\tiny\textcolor{black!42}{[.51, .65]}} & $0.57$\,{\tiny\textcolor{black!42}{[.4997, .64]}} & $0.54$\,{\tiny\textcolor{black!42}{[.48, .61]}} & $0.56$\,{\tiny\textcolor{black!42}{[.49, .63]}} \\
\addlinespace[2pt]
\multirow[t]{2}{*}{\makecell[tl]{\textbf{HR status}\\[1pt]{\tiny Duke}}} & Volume & $0.52$\,{\tiny\textcolor{black!42}{[.40, .62]}} & $0.47$\,{\tiny\textcolor{black!42}{[.40, .53]}} & $0.48$\,{\tiny\textcolor{black!42}{[.37, .58]}} & $0.47$\,{\tiny\textcolor{black!42}{[.41, .53]}} & $0.51$\,{\tiny\textcolor{black!42}{[.41, .62]}} & $0.50$\,{\tiny\textcolor{black!42}{[.44, .56]}} & $0.48$\,{\tiny\textcolor{black!42}{[.39, .58]}} & $0.50$\,{\tiny\textcolor{black!42}{[.41, .60]}} \\
 & Lesion & $0.63$\,{\tiny\textcolor{black!42}{[.55, .71]}} & $\mathbf{0.62}$\,{\tiny\textcolor{black!42}{[.54, .70]}} & $0.62$\,{\tiny\textcolor{black!42}{[.54, .71]}} & $0.60$\,{\tiny\textcolor{black!42}{[.52, .69]}} & $\mathbf{0.64}$\,{\tiny\textcolor{black!42}{[.56, .72]}} & $0.59$\,{\tiny\textcolor{black!42}{[.499, .68]}} & $0.58$\,{\tiny\textcolor{black!42}{[.49, .68]}} & $0.59$\,{\tiny\textcolor{black!42}{[.49, .69]}} \\
\addlinespace[2pt]
\multirow[t]{2}{*}{\makecell[tl]{\textbf{Triple-negative status}\\[1pt]{\tiny MAMA-MIA}}} & Volume & $0.50$\,{\tiny\textcolor{black!42}{[.44, .56]}} & $0.53$\,{\tiny\textcolor{black!42}{[.48, .57]}} & $0.54$\,{\tiny\textcolor{black!42}{[.47, .61]}} & $0.51$\,{\tiny\textcolor{black!42}{[.47, .55]}} & $0.49$\,{\tiny\textcolor{black!42}{[.42, .55]}} & $\mathbf{0.55}$\,{\tiny\textcolor{black!42}{[.502, .59]}} & $0.57$\,{\tiny\textcolor{black!42}{[.498, .64]}} & $0.55$\,{\tiny\textcolor{black!42}{[.48, .61]}} \\
 & Lesion & $0.58$\,{\tiny\textcolor{black!42}{[.498, .65]}} & $0.59$\,{\tiny\textcolor{black!42}{[.51, .66]}} & $0.64$\,{\tiny\textcolor{black!42}{[.56, .71]}} & $0.61$\,{\tiny\textcolor{black!42}{[.53, .67]}} & $\mathbf{0.69}$\,{\tiny\textcolor{black!42}{[.62, .75]}} & $\mathbf{0.69}$\,{\tiny\textcolor{black!42}{[.62, .75]}} & $0.69$\,{\tiny\textcolor{black!42}{[.62, .76]}} & $0.64$\,{\tiny\textcolor{black!42}{[.57, .71]}} \\
\addlinespace[2pt]
\multirow[t]{2}{*}{\makecell[tl]{\textbf{Triple-negative status}\\[1pt]{\tiny Duke}}} & Volume & $0.52$\,{\tiny\textcolor{black!42}{[.40, .64]}} & $0.46$\,{\tiny\textcolor{black!42}{[.39, .53]}} & $0.52$\,{\tiny\textcolor{black!42}{[.40, .63]}} & $0.49$\,{\tiny\textcolor{black!42}{[.38, .59]}} & $0.46$\,{\tiny\textcolor{black!42}{[.36, .56]}} & $0.51$\,{\tiny\textcolor{black!42}{[.39, .63]}} & $0.47$\,{\tiny\textcolor{black!42}{[.38, .56]}} & $0.49$\,{\tiny\textcolor{black!42}{[.42, .58]}} \\
 & Lesion & $0.63$\,{\tiny\textcolor{black!42}{[.54, .71]}} & $0.66$\,{\tiny\textcolor{black!42}{[.58, .73]}} & $\mathbf{0.68}$\,{\tiny\textcolor{black!42}{[.58, .77]}} & $0.67$\,{\tiny\textcolor{black!42}{[.56, .77]}} & $0.65$\,{\tiny\textcolor{black!42}{[.54, .75]}} & $\mathbf{0.69}$\,{\tiny\textcolor{black!42}{[.59, .77]}} & $0.63$\,{\tiny\textcolor{black!42}{[.52, .74]}} & $0.64$\,{\tiny\textcolor{black!42}{[.52, .74]}} \\
\addlinespace[2pt]
\multirow[t]{2}{*}{\makecell[tl]{\textbf{Nottingham grade}\\[1pt]{\tiny Duke}}} & Volume & $0.51$\,{\tiny\textcolor{black!42}{[.36, .64]}} & $0.53$\,{\tiny\textcolor{black!42}{[.44, .63]}} & $0.51$\,{\tiny\textcolor{black!42}{[.36, .65]}} & $0.53$\,{\tiny\textcolor{black!42}{[.47, .59]}} & $0.56$\,{\tiny\textcolor{black!42}{[.41, .69]}} & $0.52$\,{\tiny\textcolor{black!42}{[.44, .61]}} & $0.59$\,{\tiny\textcolor{black!42}{[.46, .71]}} & $0.52$\,{\tiny\textcolor{black!42}{[.42, .62]}} \\
 & Lesion & $0.63$\,{\tiny\textcolor{black!42}{[.52, .74]}} & $0.72$\,{\tiny\textcolor{black!42}{[.63, .80]}} & $0.54$\,{\tiny\textcolor{black!42}{[.41, .66]}} & $0.65$\,{\tiny\textcolor{black!42}{[.52, .76]}} & $0.63$\,{\tiny\textcolor{black!42}{[.51, .75]}} & $0.62$\,{\tiny\textcolor{black!42}{[.51, .73]}} & $\mathbf{0.65}$\,{\tiny\textcolor{black!42}{[.56, .73]}} & $\mathbf{0.75}$\,{\tiny\textcolor{black!42}{[.65, .85]}} \\
\addlinespace[2pt]
\bottomrule
\end{tabular}
\end{table}

}

The patch-token analysis did not yield a stable encoder ranking. Mean pooling and cross-attention produced similar overall performance, but their task-level ordering varied. As in the primary CLS-token analysis, the results distinguish which targets are accessible more clearly than they distinguish between encoders.

The clearer pattern concerned the aggregation region. Group~C remained near chance when patch tokens were aggregated over the complete volume, regardless of whether mean pooling or cross-attention was used. Restricting either head to lesion patches improved performance across most tasks and encoders. The clearest case is triple-negative status. With lesion-restricted pooling it reaches AUROCs of $0.58$--$0.69$ on MAMA-MIA and $0.63$--$0.69$ on Duke, two cohorts that share 291 patients, and the interval excludes chance for seven of the eight model--head combinations on MAMA-MIA and for all eight on Duke, whereas whole-volume pooling of the same encoders stays at $0.49$--$0.57$ on MAMA-MIA. Hormone-receptor status on MAMA-MIA shows a weaker version of the same pattern ($0.54$--$0.59$), with intervals excluding chance only for Juno-3D-B with both masked heads and for Curia with mask-restricted mean pooling. The consistency of this change across the two heads suggests that spatial dilution by background patches, rather than insufficient head capacity alone, contributes to the weak whole-volume results. Because the mask also delimits the lesion, part of the gain may reflect lesion size and shape rather than intratumoral features alone. The effect was not uniform enough to overturn the negative result under the primary protocol, but it cautions against interpreting that result as evidence that the frozen features contain no lesion-phenotype information.

\end{document}